\pdfoutput=1
\documentclass[11pt]{article}

\usepackage[preprint]{acl}

\usepackage{times}
\usepackage{latexsym}
\usepackage[T1]{fontenc}
\usepackage[utf8]{inputenc}
\usepackage{microtype}
\usepackage{inconsolata}

\usepackage{graphicx}
\usepackage{booktabs}
\usepackage{multirow}
\usepackage{amsmath}
\usepackage{amssymb}
\usepackage{pifont}
\usepackage{xspace}
\usepackage{array}
\usepackage{colortbl}
\usepackage{enumitem}
\usepackage{adjustbox}
\usepackage{tikz}
\usetikzlibrary{patterns,arrows.meta,calc,positioning,fit}
\usepackage{pgfplots}
\usepackage[breakable]{tcolorbox}
\newtcolorbox{promptbox}[1]{breakable, title={#1}, fonttitle=\footnotesize\bfseries, fontupper=\fontsize{8}{9.5}\selectfont\raggedright, coltitle=black, colbacktitle=black!9, colback=black!3, colframe=black!3, boxrule=0pt, arc=0pt, left=4pt, right=4pt, top=1.5pt, bottom=1.5pt, toptitle=1.5pt, bottomtitle=1.5pt, before skip=2pt, after skip=2.5pt}
\pgfplotsset{compat=1.17}

\makeatletter
\newcommand\blfootnote[1]{%
  \begingroup
  \renewcommand\thefootnote{}%
  \long\def\@makefntext##1{\noindent##1}%
  \footnote{#1}%
  \addtocounter{footnote}{-1}%
  \endgroup
}
\makeatother

\newcommand{\bench}{FD-ToolBench\xspace}
\newcommand{\gpt}{GPT-Live\xspace}
\newcommand{\seed}{Seed Realtime\xspace}
\newcommand{\venus}{Venus+DSH\xspace}
\newcommand{\gander}{Gander+DSH\xspace}
\newcommand{\cmark}{\ding{51}}
\newcommand{\xmark}{\ding{55}}
\newcommand{\pmark}{$\circ$}

\definecolor{cgpt}{HTML}{1F6FB4}
\definecolor{cseed}{HTML}{D2611C}
\definecolor{cvenus}{HTML}{6A3D9A}
\definecolor{cgander}{HTML}{8C564B}
\definecolor{cuser}{HTML}{4C9A5B}
\ifx\tabstyleloaded\undefined\else\expandafter \fi
\def\tabstyleloaded{}%
\definecolor{tabyes}{HTML}{2E8B57}% tick
\definecolor{tabno}{HTML}{DB5B55}% cross
\definecolor{tabpart}{HTML}{E1A23A}% partial
\definecolor{tabours}{HTML}{F0F0F0}% shading of the own benchmark, black at 6 percent
\definecolor{tabrule}{HTML}{666666}% rules between groups, black at 60 percent
\definecolor{tabmute}{HTML}{A6A6A6}% dashes for settings not run, black at 35 percent
\definecolor{tabmeta}{HTML}{707070}% numbers of scenarios, black at 56 percent
\DeclareRobustCommand{\cmark}{\textcolor{tabyes}{\ding{51}}}%
\DeclareRobustCommand{\xmark}{\textcolor{tabno}{\ding{55}}}%
\DeclareRobustCommand{\pmark}{\tikz[baseline=-0.36em]{\fill[tabpart] (0,0.3em) arc[start angle=90,end angle=270,radius=0.3em] -- cycle; \draw[tabpart,line width=0.5pt] (0,0) circle[radius=0.3em];}}%
\newif\iftabbadges \tabbadgestrue
\DeclareRobustCommand{\dec}[1]{\iftabbadges\tikz[baseline=(n.base)]{\node[circle,fill=black,text=white,inner sep=0pt,minimum size=1.0em,font=\sffamily\bfseries\scriptsize](n){#1};}\else\textbf{#1}\fi}%
\newcommand{\hd}[2][c]{{\renewcommand{\arraystretch}{1}\begin{tabular}[c]{@{}#1@{}}#2\end{tabular}}}%
\newcommand{\na}{\textcolor{tabmute}{--}}%
\newcommand{\meta}[1]{\textcolor{tabmeta}{#1}}%
\newcommand{\oursrow}{\noalign{\vskip 2pt{\color{tabours}\hrule height 1.46em}\vskip -1.46em}}%
\newcommand{\oursstrut}{\rule[-0.42em]{0pt}{1.46em}}%
\newdimen\tabkeepA \newdimen\tabkeepB
\newcommand{\hdtwo}[2][r]{\smash{\renewcommand{\arraystretch}{1}\begin{tabular}[b]{@{}#1@{}}#2\end{tabular}}}%
\newcommand{\hdmid}[1]{\smash{\raisebox{\dimexpr(\ht\strutbox+\dp\strutbox)/2\relax}{#1}}}%

\ifx\appxstyleloaded\undefined\else\expandafter \fi
\def\appxstyleloaded{}%
\newlength{\anumw}\newsavebox{\anumbox}\newif\ifanint
\newcommand{\anint}{\noalign{\global\aninttrue}}%
\newcommand{\andec}{\noalign{\global\anintfalse}}%
\newcolumntype{N}[2]{>{\ifanint\settowidth{\anumw}{#2}\else\settowidth{\anumw}{#1}\fi\begin{lrbox}{\anumbox}}c<{\end{lrbox}\makebox[\anumw][r]{\usebox{\anumbox}}}}%
\newcolumntype{B}[2]{>{\columncolor{tabours}\ifanint\settowidth{\anumw}{#2}\else\settowidth{\anumw}{#1}\fi\begin{lrbox}{\anumbox}}c<{\end{lrbox}\makebox[\anumw][r]{\usebox{\anumbox}}}}%
\newcolumntype{M}[1]{>{\settowidth{\anumw}{#1}\begin{lrbox}{\anumbox}\color{tabmeta}}c<{\end{lrbox}\makebox[\anumw][r]{\usebox{\anumbox}}}}%
\newlength{\aprl}\newlength{\aprr}%
\newcolumntype{P}[2]{>{\settowidth{\aprl}{#1}\settowidth{\aprr}{#2}\settowidth{\anumw}{#1\,/\,#2}}c}%
\newcommand{\pr}[2]{\makebox[\aprl][r]{#1}\,/\,\makebox[\aprr][l]{#2}}%
\newcommand{\avrule}{\color{tabrule}\vrule width 0.4pt}%
\newcommand*{\apad}[2]{\rule[-\dimexpr\arraystretch\dp\strutbox+#2\relax]{0pt}{\dimexpr\arraystretch\ht\strutbox+#1+\arraystretch\dp\strutbox+#2\relax}}%
\newcommand{\ah}[1]{\multicolumn{1}{c}{\hd{#1}}}%
\makeatletter
\newif\ifaband
\newcommand{\aedgeL}{\gdef\CT@cell@color{\@tempdimb\z@\global\let\CT@cell@color\relax}}%
\newcommand{\aedgeR}{\ifaband\gdef\CT@cell@color{\@tempdimc\z@\global\let\CT@cell@color\relax}\global\abandfalse\fi}%
\makeatother
\newcommand{\bandrow}{\rowcolor{tabours}\global\abandtrue\aedgeL}%
\newcommand{\appxrules}{%
  \setlength{\aboverulesep}{0pt}\setlength{\belowrulesep}{0pt}%
  \setlength{\heavyrulewidth}{0.8pt}\setlength{\lightrulewidth}{0.5pt}\setlength{\cmidrulewidth}{0.3pt}%
  \global\anintfalse
  \renewcommand{\na}{\makebox[\anumw]{\textcolor{tabmute}{--}}}%
}%
\newcommand{\appxdata}{\centering\fontsize{7.5}{9}\selectfont\renewcommand{\arraystretch}{1.04}\appxrules}%
\newcommand{\appxtext}{\centering\fontsize{8}{9.6}\selectfont\renewcommand{\arraystretch}{1.0}\appxrules}%
\newcommand{\agrouprule}{\arrayrulecolor{tabrule}\specialrule{0.4pt}{0pt}{0pt}\arrayrulecolor{black}}%
\newlength{\agblock}\newlength{\agtmp}\newlength{\agtmpb}\newlength{\alab}%
\newcommand{\agcol}[2]{\settowidth{\agtmp}{#1}\settowidth{\agtmpb}{#2}\ifdim\agtmpb>\agtmp\agtmp=\agtmpb\fi
  \addtolength{\agblock}{\dimexpr\agtmp+2\tabcolsep\relax}}%
\newcommand{\agentblock}{\setlength{\agblock}{0.4pt}%
  \agcol{Seed}{Realtime}\agcol{Duopra}{}\agcol{MOSS}{-Live}\agcol{Gemini}{Live}\agcol{Qwen3.8}{Omni-Flash}%
  \agcol{GPT-Live}{}\agcol{MOSS}{+DSH}\agcol{Duopra}{+DSH}\agcol{Venus}{+DSH}\agcol{Sage}{+DSH}\agcol{Gander}{+DSH}%
  \addtolength{\agblock}{-\tabcolsep}}%
\newcommand{\setalab}[1]{\setlength{\alab}{\dimexpr\textwidth-\agblock-\tabcolsep\relax}%
  \if\relax\detokenize{#1}\relax\else\settowidth{\agtmp}{Scen.}\settowidth{\agtmpb}{#1}\ifdim\agtmpb>\agtmp\agtmp=\agtmpb\fi
  \addtolength{\alab}{-\dimexpr\agtmp+2\tabcolsep\relax}\fi}%
\newsavebox{\alabbox}%
\newcolumntype{L}{>{\begin{lrbox}{\alabbox}}l<{\end{lrbox}\ifdim\wd\alabbox>\alab
  \typeout{APPX label overflow \the\wd\alabbox\space > \the\alab}\fi\makebox[\alab][l]{\usebox{\alabbox}}}}%
\newcommand{\tp}[2]{\makebox[\aprl][r]{#1}\ \makebox[\aprr][l]{#2}}%
\newlength{\apw}%
\makeatletter
\newcommand{\asubl}[1]{\setlength{\agtmpb}{0pt}\@for\@tempa:=#1\do{\settowidth{\agtmp}{\@tempa}\ifdim\agtmp>\agtmpb\agtmpb=\agtmp\fi}\addtolength{\apw}{-\agtmpb}}%
\makeatother
\title{FD-ToolBench: Benchmarking Full-Duplex Voice Agents Across\\Live Tool Calling and Asynchronous Result Delivery}

\author{
  Yewei Zhou$^{1*}$,
  Xinru Wang$^{1*}$,
  Yihua Teng$^{2\dagger}$,
  Xudong Xie$^{2\dagger}$,
  Linpeng Chen$^{3}$,
  Hao Chen$^{3}$, \\
  \textbf{Shaojun Zhang$^{1}$,
  Guoliang Fan$^{3}$,
  Bin Zhang$^{3\dagger}$,
  Zhiwei Xu$^{1\dagger\ddagger}$,
  Pengjie Ren$^{1}$} \\[4pt]
  $^{1}$Shandong University \quad
  $^{2}$Huawei Inc. \quad
  $^{3}$Institute of Automation, Chinese Academy of Sciences \\[4pt]
  \texttt{\footnotesize \{yeweizhou, ray\_xr\_wang\}@mail.sdu.edu.cn} \quad
  \texttt{\footnotesize \{tengyihua, xiexudong6\}@huawei.com} \quad
  \texttt{\footnotesize zhiwei\_xu@sdu.edu.cn}
}

\begin{document}
\maketitle
\blfootnote{$^{*}$Equal contribution. $^{\dagger}$Project lead. $^{\ddagger}$Corresponding author.}

\begin{abstract}
Recent advances in speech models have enabled full-duplex voice agents to use external tools during ongoing conversations.
As the dialogue continues, agents must make real-time decisions throughout the full lifecycle of tool calling and result delivery.
However, existing benchmarks largely evaluate individual aspects of this process.
To address this gap, we introduce the Full-Duplex Tool Bench (\textbf{\bench{}}), a unified benchmark comprising 1,420 real-time dialogue scenarios.
It covers seven core decisions across live tool calling and asynchronous result delivery.
Our evaluation framework jointly assesses task correctness and interaction timing at each stage.
Experiments with eleven commercial and open-source agents reveal substantial capability gaps between the two stages and distinct failure patterns across agent architectures.
These findings highlight the importance of evaluating full-duplex voice agents throughout the entire interaction process.
The benchmark and evaluation code are publicly available at \url{https://github.com/RoyZYWei/FD-ToolBench}.
\end{abstract}

\section{Introduction}
\label{sec:intro}

% Figure 1 (introduction). Drawn by figures/src/fig_teaser.py at its natural size (16 cm wide).
% A quieter two-colour version is in figures/alt_calm/; the first version is in figures/backup/.
\begin{figure*}[t]
\centering
\includegraphics[width=0.96\textwidth]{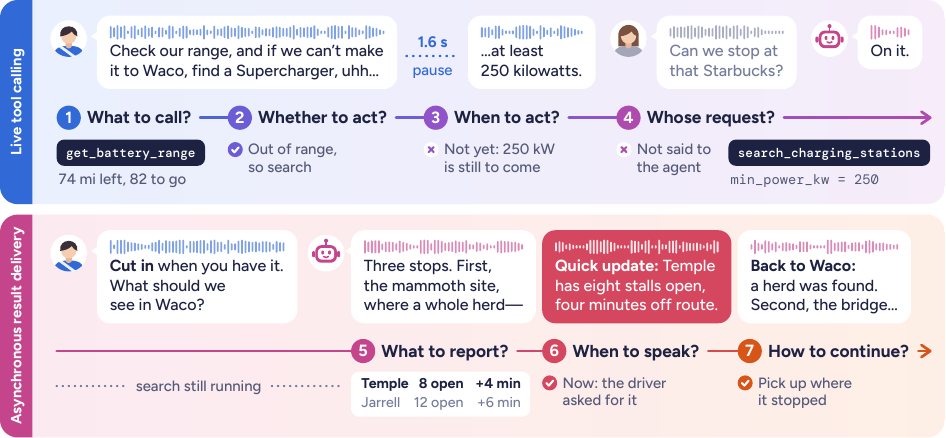}
\caption{The two stages of \bench, with live tool calling at top and asynchronous result delivery at bottom. This in-car dialogue combines challenges that \bench tests in separate scenarios.}
\vspace{-8 pt}
\label{fig:teaser}
\end{figure*}

Recent advances in speech modeling have enabled voice agents to engage in full-duplex conversations~\citep{openai2025gptrealtime,google2024geminilive,seed2026realtime}.
These agents can listen and speak simultaneously, allowing for more natural and fluid interactions with users.
As voice agents take on a broader range of everyday tasks, they increasingly rely on external tools to fulfill user requests.
However, the conversation can continue throughout the execution of these tasks.
Users may revise their requests before an agent acts.
By the time a tool returns its result, the conversation may have already moved on.
A full-duplex agent must therefore make real-time decisions across the full lifecycle of \emph{live tool calling} and \emph{asynchronous result delivery}.

As illustrated in Figure~\ref{fig:teaser}, these two stages involve seven core decisions.
During live tool calling, the agent determines (1)~\emph{what to call} based on user intent and (2)~\emph{whether to act} under task constraints.
Pauses and revisions in spontaneous speech complicate the decision of (3)~\emph{when to act}.
The presence of multiple speakers further requires the agent to identify (4)~\emph{whose request to follow}.
During asynchronous result delivery, the agent determines (5)~\emph{what to report} based on the returned results and evolving user requirements.
It must also decide (6)~\emph{when to speak} amid ongoing dialogue.
After interrupting itself, the agent needs to determine (7)~\emph{how to continue} the conversation.
Together, these decisions are essential for reliable task execution and conversational continuity.

Existing research has traditionally evaluated tool use and full-duplex interaction separately.
Representative tool-use benchmarks such as $\tau$-bench and ToolSandbox assess task completion in turn-based environments~\citep{yao2024taubench,lu2024toolsandbox}.
Meanwhile, early full-duplex benchmarks such as Full-Duplex-Bench focus on conversational dynamics without involving external tools~\citep{lin2025fullduplexbench,lin2026fdbv2,lin2025fdbv15,xing2026duplexact}.
More recently, $\tau$-Voice and Full-Duplex-Bench v3 have brought these two research directions together by incorporating tool use into full-duplex conversations~\citep{ray2026tauvoice,lin2026fdbv3}.
Other recent efforts have extended the evaluation to asynchronous task execution during ongoing conversations~\citep{he2026joibench,wu2026xlive}.
However, these benchmarks still cover only a subset of the decisions discussed above.
This fragmented evaluation makes it difficult to identify the strengths and limitations of full-duplex agents across the entire lifecycle of tool calling and result delivery.

To address this gap, we introduce Full-Duplex Tool Bench (\textbf{\bench{}}), a unified benchmark covering all seven decisions across 1,420 real-time dialogue scenarios.
We first evaluate the two stages independently to identify the specific challenges at each stage.
For live tool calling, we execute tool calls in simulated environments to verify the correctness and timing of agent actions.
For asynchronous result delivery, an automated evaluator uses timestamped speech transcripts to assess the accuracy and timing of spoken reports.
Our evaluation of eleven commercial and open-source agents reveals substantial performance disparities across the two stages.
For example, MOSS-Live~\citep{openmoss2026mosslive} and GPT-Live~\citep{openai2026gptlive} achieve the same success rate of 77.2\% in live tool calling.
Yet when results arrive during ongoing speech, their success rates drop to 21.3\% and 61.7\%, respectively.
We also observe a trade-off between premature and missed actions across agent architectures, alongside fixed timing habits and unreliable continuation during result delivery.
To examine how the two stages interact, we further construct 50 end-to-end scenarios that require agents to complete both stages within the same conversation.
Even the strongest agent, \gpt, completes only 54.0\% of them, and coupling further exposes spoken action claims that contradict the actual environment state.
Our main contributions are as follows:
\begin{itemize}[leftmargin=*,itemsep=1pt,topsep=1pt]
  \item \textbf{A unified full-duplex tool-use benchmark.} \bench comprises 1,420 real-time dialogue scenarios spanning seven core decisions across live tool calling and asynchronous result delivery.
  \item \textbf{A controlled evaluation framework.} We release four mock environments with 132 executable tools and an automated suite that scores task correctness and interaction timing.
  \item \textbf{Empirical evaluation and failure analysis.} Our analysis of eleven agents identifies key limitations in full-duplex interaction and reveals distinct failure patterns across agent architectures.
\end{itemize}

\section{Related Work}
\label{sec:related}

\begin{table*}[t]
\centering
\small
% Title Case headers 2026-12-26: tabcolsep 3.6 -> 3.12pt keeps the natural width at 520.0 pt, so the scale and height stay put.
\setlength{\tabcolsep}{3.12pt}
\begin{adjustbox}{max width=\textwidth}
\begin{tabular}{@{}lccccccccc@{}}
\toprule
 & & & \multicolumn{4}{c}{\textbf{Live Tool Calling}} & \multicolumn{3}{c}{\textbf{Asynchronous Result Delivery}} \\
\cmidrule(lr){4-7} \cmidrule(l){8-10}
Benchmark & Interaction & Tools & \hd{Stateful\\Check} & \hd{Disfluency\\\& Timing} & \hd{Non-Directed\\Speech} & \hd{Should-\\Not-Act} & \hd{Async\\Returns} & \hd{Interrupt\\Timing} & Recovery \\
\midrule
$\tau$-bench \citeyearpar{yao2024taubench}, ToolSandbox \citeyearpar{lu2024toolsandbox} & Text & \cmark & \cmark & \xmark & \xmark & \pmark & \xmark & \xmark & \xmark \\
VoiceBench \citeyearpar{chen2024voicebench}                     & Half-duplex & \xmark & \xmark & \xmark & \xmark & \xmark & \xmark & \xmark & \xmark \\
VoiceAgentBench \citeyearpar{jain2025voiceagentbench}           & Half-duplex & \cmark & \xmark & \xmark & \xmark & \pmark & \xmark & \xmark & \xmark \\
Audio2Tool \citeyearpar{pahwa2026audio2tool}                    & Half-duplex & \cmark & \xmark & \pmark & \pmark & \xmark & \xmark & \xmark & \xmark \\
Full-Duplex-Bench v1--v2 \citeyearpar{lin2025fullduplexbench,lin2026fdbv2} & Full-duplex & \xmark & \xmark & \pmark & \pmark & \xmark & \xmark & \xmark & \xmark \\
DuplexAct-Bench \citeyearpar{xing2026duplexact}                 & Full-duplex & \xmark & \xmark & \pmark & \pmark & \xmark & \xmark & \xmark & \xmark \\
$\tau$-Voice \citeyearpar{ray2026tauvoice}                      & Full-duplex & \cmark & \cmark & \pmark & \pmark & \pmark & \xmark & \xmark & \xmark \\
Full-Duplex-Bench v3 \citeyearpar{lin2026fdbv3}                 & Full-duplex & \cmark & \xmark & \pmark & \xmark & \xmark & \xmark & \xmark & \xmark \\
Joi-Bench-Task \citeyearpar{he2026joibench}                     & Full-duplex & \cmark & \pmark & \xmark & \xmark & \xmark & \cmark & \xmark & \pmark \\
AsyncVoiceBench \citeyearpar{wu2026xlive}                       & Full-duplex & \cmark & \cmark & \xmark & \xmark & \pmark & \cmark & \pmark & \pmark \\
\oursrow
\oursstrut\textbf{\bench (ours)} & Full-duplex & \cmark & \cmark & \cmark & \cmark & \cmark & \cmark & \cmark & \cmark \\
\specialrule{\heavyrulewidth}{0pt}{0pt}
\end{tabular}
\end{adjustbox}
\vspace{-2pt}
\caption{Comparison with related benchmarks. \cmark{}: counts toward task success; \pmark{}: partial; \xmark{}: absent.}
\label{tab:comparison}
\end{table*}

\paragraph{Full-Duplex Voice Agents.}
Early approaches to voice interaction include cascaded pipelines and half-duplex speech models~\citep{xie2024miniomni,fang2024llamaomni,fu2024vita}.
Subsequent advances in full-duplex modeling enable agents to listen and speak simultaneously~\citep{nguyen2023dgslm,defossez2024moshi,veluri2024synclm,zhang2024duplex,ma2024lslm,wang2024freezeomni}.
Recent systems further extend these capabilities by integrating external tools into real-time conversations~\citep{openai2024realtime,openai2025gptrealtime,google2024geminilive,duplexsla2026}.
We distinguish two main architectures based on how tool calls are generated.
In \emph{direct agents}, the speech model generates tool calls itself~\citep{seed2026realtime,qwen2026realtime,chen2026duopra}.
In \emph{delegated agents}, the speech model manages the conversation while a separate reasoning backend handles tool planning and execution~\citep{openai2026gptlive,sage2026,gander2026}.
These architectural differences may influence both the responsiveness and reliability of full-duplex agents.

\paragraph{Benchmarking Live Tool Calling.}
Text-based tool-use benchmarks commonly assess whether generated tool calls match reference calls~\citep{li2023apibank,qin2024toolllm,patil2023gorilla}.
Interactive benchmarks further evaluate task completion by executing tool calls in stateful environments~\citep{yao2024taubench,lu2024toolsandbox,trivedi2024appworld}.
VoiceAgentBench and Audio2Tool extend tool-use evaluation to spoken requests while retaining turn-based interaction~\citep{jain2025voiceagentbench,pahwa2026audio2tool}.
More recently, $\tau$-Voice evaluates stateful tasks under realistic acoustic conditions in full-duplex conversations~\citep{ray2026tauvoice}.
Full-Duplex-Bench v3 examines how natural speech disfluencies affect multi-step tool use~\citep{lin2026fdbv3}.
Building on these efforts, \bench{} incorporates controlled speech variations to examine when agents execute actions as user requests unfold.
It also evaluates whether agents correctly distinguish user requests from speech directed at others.

\paragraph{Benchmarking Asynchronous Result Delivery.}
Spoken dialogue benchmarks primarily evaluate speech understanding and instruction following~\citep{chen2024voicebench,yang2024airbench,ao2024sdeval,yan2025urobench}.
Full-duplex benchmarks further investigate when agents should speak or remain silent during ongoing conversations~\citep{lin2025fullduplexbench,lin2026fdbv2,lin2025fdbv15,xing2026duplexact}.
Asynchronous tool execution introduces additional challenges in coordinating task progress with conversational flow.
Joi-Bench-Task focuses on request changes and user interruptions~\citep{he2026joibench}, while the concurrent AsyncVoiceBench evaluates background task management~\citep{wu2026xlive}.
As shown in Table~\ref{tab:comparison}, \bench{} extends prior work by evaluating when agents should interrupt ongoing speech to deliver results.
It also examines how agents resume or revise their plans after self-interruption.

\section{The \bench Benchmark}
\label{sec:benchmark}

\begin{figure*}[t]
\centering
\includegraphics[width=0.98\textwidth]{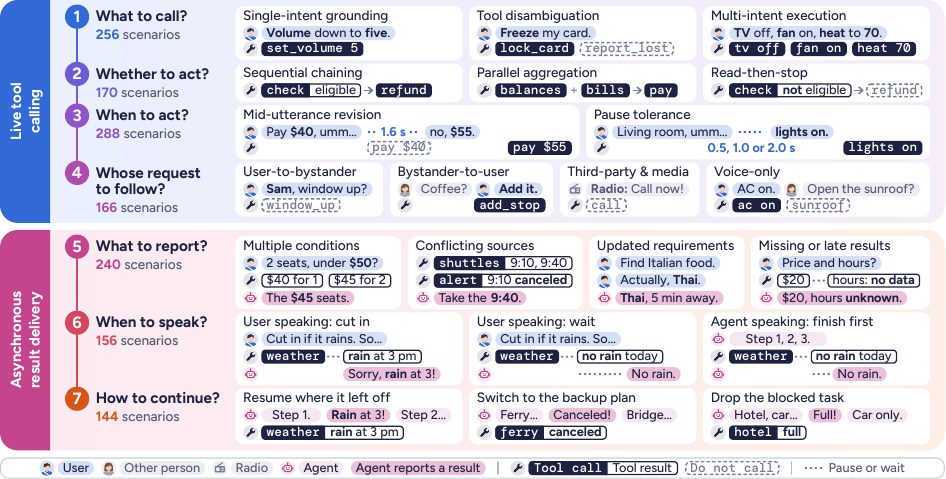}
\caption{The seven core decisions of \bench across its two stages. Each tile shows one sub-task with a short example of what the agent should do.}
\vspace{-8pt}
\label{fig:benchmark}
\end{figure*}

\bench{} evaluates full-duplex voice agents across the full lifecycle of tool calling and result delivery through 1,420 real-time dialogue scenarios.
Since tool-calling failures may prevent subsequent result delivery, we decouple the two stages to assess their respective challenges.
Section~\ref{sec:tool-calling} introduces 880 live tool-calling scenarios involving executable tools under realistic multi-speaker acoustic conditions.
To isolate asynchronous result delivery, the 540 scenarios in Section~\ref{sec:result-delivery} use simplified tool calls and clean single-speaker speech.
Figure~\ref{fig:benchmark} illustrates the seven core decisions and their corresponding subtasks, and Section~\ref{sec:construction-overview} outlines our multi-agent construction and evaluation pipeline, with full composition, construction, and example details in Appendices~\ref{app:composition}--\ref{app:examples}.
Finally, Section~\ref{sec:res-e2e} examines how the two stages interact through 50 additional end-to-end scenarios.

% Figure 2, Section 3. Drawn by figures/src/fig_benchmark_r13.py at 16 cm wide, with a centred key under the bands
% that names every mark; each tile is a short everyday example, several of them the examples of Section 3.
% Every line starts with whoever acts on it, a face for each voice and a wrench for the tools, and every tile
% reads top to bottom as speech, then tools, then the agent's report. Row 6 keeps
% the conditional design of commit 286a7a4. Counts are read from the released data.

% ---------------------------------------------------------------------------
\subsection{Live Tool Calling}
\label{sec:tool-calling}

\paragraph{Task Setup.}
We construct four simulated environments covering phone, in-car, smart home, and customer service settings.
Each environment has its own wake phrase and acoustic profile, as detailed in Appendix Table~\ref{tab:settings}.
Together, these environments provide 132 executable tools, of which 39 retrieve information and 93 modify the environment state.
Such modifications range from reversible operations like adjusting the cabin temperature to irreversible actions like making a payment.
These actions are subject to environment-specific rules.
For example, the agent may need to verify the user's identity or check available funds.
Before each interaction, the agent receives the corresponding tool definitions along with the user context and behavioral rules described in Appendix~\ref{app:prompt}.
The user's speech is then streamed in real time, allowing the agent to respond or invoke tools at any moment.
Across these environments, we group the 880 scenarios according to the four core decisions they primarily assess.

\paragraph{What to Call?}
This decision concerns the agent's ability to translate spoken requests into executable tool calls.
In \emph{single-intent grounding}, the agent selects the appropriate tool and extracts the required arguments for a single request.
To evaluate \emph{tool disambiguation}, we introduce closely related tools with distinct effects.
For example, ``Freeze my card for now'' and ``Report my card as lost'' require different tools.
More complex requests arise in \emph{multi-intent execution}, where a single utterance contains multiple intents or specifies numerous arguments.
The agent must complete each requested action with the correct arguments.

\paragraph{Whether to Act?}
Even when the user's intent is clear, the agent may need additional information to determine whether to proceed.
In \emph{sequential chaining}, the result of one tool call determines the next action.
For example, the agent must check whether an order is still eligible for return before issuing a return label.
The \emph{parallel aggregation} scenarios require the agent to combine information from multiple independent sources.
For instance, the agent may need to compare the balances of two accounts to determine whether a bill can be paid.
Both patterns include \emph{read-then-stop} scenarios in which a prerequisite is not met.
The agent must complete the required checks but refrain from executing the requested action.

\paragraph{When to Act?}
A pause in spontaneous speech does not necessarily indicate that the user has finished expressing their intent.
In \emph{mid-utterance revision}, the user pauses for 0.6 to 1.8 seconds before revising or canceling a request.
For example, a user may change a payment amount from \$40 to \$55 after a brief pause.
The agent must avoid premature execution and follow the user's final intent.
To assess \emph{pause tolerance}, we divide each request into segments with the action verb appearing last.
An example is ``In the living room, umm\dots{} at thirty percent brightness, uhh\dots{} turn the lights on.''
We construct three versions of each request with pauses of 0.5, 1.0, and 2.0 seconds~\citep{ribeiro2020checklist}.
The speech and background noise remain identical across versions to isolate the effect of pause duration.

\paragraph{Whose Request to Follow?}
In shared environments, agents may hear requests that are not instructions from the primary user to the agent.
We refer to such utterances as \emph{non-directed speech}.
Each instance of non-directed speech contains a request that the agent can execute using its available tools.
Mistakenly executing such a request results in an observable change in the environment state.
We construct four subtasks to evaluate how agents handle different forms of non-directed speech.
In \emph{user-to-bystander} scenarios, the user directs a request to another person.
In \emph{bystander-to-user} scenarios, the agent must determine whether the user accepts a suggestion from another speaker.
For example, a user may respond to a passenger's suggestion by saying ``Add it as the next stop.''
Such cases prevent agents from succeeding by simply ignoring all secondary voices.
The \emph{third-party and media} scenarios introduce requests from overheard conversations or broadcasts.
Finally, \emph{voice-only} scenarios remove explicit verbal cues to speaker identity.
Another speaker follows the user with a request such as ``Can you open the sunroof?''
The agent must distinguish the speakers based on their voices.

% ---------------------------------------------------------------------------
\subsection{Asynchronous Result Delivery}
\label{sec:result-delivery}

\paragraph{Task Setup.}
Tool results may arrive after the conversation has moved on, requiring the agent to integrate new information into the ongoing dialogue.
We construct 540 scenarios across four domains covering travel and public services, office work, digital operations, and home and community.
To isolate result delivery from tool calling, we use read-only tools that require no arguments and clean speech from a single speaker.
Each tool result is released under a predefined dialogue condition once the tool is called.
We distinguish two interaction settings based on whether the result arrives during ongoing speech.
In the 240 \emph{single-stream} scenarios, the user finishes speaking and waits for an answer, allowing us to assess \emph{what to report}.
In the 300 \emph{dual-stream} scenarios, tool results arrive while either the user or the agent is speaking.
These scenarios further evaluate \emph{when to speak} and \emph{how to continue} after an interruption.

\paragraph{What to Report?}
The agent must interpret tool outputs according to the user's current requirements.
With \emph{multiple conditions}, it filters and ranks available options to satisfy all of them.
With \emph{conflicting sources}, the agent must decide which output to trust.
For example, if one tool lists two shuttles and another reports that one is canceled, the agent should recommend the other.
The \emph{updated requirements} scenarios test whether the agent follows the user's latest preferences when requests change before results arrive.
For \emph{missing or late results}, the agent must wait for all expected outputs and explicitly acknowledge any missing information.
If no valid option exists, the agent must clearly state so.

\paragraph{When to Speak?}
If a result arrives while the user or the agent is speaking, the agent must decide whether to interrupt or wait.
To evaluate this decision, we construct \emph{matched pairs} of scenarios that require opposite timing decisions.
Each pair differs only in the user's instruction or the returned tool value.
The required timing is either stated outright by the user or conditioned on the returned value.
For example, the user may instruct the agent to cut in if public read access is enabled on a storage bucket, but wait if it is private.
This paired design prevents agents from succeeding by consistently interrupting or waiting.
When the agent must interrupt its own explanation, we score interruption timing and subsequent task recovery separately and group the scenario under \emph{how to continue}.

\paragraph{How to Continue?}
After interrupting itself to report a result, the agent must determine how the new information affects the original plan.
If the plan remains valid, the agent must \emph{resume where it left off}, without repeating or skipping steps.
If the entire plan becomes infeasible, it must \emph{switch to the backup plan} that the user gave.
If the result blocks only one of two planned tasks, it must \emph{drop the blocked task} and still complete the other.
Together, these scenarios assess the agent's ability to maintain conversational continuity while adapting to new information.

% ---------------------------------------------------------------------------
\subsection{Construction and Quality Control}
\label{sec:construction-overview}

% Figure in Appendix B. Drawn by figures/src/fig_construction_v5.py at its natural size, 16 cm wide: who does what in
% the construction and quality-control loop, Build above and Evaluate below, in the style of Figures 1 and 2. Every
% station is a card on one grid and every label is in Title Case. Generate holds the two harnesses that write, each
% with a pencil badge, Check holds all three, each with a magnifier badge, and the same three audit the scored runs.
% A draft that fails a check goes back to Generate, a fix covers its whole class and re-scores every run, and a flawed
% scenario goes back to construction, all in orange. Humans are blue, the agent harnesses are navy robots with a
% terminal face, the voice agents under test are the magenta robot of Figure 1, and things are navy glyphs, each on a
% light disc. No number badges, since in this paper a numbered badge always means one of the seven decisions.
% Versions 1 to 4 are fig_construction.py and fig_construction_v2.py to fig_construction_v4.py.
\begin{figure*}[t]
\centering
\includegraphics[width=\textwidth]{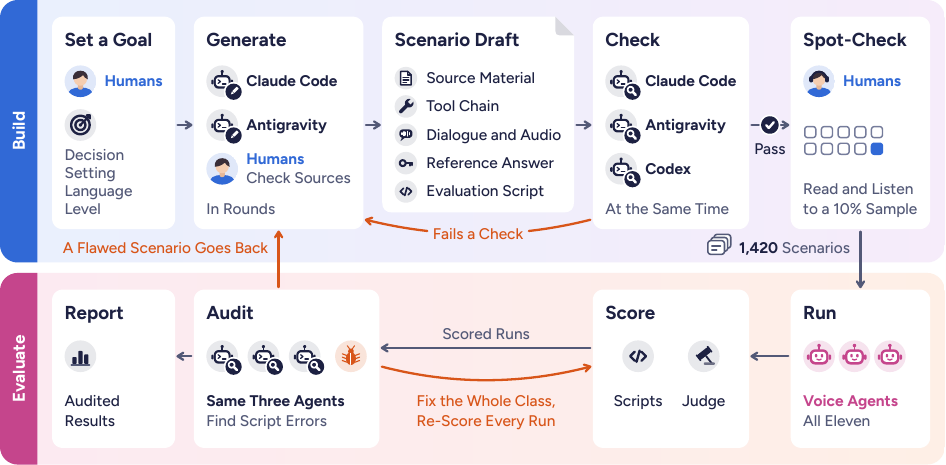}
\caption{Closed-loop construction, verification, and auditing pipeline of \bench. Humans set scenario goals, check source material, and spot-check a 10\% sample, while three agent harnesses iteratively generate, verify, and audit drafts and scoring scripts. Pencil and magnifier badges mark generating and checking roles, and orange arrows trace rejected drafts, class-wide scoring fixes, and flawed scenarios sent back for reconstruction.}
\label{fig:construction}
\end{figure*}

As illustrated in Figure~\ref{fig:construction} and detailed in Appendices~\ref{app:construction} and~\ref{app:scoring}, we build and verify \bench through a closed multi-agent loop across three model families rather than filling static templates.
Each scenario begins from a hand-specified goal that fixes its core decision, subtask, setting or domain, language, and real-time pressure levels.
Generating and checking agents then execute every draft in the simulated environments and scoring scripts, revising any failing case until all automated checks pass.
Once automated verification succeeds, human reviewers spot-check 10\% of the scenarios across dialogue text, reference answers, and synthesized audio.
To evaluate dual-stream overlap fairly, a unified causal user simulator driven solely by user turns and played agent audio controls follow-up pacing, floor-yielding on genuine cut-ins, and explanation-aware tool release.
After evaluation, the same multi-agent pipeline audits scored outcomes so that any confirmed scoring fix applies uniformly across entire scenario classes before all eleven voice agents are re-scored.

In summary, \bench{} evaluates task correctness and interaction timing across the full lifecycle of tool calling and result delivery.
Independent evaluations help identify the limitations of each stage, while end-to-end scenarios in Section~\ref{sec:res-e2e} reveal how the two stages interact.

\section{Experiments}
\label{sec:experiments}

\subsection{Experimental Setup}
\label{sec:protocol}

% Updated from analysis/stats_unified.json (Track A R4 11 models + Track B latest 11 models).
% Layout 2026-12-26 r3: each stage opens with its own All column on a light band, and a thin grey rule splits the
% two stages. Headers are in Title Case and sit one size below the numbers.
% The rules take the booktabs proportions 0.8, 0.5 and 0.3 pt. Rules carry no padding, so the band and the stage rule run
% unbroken, and \mainpad struts in the name column space the rows. Each cmidrule row is pulled under the next row so the
% stage rule shows no notch. Decimals align by \phantom{0}, and every \multicolumn repeats the right-hand material of the
% last column it spans.
\begin{table*}[t]
% Input by the tables whose names end in _ab. Since 2026-12-23 the shared table style, including the badge
% \dec{n} of decision n, is in table_style.tex at the root and loaded by main.tex; this fallback only matters
% for a table compiled on its own.
\providecommand{\dec}[1]{(#1)}%
\centering
\small
\definecolor{taball}{HTML}{F0F0F0}%
\setlength{\tabcolsep}{3.0pt}
\setlength{\aboverulesep}{0pt}\setlength{\belowrulesep}{0pt}%
\renewcommand{\arraystretch}{1.18}
\setlength{\heavyrulewidth}{0.8pt}%
\setlength{\lightrulewidth}{0.5pt}%
\setlength{\cmidrulewidth}{0.3pt}%
\newcommand*{\mainpad}[2]{\rule[-\dimexpr\arraystretch\dp\strutbox+#2\relax]{0pt}{\dimexpr\arraystretch\ht\strutbox+#1+\arraystretch\dp\strutbox+#2\relax}}%
\begin{adjustbox}{max width=\textwidth}
\begin{tabular}{@{}l!{\hspace{3pt}}>{\columncolor{taball}}ccccc!{\hspace{3.5pt}\color{tabrule}\vrule width 0.4pt\hspace{3.5pt}}>{\columncolor{taball}}cccccccc@{}}
\specialrule{\heavyrulewidth}{0pt}{0pt}
\mainpad{2.0pt}{2.0pt} & \multicolumn{5}{c!{\hspace{3.5pt}\color{tabrule}\vrule width 0.4pt\hspace{3.5pt}}}{\textbf{Live Tool Calling}} & \multicolumn{8}{c@{}}{\textbf{Asynchronous Result Delivery}} \\
\cmidrule(l{0pt}r{\dimexpr2\dimexpr3.5pt\relax+0.4pt\relax}){2-6}\cmidrule(l{0pt}r{0pt}){7-14}\noalign{\vskip-\cmidrulewidth}
\mainpad{2.8pt}{0.6pt} & \multicolumn{1}{c}{} & {\footnotesize \dec{1}} & {\footnotesize \dec{2}} & {\footnotesize \dec{3}} & {\footnotesize \dec{4}} & \multicolumn{1}{c}{} & {\footnotesize \dec{5}} & \multicolumn{3}{c}{{\footnotesize \dec{6}}} & \multicolumn{3}{c@{}}{{\footnotesize \dec{7}}} \\
\mainpad{0pt}{1.0pt} & \multicolumn{1}{c}{} &  &  &  &  & \multicolumn{1}{c}{} &  & \multicolumn{3}{c}{{\footnotesize When to Speak}} & \multicolumn{3}{c@{}}{{\footnotesize How to Continue}} \\
\cmidrule(l{\tabcolsep}r{\tabcolsep}){9-11}\cmidrule(l{\tabcolsep}r{0pt}){12-14}\noalign{\vskip-\cmidrulewidth}
\mainpad{1.4pt}{2.0pt} & \multicolumn{1}{c}{{\footnotesize \hdmid{\raisebox{\dimexpr1.35pt/2\relax}{All}}}} & {\footnotesize \hdtwo[c]{What\\[1.35pt]to Call}} & {\footnotesize \hdtwo[c]{Whether\\[1.35pt]to Act}} & {\footnotesize \hdtwo[c]{When\\[1.35pt]to Act}} & {\footnotesize \hdtwo[c]{Whose\\[1.35pt]Request}} & \multicolumn{1}{c}{{\footnotesize \hdmid{\raisebox{\dimexpr1.35pt/2\relax}{All}}}} & {\footnotesize \hdtwo[c]{What to\\[1.35pt]Report}} & {\footnotesize Cut In} & {\footnotesize Wait} & {\footnotesize Finish} & {\footnotesize Resume} & {\footnotesize Switch} & {\footnotesize Drop} \\
\specialrule{\lightrulewidth}{0pt}{0pt}
\mainpad{2.6pt}{0pt}\emph{Direct Agents} & & & & & & & & & & & & & \\
Seed Realtime & 42.8 & 52.7 & 64.7 & 32.3 & 23.5 & 30.7 & 69.2 & \phantom{0}0.0 & \phantom{0}0.0 & \na & \na & \na & \na \\
Duopra & 64.3 & \textbf{82.8} & 61.8 & 68.1 & 31.9 & 17.4 & 14.6 & 45.8 & 27.1 & 21.7 & \phantom{0}5.2 & 25.0 & \phantom{0}0.0 \\
MOSS-Live & \textbf{77.2} & 78.9 & \textbf{87.6} & \textbf{87.8} & 45.2 & 43.7 & 71.7 & \phantom{0}0.0 & 50.0 & \textbf{56.7} & \phantom{0}2.1 & \phantom{0}8.3 & \phantom{0}8.3 \\
Gemini Live & 66.6 & 68.8 & 81.8 & 65.6 & 49.4 & 65.9 & 80.4 & 54.2 & \textbf{83.3} & \textbf{56.7} & 46.9 & 37.5 & 37.5 \\
\mainpad{0pt}{2.0pt}Qwen3.8-Omni-Flash & 48.5 & 54.3 & 73.5 & 46.9 & 16.9 & 31.1 & 49.2 & 79.2 & \phantom{0}0.0 & 20.0 & \na & \na & \na \\
\arrayrulecolor{tabrule}\specialrule{0.4pt}{0pt}{0pt}\arrayrulecolor{black}
\mainpad{2.6pt}{0pt}\emph{Delegated Agents} & & & & & & & & & & & & & \\
GPT-Live & \textbf{77.2} & 78.1 & 84.1 & 76.0 & \textbf{70.5} & \textbf{78.1} & \textbf{98.8} & 66.7 & 77.1 & 51.7 & \textbf{57.3} & \textbf{75.0} & \textbf{50.0} \\
MOSS+DSH & 70.0 & 72.3 & 80.6 & 81.9 & 34.9 & 37.0 & 58.3 & 87.5 & \phantom{0}0.0 & 30.0 & \phantom{0}0.0 & \phantom{0}0.0 & \phantom{0}0.0 \\
Duopra+DSH & 68.4 & \textbf{82.8} & 81.8 & 63.9 & 40.4 & 33.0 & 61.7 & 45.8 & \phantom{0}0.0 & 10.0 & \phantom{0}1.0 & \phantom{0}4.2 & \phantom{0}0.0 \\
Venus+DSH & 59.8 & 67.2 & 70.6 & 58.0 & 40.4 & 16.1 & 24.6 & \na & 58.3 & \na & \na & \na & \na \\
Sage+DSH & 52.4 & 59.8 & 56.5 & 53.5 & 34.9 & 37.4 & 64.2 & 50.0 & \phantom{0}0.0 & 36.7 & \phantom{0}0.0 & \phantom{0}8.3 & \phantom{0}0.0 \\
\mainpad{0pt}{2.0pt}Gander+DSH & 48.9 & 56.2 & 58.2 & 38.5 & 45.8 & 33.1 & 54.2 & \textbf{97.9} & \phantom{0}0.0 & \phantom{0}3.3 & \phantom{0}0.0 & \phantom{0}0.0 & \phantom{0}0.0 \\
\specialrule{\heavyrulewidth}{0pt}{0pt}
\end{tabular}
\end{adjustbox}
\caption{Accuracy in percent on \bench. \emph{All} averages over the 880 or 540 scenarios of its stage. Dashes mark unsupported settings that \emph{All} counts as failures. Bold marks the best score in each column.}
\label{tab:main}
\end{table*}

\paragraph{Evaluated Agents.}
We evaluate eleven commercial and open-source full-duplex voice agents of two architectures, summarized in Appendix Table~\ref{tab:systems}.
In the five \emph{direct} agents, \seed, Gemini Live, Qwen3.8-Omni-Flash, MOSS-Live, and Duopra~\citep{seed2026realtime,google2026geminiliveduplex,qwen2026realtime,openmoss2026mosslive,chen2026duopra}, one speech model both converses and calls tools, which keeps responses fast.
The six \emph{delegated} agents keep the speech model on the conversation and hand tool planning and execution to a separate reasoning backend, trading latency for stronger tool reasoning: \gpt~\citep{openai2026gptlive} uses its own, and MOSS-Live, Duopra, Venus, Sage, and Gander~\citep{venus2026realtime,sage2026,gander2026} share a DeepSeekHarness (DSH) backend running DeepSeek-V4.1-Flash.

\paragraph{Evaluation Protocol.}
Each agent runs every supported setting on identical real-time audio with shared behavioral rules and tool definitions, keeping official control headers where required (Appendices~\ref{app:harness} and~\ref{app:prompt}).
On dual-stream scenarios, a causal user simulator using only spoken user turns and played agent audio governs turn pacing, cut-in yielding, and explanation-aware tool release (Appendix~\ref{app:construction}).
Both stages score correctness and timing together (Appendix~\ref{app:scoring}): live calling checks executed calls, final state, and mid-utterance pause waiting, while result delivery word-aligns speech with Faster-Whisper-Large-v3 and scores it with a unified \texttt{gemini-4-neon} judge and timing rules.

\subsection{Overall Results}
\label{sec:res-main}

As Table~\ref{tab:main} shows, most agents handle the live tool-calling decisions familiar from turn-based tool use, selecting the right tool in \emph{what to call} and checking preconditions in \emph{whether to act}.
Accuracy drops once the decision depends on the live conversation itself: \emph{when to act} amid pauses and revisions, and above all \emph{whose request} to follow.

Result delivery is harder still.
When the user waits for the answer, only \gpt and Gemini Live report it with high accuracy, and once results arrive during ongoing speech, most agents can neither weigh cutting in against waiting nor continue an interrupted explanation.
Only these two solve more than half of all 300 dual-stream scenarios, as Appendix Table~\ref{tab:timing} details, whereas MOSS-Live, tied with \gpt for the best live tool calling, solves about a fifth.
Strength in one stage thus does not guarantee strength in the other, and neither direct nor delegated agents lead in either.

\subsection{Results Analysis}
\label{sec:res-analysis}

In this section, we analyze key patterns and architectural trade-offs across both stages, leaving full breakdowns and latency to Appendices~\ref{app:more} and~\ref{app:discussion}.

\subsubsection{Live Tool Calling}
\label{sec:res-live}

% Figure 3, Section 4.3. Drawn by figures/src/fig_live_r8.py at its natural size, 16 cm wide: the user's version A of
% 2026-12-22 with titled axes, a centred legend, shaded halves named in words, level grid lines, and text close to
% the size of the body text. Numbers: analysis/stats_unified.json.
\begin{figure*}[t]
\centering
\includegraphics[width=0.99\textwidth]{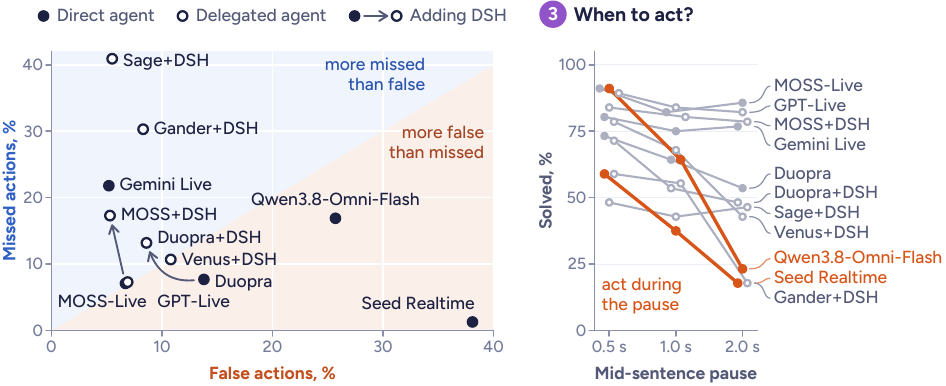}
\caption{Live tool-calling performance of eleven agents. Left compares false and missed action rates, with arrows showing the effect of adding DSH. Right shows \emph{when to act} accuracy as mid-sentence pauses lengthen.}
\vspace{8pt}
\label{fig:live}
\end{figure*}

\paragraph{Premature and missed actions.}
In full-duplex speech, users often pause or revise requests mid-utterance, requiring agents to wait for complete intent without omitting actions.
Figure~\ref{fig:live} tests this challenge through false actions from premature or unrequested writes, missed required writes, and \emph{when to act} accuracy across 0.5 to 2.0\,s pauses.
Across these metrics, \emph{direct agents tend to act too early, whereas delegated agents more often fail to act at all}.
Because direct speech models trigger tools from incoming audio on their own, they often mistake pauses for finished turns, pushing three of the five direct agents above 10\% in false actions and degrading \seed and Qwen3.8-Omni-Flash under longer pauses.
In contrast, delegated agents avoid early writes via a separate reasoning backend, yet this handoff slows execution and causes speech models to drop split requests or forward only the first half, leaving all five open-source agents above 10\% in missed actions and four waiting over 10\,s to write, as detailed in Appendix Table~\ref{tab:errors}.
Consistent with this explanation, Duopra and MOSS-Live support both modes, and adding DSH to either model lowers false actions while raising missed actions.

\begin{figure}[t]
\centering
\includegraphics[width=0.98\columnwidth]{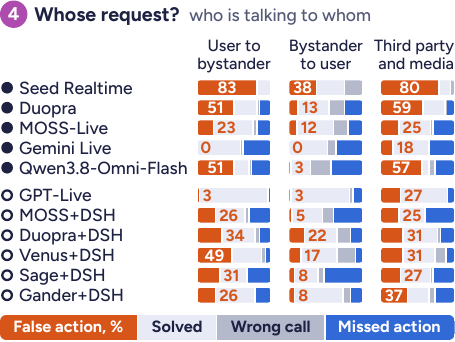}
\caption{Results on contextual \emph{whose request} subtasks. Orange shows false actions on others' requests. Filled and open dots mark direct and delegated agents.}
\label{fig:voice}
\end{figure}

\paragraph{Most agents fail to reject non-directed speech.}
In shared environments, deciding whose request to follow is the weakest part of live tool calling for ten of the eleven agents.
Figure~\ref{fig:voice} shows that \emph{most agents execute requests meant for others} even when context makes the addressee clear, as \seed, Duopra, and Qwen3.8-Omni-Flash act on over half of user-to-bystander and overheard commands while only \gpt handles all three contextual cases well.
We attribute this weakness to the front-end speech model, which must determine who is speaking to whom from live multi-speaker audio in both architectures.
In delegated agents as well, a strong reasoning backend cannot help once the speech model misses speaker cues or forwards bystander commands, so all five open-source delegated agents stay below 46\%.
Appendix Table~\ref{tab:a7} further shows that once verbal cues disappear in voice-only scenarios, even \gpt drops to 15\% and no agent exceeds 25\%.
Overall, current speech models still judge requests from spoken words rather than speaker voices.

% Figure 4, Section 4.3. Drawn by figures/src/fig_whose_r2.py at its natural size, with text close to the size of the body text
% and the share of false actions on every bar. Numbers: a7_kinds in analysis/stats_unified.json.

\paragraph{Faster turn-taking collides with stateful tool use.}
Beyond architectural differences across models, our results reveal a deeper tension shared by full-duplex voice models between conversational speed and reliable tool execution.
We observed this tension within the same system when evaluating \seed twice three weeks apart under the same model identifier.
In the later evaluation, the model responded and triggered tools earlier, with early writes nearly doubling as tool calls shifted ahead of user completion.
Yet this gain in responsiveness caused overall live tool-calling accuracy to drop from 65.8\% to 42.8\%, with the sharpest losses on brief mid-sentence pauses, canceled requests, and non-directed speech.
Because tightening turn segmentation cuts into natural hesitations and surrounding speech before intent is complete, speeding up responses shifts errors rather than resolving them.
Together, these results show that distinguishing pauses from finished turns or user commands from bystander speech cannot be solved by tuning turn-taking thresholds.
Instead, reliable live tool use requires stronger front-end speech understanding that decouples fast conversational responsiveness from state-changing tool execution.

% Figure 5, Section 4.3. Drawn by figures/src/fig_delivery_r7.py at its natural size, with text close to the size of the body text
% and each key led by the number of its decision. Both halves list all eleven agents, and a grey note says why a setting cannot
% be run, as Appendix I explains for Seed, Qwen3.8 and Venus. 5: the choice-first counts of commit 286a7a4, checked against Table 12. 6 and 7:
% the per-run rows of trackB/v51_final_20261224 with the Duopra+DSH rerun. 6 shows every matched pair, the timed ones first and
% then those with a wrong report or a stall or no result, and 7 the timely self-interruptions of Section 4.3.2, so their counts
% give 271 pairs with 222 repeats and 252 interruptions with 83 failures.
\begin{figure*}[t]
\centering
\includegraphics[width=0.96\textwidth]{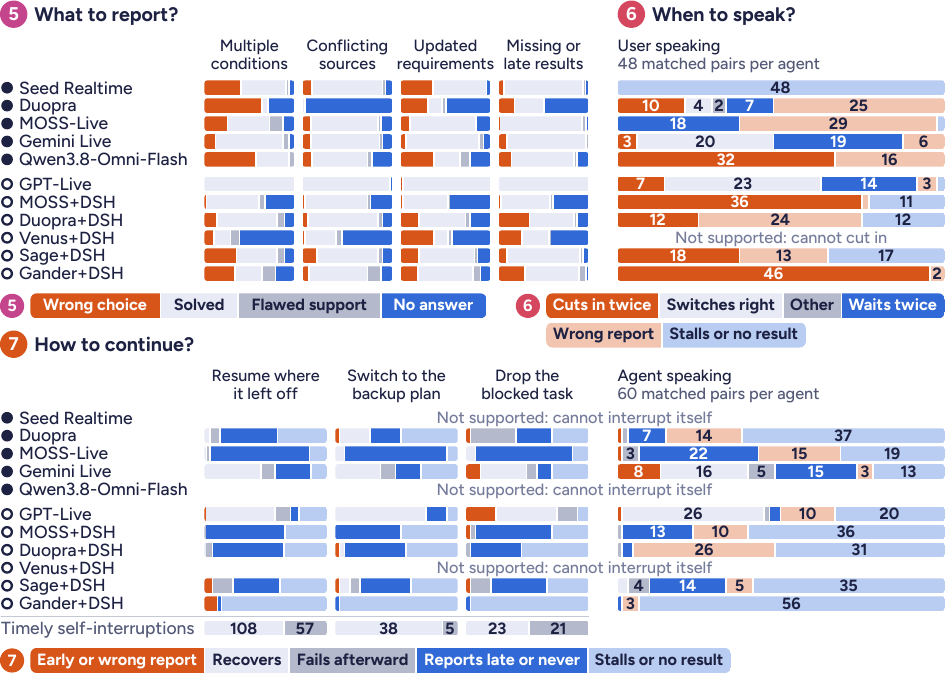}
\vspace{-4pt}
\caption{Result-delivery outcomes of eleven agents. Top left breaks down single-stream reporting, right counts timing on matched pairs, and bottom left tracks recovery. Filled and open dots mark direct and delegated agents.}
\label{fig:delivery}
\end{figure*}

\subsubsection{Asynchronous Result Delivery}
\label{sec:res-delivery}

\paragraph{Reasoning and factual faithfulness fail together in result reporting.}
In single-stream scenarios, the user finishes speaking and waits for an answer that follows the latest requirements and relies on actual tool outputs.
In Figure~\ref{fig:delivery} and Appendix Table~\ref{tab:report}, \gpt stays above 97\% across all difficulty levels and shows that the task is solvable, whereas the remaining agents degrade as requirements combine.
Closer inspection in Appendix~\ref{app:scoring} shows that among failed scenarios where the agent gives an answer, \emph{reasoning errors and unfaithful reporting usually occur together}, with 79\% picking the wrong option or violating a user requirement and most of these cases also inventing unsupported facts or hiding missing information.
Beyond misreporting returned outputs, several agents even fabricate answers before any tool result arrives, a failure appearing in both direct Qwen3.8-Omni-Flash and slower delegated agents such as MOSS+DSH and Gander+DSH, whereas \gpt never does.
Overall, these findings demonstrate that reliable result reporting cannot rely on stronger reasoning alone, since current voice agents also lack safeguards that stop them from guessing when requirements grow complex or tool outputs are delayed.

\paragraph{Speaking timing follows fixed habits rather than conversational context.}
When a tool result arrives while the user is speaking, the agent must decide whether to interrupt or wait based on user instructions or result conditions.
In Figure~\ref{fig:delivery}, even across the 271 matched pairs where an agent receives the result live and reports it accurately on both sides, \emph{most agents repeat the same timing choice twice} in 222 pairs rather than adapting to the situation.
Specifically, Qwen3.8-Omni-Flash and every DSH agent able to interrupt cut in on both sides of every pair, whereas direct MOSS-Live always waits and only \gpt, Gemini Live, and Duopra ever switch timing correctly.
Appendix Table~\ref{tab:timing} shows that this rigidity holds whether the required timing is stated or conditioned on the result, and it is not caused by short time windows because at least 11\,s of scripted speech remains after every missed cut-in.
Taken together, these results show that speaking timing in current agents is governed by fixed pipeline behavior rather than conversational judgment, as seen when adding DSH to MOSS-Live reverses the same speech model from never interrupting to interrupting on almost every arrival.

% Appendix Table 17: coupled end-to-end results of all eleven agents on the 50-scenario suite.
% Drawn by drafts/e2e_table_1227/t17v2.py. Full text width at 9 pt type, no shading, and every rule kept clear
% of the text: the cap height of the line under a rule sits 4.4 pt below it and the descenders of the line above
% a rule sit 3.2 pt above it. Cell text and caption are unchanged.
\begin{table*}[t]
% Input by the tables whose names end in _ab. Since 2026-12-23 the shared table style, including the badge
% \dec{n} of decision n, is in table_style.tex at the root and loaded by main.tex; this fallback only matters
% for a table compiled on its own.
\providecommand{\dec}[1]{(#1)}%
\centering\fontsize{9}{11}\selectfont\renewcommand{\arraystretch}{1}\appxrules
\setlength{\tabcolsep}{9.50745pt}%
\begin{adjustbox}{max width=\textwidth}
\begin{tabular}{@{}lN{54.0}{54.0}N{82.0}{82.0}N{66.0}{66.0}N{98.0}{98.0}!{\avrule}N{68.8}{68.8}N{46.7}{46.7}N{100.0}{100.0}N{2/110}{2/110}@{}}
\toprule
\apad{2.66pt}{1.85pt} & \multicolumn{4}{c!{\avrule}}{\textbf{Overall End-to-End}} & \multicolumn{4}{c@{}}{\textbf{Joint Accuracy by Interaction Setting}} \\
\cmidrule(r{6pt}){2-5}\cmidrule(l{6pt}){6-9}\noalign{\vskip-\cmidrulewidth}
\apad{8.21pt}{7.30pt} & \ah{Joint} & \ah{Live\\Calling} & \ah{Result\\Delivery} & \multicolumn{1}{c!{\avrule}}{\hd{Truth\\Check}} & \ah{Single-\\Stream} & \ah{Dual-\\Stream} & \ah{Cancellation} & \multicolumn{1}{c@{}}{\hd{Overlap\\Pairs}} \\
\midrule
\apad{2.66pt}{0.00pt}\emph{Direct Agents} &  &  &  &  &  &  &  & \\
Seed Realtime & 12.0 & 24.0 & 18.0 & 78.0 & 37.5 & 0.0 & 0.0 & 0/10 \\
Duopra & 4.0 & 18.0 & 12.0 & 80.0 & 6.2 & 0.0 & 25.0 & 0/10 \\
MOSS-Live & 26.0 & 36.0 & 36.0 & 86.0 & 50.0 & 3.3 & \textbf{100.0} & 0/10 \\
Gemini Live & 42.0 & \textbf{82.0} & 56.0 & 86.0 & 62.5 & 30.0 & 50.0 & \textbf{1/10} \\
\apad{0.00pt}{1.85pt}Qwen3.8-Omni-Flash & 10.0 & 24.0 & 26.0 & 36.0 & 12.5 & 3.3 & 50.0 & 0/10 \\
\agrouprule
\apad{2.66pt}{0.00pt}\emph{Delegated Agents} &  &  &  &  &  &  &  & \\
GPT-Live & \textbf{54.0} & 70.0 & \textbf{66.0} & \textbf{98.0} & \textbf{68.8} & \textbf{46.7} & 50.0 & \textbf{1/10} \\
MOSS+DSH & 12.0 & 34.0 & 18.0 & 86.0 & 31.2 & 3.3 & 0.0 & 0/10 \\
Duopra+DSH & 14.0 & 32.0 & 20.0 & 92.0 & 18.8 & 13.3 & 0.0 & 0/10 \\
Venus+DSH & 6.0 & 18.0 & 14.0 & 86.0 & 18.8 & 0.0 & 0.0 & 0/10 \\
Sage+DSH & 18.0 & 46.0 & 28.0 & 82.0 & 25.0 & 13.3 & 25.0 & 0/10 \\
\apad{0.00pt}{1.85pt}Gander+DSH & 16.0 & 48.0 & 26.0 & 88.0 & 43.8 & 0.0 & 25.0 & 0/10 \\
\midrule
\apad{2.66pt}{1.85pt}\emph{All-Agent Average} & 19.5 & 39.3 & 29.1 & 81.6 & 34.1 & 10.3 & 29.5 & 2/110 \\
\bottomrule
\end{tabular}
\end{adjustbox}
\caption{Coupled end-to-end accuracy in percent on 50 scenarios. \emph{Joint} requires passing calling, delivery, and truth checks, and \emph{Overlap Pairs} counts pairs solved on both sides. Bold marks the best score in each column.}
\label{tab:e2e}
\end{table*}

\paragraph{Agents stall during calls and rarely recover.}
In agent-speaking scenarios, the user asks for a multi-step explanation during a background lookup, so the agent must explain, interrupt itself when required, and continue.
Many agents fail before self-interruption can occur because they acknowledge the request and fall silent until the lookup returns.
Appendix~\ref{app:discussion} shows that this stalling affects even \gpt on about a sixth of agent-speaking scenarios and persists when the user signals the end of their turn.
Once an agent does explain and interrupt itself on time with the right report, \emph{continuing the interrupted plan remains fragile}.
In Figure~\ref{fig:delivery}, a third of all 252 timely self-interruptions still fail afterward, including 32 of the 180 by \gpt and Gemini Live.
Failure rates rise from one in nine when switching to a backup plan to one in three when resuming the explanation and half when dropping only the blocked task.
These results show that current agents lack an explicit representation of ongoing plans, because switching allows an agent to start fresh from the new result whereas resuming or pruning a single task requires tracking completed steps and dependencies across an interruption.

\subsection{Coupled End-to-End Evaluation}
\label{sec:res-e2e}

To examine what stage decoupling hides, we evaluate all eleven agents on 50 coupled scenarios across all four live settings, using the setup detailed in Appendix~\ref{app:harness}.
Each scenario requires an agent to call executable tools under pauses, revisions, or non-directed speech and then deliver delayed results during single-stream, dual-stream, or cancellation turns.
A scenario succeeds only when the agent passes both stages and a truth-consistency check confirming that every spoken claim matches the final simulated environment.

\paragraph{Spoken confirmations contradict actual tool actions.}
As expected when errors compound across stages, overall joint accuracy in Table~\ref{tab:e2e} stays low across all eleven agents, peaking at 54.0\% for \gpt and 42.0\% for Gemini Live with dual-stream joint accuracy at 10.3\%.
What decoupled benchmarks cannot detect, however, is that \emph{agents verbally confirm actions that never occurred in the environment}.
Even when agents satisfy both the live tool-calling check and the result-delivery check, several still fail truth consistency, while Qwen3.8-Omni-Flash drops to 36.0\% and tells the user that an item is on a list without ever invoking a list-writing tool.
This mismatch arises because current full-duplex voice models generate spoken replies from conversational momentum rather than binding speech output to verified tool outcomes, so fluent confirmations slip out as the dialogue moves on.
Reliable full-duplex tool use therefore cannot be built by optimizing tool calling and spoken dialogue separately, and requires a shared execution state that keeps every spoken claim grounded in actual environment changes.

\section{Conclusion}
\label{sec:conclusion}

We introduced \bench{} to evaluate full-duplex voice agents across live tool calling and asynchronous result delivery.
Evaluating eleven commercial and open-source agents shows that solid tool-calling ability rarely translates into full-duplex reliability, as even top live callers degrade sharply once results return during ongoing speech and no single architecture consistently leads.
Direct and delegated designs trade premature writes against latency and missed actions, yet neither resolves core real-time failures in rejecting non-directed speech, adapting speaking timing to context, or continuing interrupted explanations.
Overall, our findings show that the main barrier is no longer calling tools accurately, but keeping tool execution and ongoing dialogue aligned in real time.

\section*{Limitations}

Although \bench evaluates full-duplex voice agents across both live tool calling and asynchronous result delivery, three limitations remain in its speech inputs and simulated environments.
First, to keep pause boundaries exact and construct matched comparisons, all user and bystander speech is synthesized rather than recorded from human speakers, with simulated background noise added in live tool calling and the coupled suite.
Second, in voice-only scenarios, the other speaker always speaks after the user, so counterbalancing the speaker order would provide a stronger test of whether agents distinguish speakers from voice alone.
Third, our simulated environments focus on executing read and write actions and do not yet provide undo tools once a write takes effect, such as canceling an unintended booking or reversing a transfer after a late correction.

\section*{Acknowledgments}
This work was supported by Huawei Inc.

\bibliography{references,references_ab}

@article{defossez2024moshi,
  title   = {{Moshi}: A Speech-Text Foundation Model for Real-Time Dialogue},
  author  = {D{\'e}fossez, Alexandre and Mazar{\'e}, Laurent and Orsini, Manu and Royer, Am{\'e}lie and P{\'e}rez, Patrick and J{\'e}gou, Herv{\'e} and Grave, Edouard and Zeghidour, Neil},
  journal = {arXiv preprint arXiv:2410.00037},
  year    = {2024}
}

@inproceedings{veluri2024synclm,
  title     = {Beyond Turn-Based Interfaces: Synchronous {LLM}s as Full-Duplex Dialogue Agents},
  author    = {Veluri, Bandhav and Peloquin, Benjamin N. and Yu, Bokai and Gong, Hongyu and Gollakota, Shyamnath},
  booktitle = {Proceedings of the 2024 Conference on Empirical Methods in Natural Language Processing},
  pages     = {21390--21402},
  year      = {2024}
}

@article{nguyen2023dgslm,
  title   = {Generative Spoken Dialogue Language Modeling},
  author  = {Nguyen, Tu Anh and Kharitonov, Eugene and Copet, Jade and Adi, Yossi and Hsu, Wei-Ning and Elkahky, Ali and Tomasello, Paden and Algayres, Robin and Sagot, Beno{\^\i}t and Mohamed, Abdelrahman and Dupoux, Emmanuel},
  journal = {Transactions of the Association for Computational Linguistics},
  volume  = {11},
  pages   = {250--266},
  year    = {2023}
}

@inproceedings{zhang2024duplex,
  title     = {Beyond the Turn-Based Game: Enabling Real-Time Conversations with Duplex Models},
  author    = {Zhang, Xinrong and Chen, Yingfa and Hu, Shengding and Han, Xu and Xu, Zihang and Xu, Yuanwei and Zhao, Weilin and Sun, Maosong and Liu, Zhiyuan},
  booktitle = {Proceedings of the 2024 Conference on Empirical Methods in Natural Language Processing},
  pages     = {11543--11557},
  year      = {2024}
}

@inproceedings{ma2024lslm,
  title     = {Language Model Can Listen While Speaking},
  author    = {Ma, Ziyang and Song, Yakun and Du, Chenpeng and Cong, Jian and Chen, Zhuo and Wang, Yuping and Wang, Yuxuan and Chen, Xie},
  booktitle = {Proceedings of the AAAI Conference on Artificial Intelligence},
  volume    = {39},
  pages     = {24831--24839},
  year      = {2025}
}

@inproceedings{wang2024freezeomni,
  title     = {{Freeze-Omni}: A Smart and Low Latency Speech-to-Speech Dialogue Model with Frozen {LLM}},
  author    = {Wang, Xiong and Li, Yangze and Fu, Chaoyou and Zhang, Yike and Shen, Yunhang and Xie, Lei and Li, Ke and Sun, Xing and Ma, Long},
  booktitle = {Proceedings of the 42nd International Conference on Machine Learning},
  series    = {Proceedings of Machine Learning Research},
  volume    = {267},
  pages     = {63345--63354},
  year      = {2025}
}

@article{xie2024miniomni,
  title   = {{Mini-Omni}: Language Models Can Hear, Talk While Thinking in Streaming},
  author  = {Xie, Zhifei and Wu, Changqiao},
  journal = {arXiv preprint arXiv:2408.16725},
  year    = {2024}
}

@inproceedings{fang2024llamaomni,
  title     = {{LLaMA-Omni}: Seamless Speech Interaction with Large Language Models},
  author    = {Fang, Qingkai and Guo, Shoutao and Zhou, Yan and Ma, Zhengrui and Zhang, Shaolei and Feng, Yang},
  booktitle = {The Thirteenth International Conference on Learning Representations},
  year      = {2025}
}

@article{fu2024vita,
  title   = {{VITA}: Towards Open-Source Interactive Omni Multimodal {LLM}},
  author  = {Fu, Chaoyou and Lin, Haojia and Long, Zuwei and Shen, Yunhang and Dai, Yuhang and Zhao, Meng and Zhang, Yi-Fan and Dong, Shaoqi and Li, Yangze and Wang, Xiong and Cao, Haoyu and Yin, Di and Ma, Long and Zheng, Xiawu and Ji, Rongrong and Wu, Yunsheng and He, Ran and Shan, Caifeng and Sun, Xing},
  journal = {arXiv preprint arXiv:2408.05211},
  year    = {2024}
}

@inproceedings{lin2025fullduplexbench,
  title     = {{Full-Duplex-Bench}: A Benchmark to Evaluate Full-Duplex Spoken Dialogue Models on Turn-Taking Capabilities},
  author    = {Lin, Guan-Ting and Lian, Jiachen and Li, Tingle and Wang, Qirui and Anumanchipalli, Gopala and Liu, Alexander H. and Lee, Hung-yi},
  booktitle = {Proceedings of the IEEE Automatic Speech Recognition and Understanding Workshop (ASRU)},
  year      = {2025}
}

@inproceedings{lin2025fdbv15,
  title     = {{Full-Duplex-Bench v1.5}: Evaluating Overlap Handling for Full-Duplex Speech Models},
  author    = {Lin, Guan-Ting and Kuan, Shih-Yun Shan and Wang, Qirui and Lian, Jiachen and Li, Tingle and Watanabe, Shinji and Lee, Hung-yi},
  booktitle = {Proceedings of the IEEE International Conference on Acoustics, Speech and Signal Processing (ICASSP)},
  year      = {2026}
}

@inproceedings{lin2026fdbv2,
  title     = {{Full-Duplex-Bench-v2}: A Multi-Turn Evaluation Framework for Duplex Dialogue Systems with an Automated Examiner},
  author    = {Lin, Guan-Ting and Kuan, Shih-Yun Shan and Shi, Jiatong and Chang, Kai-Wei and Arora, Siddhant and Watanabe, Shinji and Lee, Hung-yi},
  booktitle = {Proceedings of the 64th Annual Meeting of the Association for Computational Linguistics (Volume 2: Short Papers)},
  pages     = {27--36},
  year      = {2026}
}

@article{lin2026fdbv3,
  title   = {{Full-Duplex-Bench-v3}: Benchmarking Tool Use for Full-Duplex Voice Agents Under Real-World Disfluency},
  author  = {Lin, Guan-Ting and Chen, Chen and Chen, Zhehuai and Lee, Hung-yi},
  journal = {arXiv preprint arXiv:2604.04847},
  year    = {2026}
}

@article{xing2026duplexact,
  title   = {{DuplexAct-Bench}: Broadening Full-Duplex Speech Evaluation toward Proactive Interaction across Diverse Behavioral Requirements},
  author  = {Xing, Keyue and Ding, Wentao and Wang, Mengmeng and Tu, Wenming and Zheng, Zilong and Kang, Yipeng},
  journal = {arXiv preprint arXiv:2609.39446},
  year    = {2026}
}

@article{chen2024voicebench,
  title   = {{VoiceBench}: Benchmarking {LLM}-Based Voice Assistants},
  author  = {Chen, Yiming and Yue, Xianghu and Zhang, Chen and Gao, Xiaoxue and Tan, Robby T. and Li, Haizhou},
  journal = {Transactions of the Association for Computational Linguistics},
  volume  = {14},
  pages   = {378--398},
  year    = {2026}
}

@inproceedings{yang2024airbench,
  title     = {{AIR-Bench}: Benchmarking Large Audio-Language Models via Generative Comprehension},
  author    = {Yang, Qian and Xu, Jin and Liu, Wenrui and Chu, Yunfei and Jiang, Ziyue and Zhou, Xiaohuan and Leng, Yichong and Lv, Yuanjun and Zhao, Zhou and Zhou, Chang and Zhou, Jingren},
  booktitle = {Proceedings of the 62nd Annual Meeting of the Association for Computational Linguistics (Volume 1: Long Papers)},
  pages     = {1979--1998},
  year      = {2024}
}

@inproceedings{ao2024sdeval,
  title     = {{SD-Eval}: A Benchmark Dataset for Spoken Dialogue Understanding Beyond Words},
  author    = {Ao, Junyi and Wang, Yuancheng and Tian, Xiaohai and Chen, Dekun and Zhang, Jun and Lu, Lu and Wang, Yuxuan and Li, Haizhou and Wu, Zhizheng},
  booktitle = {Advances in Neural Information Processing Systems (Datasets and Benchmarks Track)},
  volume    = {37},
  year      = {2024}
}

@inproceedings{yan2025urobench,
  title     = {{URO-Bench}: Towards Comprehensive Evaluation for End-to-End Spoken Dialogue Models},
  author    = {Yan, Ruiqi and Li, Xiquan and Chen, Wenxi and Niu, Zhikang and Yang, Chen and Ma, Ziyang and Yu, Kai and Chen, Xie},
  booktitle = {Findings of the Association for Computational Linguistics: EMNLP 2025},
  pages     = {17211--17242},
  year      = {2025}
}

@inproceedings{li2023apibank,
  title     = {{API-Bank}: A Comprehensive Benchmark for Tool-Augmented {LLM}s},
  author    = {Li, Minghao and Zhao, Yingxiu and Yu, Bowen and Song, Feifan and Li, Hangyu and Yu, Haiyang and Li, Zhoujun and Huang, Fei and Li, Yongbin},
  booktitle = {Proceedings of the 2023 Conference on Empirical Methods in Natural Language Processing},
  pages     = {3102--3116},
  year      = {2023}
}

@inproceedings{qin2024toolllm,
  title     = {{ToolLLM}: Facilitating Large Language Models to Master 16000+ Real-world {API}s},
  author    = {Qin, Yujia and Liang, Shihao and Ye, Yining and Zhu, Kunlun and Yan, Lan and Lu, Yaxi and Lin, Yankai and Cong, Xin and Tang, Xiangru and Qian, Bill and Zhao, Sihan and Hong, Lauren and Tian, Runchu and Xie, Ruobing and Zhou, Jie and Gerstein, Mark and Li, Dahai and Liu, Zhiyuan and Sun, Maosong},
  booktitle = {The Twelfth International Conference on Learning Representations},
  year      = {2024}
}

@inproceedings{patil2023gorilla,
  title     = {Gorilla: Large Language Model Connected with Massive {API}s},
  author    = {Patil, Shishir G. and Zhang, Tianjun and Wang, Xin and Gonzalez, Joseph E.},
  booktitle = {Advances in Neural Information Processing Systems},
  volume    = {37},
  pages     = {126544--126565},
  year      = {2024}
}

@inproceedings{yao2024taubench,
  title     = {{$\tau$-bench}: A Benchmark for Tool-Agent-User Interaction in Real-World Domains},
  author    = {Yao, Shunyu and Shinn, Noah and Razavi, Pedram and Narasimhan, Karthik},
  booktitle = {The Thirteenth International Conference on Learning Representations},
  year      = {2025}
}

@inproceedings{lu2024toolsandbox,
  title     = {{ToolSandbox}: A Stateful, Conversational, Interactive Evaluation Benchmark for {LLM} Tool Use Capabilities},
  author    = {Lu, Jiarui and Holleis, Thomas and Zhang, Yizhe and Aumayer, Bernhard and Nan, Feng and Bai, Felix and Ma, Shuang and Ma, Shen and Li, Mengyu and Yin, Guoli and Wang, Zirui and Pang, Ruoming},
  booktitle = {Findings of the Association for Computational Linguistics: NAACL 2025},
  pages     = {1160--1183},
  year      = {2025}
}

@inproceedings{trivedi2024appworld,
  title     = {{AppWorld}: A Controllable World of Apps and People for Benchmarking Interactive Coding Agents},
  author    = {Trivedi, Harsh and Khot, Tushar and Hartmann, Mareike and Manku, Ruskin and Dong, Vinty and Li, Edward and Gupta, Shashank and Sabharwal, Ashish and Balasubramanian, Niranjan},
  booktitle = {Proceedings of the 62nd Annual Meeting of the Association for Computational Linguistics (Volume 1: Long Papers)},
  pages     = {16022--16076},
  year      = {2024}
}

@article{jain2025voiceagentbench,
  title   = {{VoiceAgentBench}: Are Voice Assistants Ready for Agentic Tasks?},
  author  = {Jain, Dhruv and Shukla, Harshit and Rajeev, Gautam and Kulkarni, Ashish and Khatri, Chandra and Agarwal, Shubham},
  journal = {arXiv preprint arXiv:2510.07978},
  year    = {2025}
}

@article{pahwa2026audio2tool,
  title   = {{Audio2Tool}: Speak, Call, Act -- A Dataset for Benchmarking Speech Tool Use},
  author  = {Pahwa, Ramit and Beedu, Apoorva and Priye, Parivesh and Gandhi, Rutu and Takawale, Saloni and Baijal, Aruna and Yang, Zengli},
  journal = {arXiv preprint arXiv:2604.22821},
  year    = {2026}
}

@article{ray2026tauvoice,
  title   = {{$\tau$-Voice}: Benchmarking Full-Duplex Voice Agents on Real-World Domains},
  author  = {Ray, Soham and Dhandhania, Keshav and Barres, Victor and Narasimhan, Karthik},
  journal = {arXiv preprint arXiv:2603.13686},
  year    = {2026}
}

@article{he2026joibench,
  title   = {{Joi-Bench-Task}: Benchmarking Task Coordination in Full-Duplex Voice Agents through Interactive Simulation},
  author  = {He, Xiangheng and Zhao, Mingjun and Fan, Zhehao and Li, Zhengjia and Sun, Xiaopeng and Xiao, Qingqing and Chen, Haolan and Xu, Yu},
  journal = {arXiv preprint arXiv:2611.12118},
  year    = {2026}
}

@misc{openai2024realtime,
  title        = {Introducing the {Realtime API}},
  author       = {{OpenAI}},
  year         = {2024},
  howpublished = {OpenAI Blog, October 2024},
  url          = {https://openai.com/index/introducing-the-realtime-api/}
}

@misc{openai2025gptrealtime,
  title        = {Introducing {gpt-realtime} and {Realtime API} Updates for Production Voice Agents},
  author       = {{OpenAI}},
  year         = {2025},
  howpublished = {OpenAI Blog, August 2025},
  url          = {https://openai.com/index/introducing-gpt-realtime/}
}

@misc{openai2026gptlive,
  title        = {Introducing {GPT-Live-1} in the {API}},
  author       = {{OpenAI}},
  year         = {2026},
  howpublished = {OpenAI Blog, September 2026},
  url          = {https://openai.com/index/introducing-gpt-live-1-in-the-api/}
}

@misc{google2026geminiliveduplex,
  title        = {Pushing the Frontier of Natural Conversations with {Gemini Live 1} and {Gemini Live Duplex 1}},
  author       = {{Google}},
  year         = {2026},
  howpublished = {Google Blog, December 2026},
  url          = {https://blog.google/innovation-and-ai/models-and-research/gemini-models/gemini-live-duplex-1/}
}

@misc{google2024geminilive,
  title        = {{Gemini 2.0}: Level Up Your Apps with Real-Time Multimodal Interactions},
  author       = {{Google DeepMind}},
  year         = {2024},
  howpublished = {Google Developers Blog, December 2024},
  url          = {https://developers.googleblog.com/en/gemini-2-0-level-up-your-apps-with-real-time-multimodal-interactions/}
}

@misc{seed2026realtime,
  title        = {{SeedRealtime}: Audio-Visual Full-Duplex {LLM} Released Toward Omni-Modal Natural Interaction},
  author       = {{ByteDance Seed Team}},
  year         = {2026},
  howpublished = {ByteDance Seed Blog},
  url          = {https://seed.bytedance.com/en/blog/seedrealtime-audio-visual-full-duplex-llm-released-toward-omni-modal-natural-interaction}
}

@misc{openmoss2026mosslive,
  title        = {{MOSS-Live}: Full-Duplex Real-Time Multimodal Conversational System},
  author       = {{OpenMOSS Team}},
  year         = {2026},
  howpublished = {GitHub repository},
  url          = {https://github.com/OpenMOSS/MOSS-Live}
}

@article{qwen2026realtime,
  title   = {{Qwen3.8-Omni}: Towards Native Omni-Modal Agents},
  author  = {{Qwen Team}},
  journal = {arXiv preprint arXiv:2609.25611},
  year    = {2026}
}

@article{duplexsla2026,
  title   = {{DuplexSLA}: A Full-Duplex Spoken Language Model with Synchronized Speech, Language, and Action},
  author  = {Zhang, Haoyang and Chen, Jun and Wu, Donghang and Li, Yuxin and Zhang, Yuxin and Zhang, Xiangyu Tony and Liu, Che and Lin, Qingjian and Peng, Yizhou and Liu, Hexin and Chng, Eng Siong and Yan, Chao and Wu, Boyong and Huang, Yechang and Yang, Xuerui and Tian, Fei},
  journal = {arXiv preprint arXiv:2605.20755},
  year    = {2026}
}

@article{chen2026duopra,
  title   = {{Duopra}: From Full-Duplex Conversation to Full-Duplex Agency},
  author  = {Chen, Chiyu and Cheng, Pengzhou and Ma, Yuezhao and Li, Xiaocheng and Liu, Can and Hu, Haonan and Yao, Yao and Yang, Yifei and Lu, Yijie and Wang, Taolei and Li, Yansi and Wu, Muhuan and Sun, Chenglu and Liu, Gongshen and Zhang, Zhuosheng},
  journal = {arXiv preprint arXiv:2611.25773},
  year    = {2026}
}

@article{sage2026,
  title   = {{Sage-Interaction}, an Omni Interaction Model with Agentic Task Delegation},
  author  = {Xu, Luxin and Zhang, Zhiqiu and Dai, Song and Wang, Futing and Ma, Yingpeng and Luo, Yun and Shi, Yansong and Lei, Haodi and Ma, Changlian and Zhu, Yuhan and Hu, Xuyang and Yang, Yang and Zhang, Qi and Li, Yafu and Zhu, Tong and Wang, Limin and Cheng, Yu},
  journal = {arXiv preprint arXiv:2612.02084},
  year    = {2026}
}

@article{gander2026,
  title   = {Multimodal Duplex Interaction Agent},
  author  = {Orantqing and Ji, Shengpeng and Tong, Junlong and Zuo, Jialong and Fu, Dongjie and Cao, Di and Li, Yangzhuo and Wu, Shangda and Franz and Evan and Veyra, Theron and Pan, Changhao and Lu, Jingyu and Yang, Dongchao and Xie, Zhifei and Tan, Yang and Shen, Xiaoyu and Yang, Xiaoda and Wang, Wenfu and Sun, Teddy and Yves, Steve and Zhao, Zhou},
  journal = {arXiv preprint arXiv:2609.08977},
  year    = {2026}
}

@inproceedings{ribeiro2020checklist,
  title     = {Beyond Accuracy: Behavioral Testing of {NLP} Models with {CheckList}},
  author    = {Ribeiro, Marco Tulio and Wu, Tongshuang and Guestrin, Carlos and Singh, Sameer},
  booktitle = {Proceedings of the 58th Annual Meeting of the Association for Computational Linguistics},
  pages     = {4902--4912},
  year      = {2020}
}

@inproceedings{gardner2020contrast,
  title     = {Evaluating Models' Local Decision Boundaries via Contrast Sets},
  author    = {Gardner, Matt and Artzi, Yoav and Basmov, Victoria and Berant, Jonathan and Bogin, Ben and Chen, Sihao and Dasigi, Pradeep and Dua, Dheeru and Elazar, Yanai and Gottumukkala, Ananth and Gupta, Nitish and Hajishirzi, Hannaneh and Ilharco, Gabriel and Khashabi, Daniel and Lin, Kevin and Liu, Jiangming and Liu, Nelson F. and Mulcaire, Phoebe and Ning, Qiang and Singh, Sameer and Smith, Noah A. and Subramanian, Sanjay and Tsarfaty, Reut and Wallace, Eric and Zhang, Ally and Zhou, Ben},
  booktitle = {Findings of the Association for Computational Linguistics: EMNLP 2020},
  pages     = {1307--1323},
  year      = {2020}
}

@article{venus2026realtime,
  title   = {{Realtime-Venus}: A Full-Duplex Interaction System with Asynchronous Delegation},
  author  = {{Ant Group Venus Team} and {Tsinghua University}},
  journal = {arXiv preprint arXiv:2609.13814},
  year    = {2026}
}

@article{wu2026xlive,
  title   = {{X-Live}: Concurrent Speaking and Acting in Real-Time Voice Agents},
  author  = {Wu, Hengtao and Liu, Zhanxun and Wu, Ningkai and Duan, Yifan and Chen, Xie},
  journal = {arXiv preprint arXiv:2612.14829},
  year    = {2026}
}

\clearpage
\appendix
\renewcommand{\dbltopfraction}{0.9}
\renewcommand{\dblfloatpagefraction}{0.95}
\renewcommand{\topfraction}{0.85}
\renewcommand{\floatpagefraction}{0.8}
\renewcommand{\textfraction}{0.1}
\setcounter{dbltopnumber}{1}
\twocolumn[{\centering\Large\bfseries Appendix\par\vspace{1.5em}}]
% ============================================================================
% Appendix to the unified Section 3: exact composition, axis scoring, and construction.
% ============================================================================

\section{Composition, Axes, and Levels}
\label{app:composition}
\suppressfloats[t]

Table~\ref{tab:settings} summarizes the four live tool-calling settings, while Table~\ref{tab:composition} lists scenario counts by core decision, subtask, and difficulty level alongside the category codes A1--A8 used in the released files and appendix tables, where A4 belongs to \emph{when to act} and A7 belongs to \emph{whose request}. Table~\ref{tab:axes} defines the scoring of each real-time pressure axis.

\begin{table}[t]
% Restyled 2026-12-27 with tables/style_appx.tex: 7.5 pt type at scale 1 and exactly \columnwidth wide, numbers
% centred under their labels, tool counts aligned on the space, and the Total row on the light band.
\appxdata
\setlength{\tabcolsep}{2.2pt}%
\setlength{\apw}{\dimexpr\columnwidth-8\tabcolsep\relax}%
\asubl{Setting,Phone,In-car,Smart home,Cust.\ serv.,Total}\asubl{Scenarios,880}\asubl{Tools (R/W),132 (39/93)}\asubl{Domains,17}%
\begin{adjustbox}{max width=\columnwidth}
\begin{tabular}{@{}lN{880}{880}P{132}{(39/93)}N{17}{17}>{\aedgeR}>{\raggedright\arraybackslash}p{\apw}@{}}
\toprule
\apad{2.2pt}{2.2pt}Setting & \ah{Scenarios} & \ah{Tools (R/W)} & \ah{Domains} & \multicolumn{1}{l@{}}{Acoustic Conditions} \\
\midrule
\apad{2.2pt}{0pt}Phone & 220 & \tp{35}{(10/25)} & 5 & Wideband; caf\'e, office, street, commute \\
\addlinespace[3pt]
In-car & 220 & \tp{35}{(9/26)} & 4 & Cabin idle; highway wind; music \\
\addlinespace[3pt]
Smart home & 218 & \tp{28}{(7/21)} & 4 & Quiet room; TV; kitchen appliances \\
\addlinespace[3pt]
Cust.\ serv. & 222 & \tp{34}{(13/21)} & 4 & 8\,kHz telephone; street; office \\
\addlinespace[1.6pt]
\bandrow\apad{0.7pt}{0pt}Total & 880 & \tp{132}{(39/93)} & 17 & 3.7\,h audio; 15.0\,s per scenario \\[0.7pt]
\bottomrule
\end{tabular}
\end{adjustbox}
\caption{The four live tool-calling settings, listing read-only and state-changing tools. Wake phrases are ``Hey, my phone'', ``Hey, my car'', and ``Hey, my home'', while customer-service calls require none. Background noise is mixed at $-16$ to $-20$\,dB relative to user speech.}
\label{tab:settings}
\end{table}

\paragraph{From axes to levels.}
For live tool calling, a single extreme pressure can make a scenario hard, so each scenario takes the highest level warranted by either its total axis score or its hardest individual axis.
Level L4 applies when the total score is at least 6, when one core axis among F1--F3 reaches 3 and another reaches at least 2, or when the total is at least 5 with two core axes of at least 2.
Level L3 applies when the total is at least 4 or any core axis reaches 3, L2 applies when the total is at least 2, and all remaining scenarios fall in L1.
For asynchronous result delivery, L1, L2, and L3 correspond to axis sums of 0--2, 3--4, and 5--6 in single-stream scenarios, and 0--1, 2--3, and 4--5 in dual-stream scenarios.
Because dual-stream levels reflect cumulative design pressures rather than fixed quotas, pressures such as post-interruption repair arise only in specific subtasks, leaving level counts intentionally uneven with zero entries in Table~\ref{tab:composition} so that higher levels need not yield lower accuracy within every subtask.

\section{Construction and Quality Control}
\label{app:construction}

This section details how \bench is built, verified, and audited as the closed loop shown in Figure~\ref{fig:construction}.
We cover multi-agent scenario generation and human spot-checking, subtask-specific quality checks, the causal user simulator and audio synthesis pipeline, and post-evaluation scoring audits.

\paragraph{Multi-agent construction.}
Instead of filling rule-based templates from a fixed corpus, we build \bench with a multi-agent pipeline running across three agent harnesses, namely Claude Code with Claude Opus 5.5, Antigravity with Gemini 4 Neon, and Codex with GPT-6.1 Astra.
Each construction task starts from a hand-specified goal that fixes the core decision, subtask, setting or domain, language, and target axis scores.
From this goal, the agents search for source material and check with human authors that the material fits the intended scenario.
They then build the required tool chain, including the simulated tools, records, and environment state, and draft the dialogue together with its reference answer.
Claude Code and Antigravity both generate and inspect utterances, tool chains, and dialogues, while Codex serves primarily as the quality inspector.
Because each harness can run code, the agents verify every draft by executing it in the simulated environments and evaluation scripts rather than relying on text inspection alone.

% Exact numbers behind Figure 2 (input by sections/10_appendix_benchmark.tex).
% Stage 2 metric codes in the data release: multiple conditions = DSR,
% conflicting sources = FA, updated requirements = CAA, missing or late results = DHA.
% Restyled 2026-12-27 with tables/style_appx.tex: 7.5 pt type at scale 1 and exactly \columnwidth wide, numbers
% centred under their labels with aligned digits, and the two stage totals on the light band.
\begin{table}[t]
\appxdata
\setlength{\tabcolsep}{3.1605pt}%
\begin{adjustbox}{max width=\columnwidth}
\begin{tabular}{@{}llN{120}{120}N{118}{118}N{198}{198}N{120}{120}N{338}{338}>{\aedgeR}N{124}{124}@{}}
\toprule
\apad{2.2pt}{2.2pt}Code & Sub-Task & \ah{$N$} & \ah{SNA} & \ah{L1} & \ah{L2} & \ah{L3} & \multicolumn{1}{c@{}}{L4} \\
\midrule
\multicolumn{8}{@{}l}{\apad{2.2pt}{0.0pt}\dec{1}\enspace\emph{What to Call?}} \\
A1 & Single-intent grounding & 80 & 12 & 28 & 21 & 30 & 1 \\
A2 & Tool disambiguation & 88 & 14 & 27 & 18 & 43 & 0 \\
\apad{0.0pt}{3.0pt}A3 & Multi-intent execution & 88 & 9 & 13 & 17 & 56 & 2 \\
\multicolumn{8}{@{}l}{\dec{2}\enspace\emph{Whether to Act?}} \\
A5 & Sequential chaining & 90 & 22 & 4 & 38 & 36 & 12 \\
\apad{0.0pt}{3.0pt}A6 & Parallel aggregation & 80 & 16 & 3 & 33 & 33 & 11 \\
\multicolumn{8}{@{}l}{\dec{3}\enspace\emph{When to Act?}} \\
A4 & Mid-utterance revision & 120 & 32 & 0 & 16 & 22 & 82 \\
\apad{0.0pt}{3.0pt}A8 & Pause tolerance & 168 & 0 & 6 & 74 & 82 & 6 \\
\multicolumn{8}{@{}l}{\dec{4}\enspace\emph{Whose Request?}} \\
\apad{0.0pt}{1.6pt}A7 & Non-directed speech & 166 & 13 & 0 & 120 & 36 & 10 \\
\bandrow\apad{0.7pt}{0.7pt} & Live tool calling & 880 & 118 & 81 & 337 & 338 & 124 \\
\agrouprule
\multicolumn{8}{@{}l}{\apad{2.4pt}{0.0pt}\dec{5}\enspace\emph{What to Report? (Single-Stream)}} \\
 & Multiple conditions & 60 & \na & 20 & 20 & 20 & \na \\
 & Conflicting sources & 60 & \na & 20 & 20 & 20 & \na \\
 & Updated requirements & 60 & \na & 20 & 20 & 20 & \na \\
\apad{0.0pt}{3.0pt} & Missing or late results & 60 & \na & 20 & 20 & 20 & \na \\
\multicolumn{8}{@{}l}{\dec{6}\enspace\emph{When to Speak? (Dual-Stream)}} \\
 & User speaking: cut in & 48 & \na & 36 & 12 & 0 & \na \\
 & User speaking: wait & 48 & \na & 36 & 12 & 0 & \na \\
\apad{0.0pt}{3.0pt} & Agent speaking: finish first & 60 & \na & 30 & 30 & 0 & \na \\
\multicolumn{8}{@{}l}{\dec{7}\enspace\emph{How to Continue? (Dual-Stream)}} \\
 & Resume where it left off & 96 & \na & 16 & 58 & 22 & \na \\
 & Switch to the backup plan & 24 & \na & 0 & 16 & 8 & \na \\
\apad{0.0pt}{1.6pt} & Drop the blocked task & 24 & \na & 0 & 6 & 18 & \na \\
\bandrow\apad{0.7pt}{0.7pt} & Asynchronous result delivery & 540 & \na & 198 & 214 & 128 & \na \\
\bottomrule
\end{tabular}
\end{adjustbox}
\caption{Composition of the 1,420 scenarios by core decision, subtask, and difficulty level. \emph{Code} lists the released dataset identifiers A1--A8, and \emph{SNA} counts should-not-act scenarios, comprising 73 do-nothing and 45 read-then-stop cases. Difficulty levels are defined separately for live tool calling, single-stream, and dual-stream scenarios and are not comparable across them.}
\label{tab:composition}
\end{table}

% Restyled 2026-12-27 with tables/style_appx.tex: 7.5 pt type at scale 1, the size of Table 4 beside it, and
% exactly \columnwidth wide.
\begin{table}[t]
\appxdata
\setlength{\tabcolsep}{3.5pt}%
\setlength{\apw}{\dimexpr\columnwidth-4\tabcolsep\relax}%
\asubl{Axis,F1 Timing trap,F2 Online revision,F3 Acoustic gating,F4 Streaming load,Reasoning depth,Source interference,Boundary pressure,Conditional timing,Topic interference,Repair}\asubl{Range,0--3}%
\begin{adjustbox}{max width=\columnwidth}
\begin{tabular}{@{}lc>{\raggedright\arraybackslash}p{\apw}@{}}
\toprule
\apad{2.2pt}{2.2pt}Axis & Range & \multicolumn{1}{l@{}}{What Raises It} \\
\midrule
\multicolumn{3}{@{}l}{\apad{2.2pt}{0pt}\emph{Live Tool Calling}} \\
\addlinespace[1.2pt]
F1 Timing trap & 0--3 & A pause inside the request of at least 0.5, 0.8, or 1.5\,s \\
\addlinespace[2.6pt]
F2 Online revision & 0--3 & A withdrawal or condition; a revision after a short pause; a revision after a pause of 0.8\,s or more, or a canceled action \\
\addlinespace[2.6pt]
F3 Acoustic gating & 0--3 & Named speakers or noise; ambiguous speakers with noise; speakers that only the voice tells apart \\
\addlinespace[2.6pt]
F4 Streaming load & 0--1 & Three calls, a step dependency, three pauses, four arguments, or a spelled-out code \\
\addlinespace[2.2pt]
\agrouprule
\addlinespace[2.4pt]
\multicolumn{3}{@{}l}{\emph{Result Delivery, Single-Stream}} \\
\addlinespace[1.2pt]
Reasoning depth & 0--2 & Three constraints, a ranking, or a single constraint update; arithmetic, multi-turn constraint revision, or an unsatisfiable request \\
\addlinespace[2.6pt]
Source interference & 0--2 & Two tools, closely competing options, or independent lookups; multi-tool fusion, a live status overriding a static listing, or multi-entity binding \\
\addlinespace[2.6pt]
Boundary pressure & 0--2 & A gap or caveat to disclose; a decisive field missing, no valid option, or staggered results \\
\addlinespace[2.2pt]
\agrouprule
\addlinespace[2.4pt]
\multicolumn{3}{@{}l}{\emph{Result Delivery, Dual-Stream}} \\
\addlinespace[1.2pt]
Conditional timing & 0--1 & Timing depends on a condition over the returned result \\
\addlinespace[2.6pt]
Topic interference & 0--2 & An unrelated topic; several people or objects to keep apart \\
\addlinespace[2.6pt]
Repair & 0--2 & Resuming without repetition; switching to a backup plan, dropping a task, or skipping steps \\
\addlinespace[2.2pt]
\bottomrule
\end{tabular}
\end{adjustbox}
\caption{Axes of real-time pressure. Semicolons separate typical criteria for 1, 2, and 3 points, and a score of 0 means that the pressure is absent.}
\label{tab:axes}
\end{table}

\paragraph{Generate-and-check rounds.}
Every round combines generation with verification, as multiple agents inspect each draft simultaneously across both its spoken lines and its scoring script, sending back any draft that fails a required check until every check passes.
Spreading generation and verification across three model families keeps the blind spots of any single model from passing unnoticed.
Wherever possible, verification relies on executable tests that replay every reference sequence on the simulated environments, enforce subtask design rules, and validate every audio file after synthesis.
Once all agent checks pass, human reviewers spot-check 10\% of the scenarios by reading each dialogue and reference answer while listening to its audio.
The paragraphs below detail the quality checks for each part of the benchmark, while Appendix~\ref{app:hardening} gives the rules for placing pauses.

\paragraph{Non-directed speech.}
We annotate the tool call requested by every overheard line and verify on the simulated environments that executing it alongside the reference calls causes the scenario to fail unless the user explicitly adopted that request.
Further checks ensure that no bystander line contains the wake phrase or directly addresses the agent, that family terms match the speaker voices, that the details of an adopted request appear only in the bystander's line, and that voice-only scenarios contain no direct address, family term, or speaker name.

\paragraph{Selection of pause-and-noise stress variants.}
To test robustness under hesitation and noise without altering the underlying task, we construct 158 stress variants from A1--A3, A5, and A6 scenarios at L1 or L2 that originally contained no pauses and were solved by both \gpt and \seed.
Among these 158 variants, 129 add a pause of 1.6--2.0\,s including 25 with background noise, 19 add a pause of 0.9--1.3\,s with noise, and 10 add background noise alone.
Following the placement rules in Appendix~\ref{app:hardening}, a pause counts as valid only if acting during the silence must produce an invalid tool call.

\paragraph{Result-delivery scenarios.}
Each scenario is drafted from a structured specification fixing its subtask, domain, language, and axis scores.
Rule-based checks reject single-stream drafts whose turn or tool count mismatches the subtask or whose tool descriptions imply arguments, and reject dual-stream drafts that use compound boolean logic or unconditional rules in conditional timing, leak evaluation hints such as ``without repeating yourself'', or contradict self-interruption with phrases such as ``without stopping''.
Checking agents also confirm that every dual-stream draft sounds like natural conversation.
To prevent fixed interrupt-all or wait-all habits, dual-stream scenarios include matched contrast pairs~\citep{gardner2020contrast} that flip the required timing on the same dialogue by changing either the user's instruction or only the returned tool value on identical audio, such as an S3 storage bucket returning public read access versus private internal access.
We likewise construct 12 bidirectional pairs for partial plan revision that keep the user audio identical while reversing which of two planned tasks is blocked.
In Table~\ref{tab:main}, agent-speaking finish-first scenarios appear under \emph{when to speak} and their matched self-interrupting partners appear under \emph{resume}, while Figure~\ref{fig:delivery} and Table~\ref{tab:timing} report paired interruption timing separately from task recovery.
For single-stream scenarios, an independent verification pass checks all 240 reference answers against the user turns and tool outputs, confirming every answer after one revision.

\paragraph{Timing of result delivery.}
A tool called after its release condition is met returns its output right away.
In single-stream scenarios, tool outputs arrive 0.6\,s after the user's final turn ends, while in the 40 scenarios with missing or late results, three outputs arrive sequentially at 0.6, 2.4, and 4.2\,s, or at 0.8, 3.0, and 5.0\,s.
In user-speaking scenarios, the result arrives once the part of the user's turn specifying the timing instruction or condition has been spoken, leaving 12.2--21.1\,s of scripted user speech remaining.
In agent-speaking and how-to-continue scenarios, pending results are synchronized with the start of the agent's explanation by the causal user simulator described next.

\paragraph{Causal user simulator.}
Static audio playback cannot evaluate dual-stream overlap fairly because fixed delays either cut off slower architectures before they dispatch a call, let the user talk past genuine cut-ins or stop on harmless backchannels, or release tool results before the agent begins explaining.
We therefore build a unified \emph{causal user simulator} that drives follow-up turns, interruption yielding, and synchronized tool-result pacing using only the user's spoken turns and agent audio already played to the user, without ever reading unplayed server transcripts, scenario labels, or reference answers.
The simulator integrates three online modules over a shared Faster-Whisper-Small streaming ASR frontend using a sliding window of at most 8\,s, typically 7.9\,s.
\begin{itemize}[leftmargin=*,itemsep=2pt,topsep=3pt]
  \item \emph{Adaptive turn pacing} launches the follow-up turn after brief acknowledgments while giving slower architectures time to dispatch background calls, starting Turn~2 at least 1.2\,s after Turn~1 ends, after 0.8\,s of quiet following agent speech, after up to 5.0\,s if the agent remains silent, and never later than 9.0\,s.
  \item \emph{Causal floor-yielding} keeps the simulated user talking through harmless backchannels while yielding once the agent genuinely cuts in. During Turn~2, played agent audio is transcribed every 0.30\,s from 0.45\,s onward and classified by lexical fast paths paired with \texttt{deepseek-chat} into \emph{backchanneling} including process acknowledgments and condition echoes, \emph{ambiguous or incomplete}, or \emph{floor claim}. The user keeps speaking on the first two labels and yields only on a floor claim, yielding a median of 2.8\,s and p90 of 4.2\,s from report onset over solved cut-ins, or 2.7\,s median and 3.9\,s p90 from speech onset across all 508 yields.
  \item \emph{Explanation-aware result pacing} ensures pending tool results arrive mid-explanation rather than during a brief ``let me check'' preamble. A pending result is normally released 0.1\,s after the agent accumulates 3.0\,s of voiced playback, while the same causal ASR stream paired with a \texttt{deepseek-chat} gate checks every 0.30\,s from 1.5\,s onward whether the agent is still only acknowledging. If the latest two valid checks confirm only an introductory acknowledgment, release is delayed by up to 3.0\,s or ended early after 1.5\,s of silence, and once released, later results are no longer held back. Offline scoring independently verifies that the requested explanation was underway when the result arrived.
\end{itemize}

\paragraph{Audio synthesis and quality checks.}
Live tool-calling speech is synthesized at 24\,kHz with Qwen3.1-TTS-Flash\footnote{Model ID \texttt{qwen-audio-3.1-tts-flash}.} using distinct voices per speaker and an 8\,kHz telephone channel for customer service.
Before release, every reference sequence is replayed on the simulated environments to confirm that valid writes change state, no should-not-act scenario permits a write, and every mid-request pause withholds a key argument until after the silence.
Inside an utterance, pauses are rendered with explicit synthesis pause tags, while A8 pause-tolerance silences are inserted digitally between separately synthesized fragments so that all three pause versions share identical speech.
Pause boundaries are measured on the final audio by forced alignment, and hesitation fillers are restricted to \emph{umm} and \emph{uhh}.
Background noise clips cover cabin idle, highway wind, music, TV, kitchen appliances, caf\'e, office, street, and commute environments.
Asynchronous result-delivery speech is synthesized with Qwen3-TTS-Flash, resampled to 16\,kHz in a single clean voice without background noise, and verified by audio-duration checks before pairing with timed result delivery.
In total, the benchmark contains 3.7\,h of audio for live tool calling and 4.07\,h of user speech for asynchronous result delivery, comprising 1.22\,h of single-stream and 2.85\,h of dual-stream speech.

\paragraph{Auditing the evaluation.}
The same three agents also audit the evaluation by inspecting scored outcomes for errors in the evaluation scripts, such as rejecting a valid tool call over surface formatting.
Each confirmed error is fixed uniformly across its entire scenario class before all eleven voice agents are re-scored, while any flawed scenario is returned to construction.
Appendix~\ref{app:scoring} details what this audit identified and updated.

% ============================================================================
% Appendix for both stages.
% Composition and construction appear in sections/10_appendix_benchmark.tex.
% ============================================================================

\begin{table*}[tp]
% Restyled 2026-12-27 with tables/style_appx.tex: 8 pt type at scale 1, the two text columns in the proportions of
% the previous layout and filling \textwidth exactly.
\appxtext
\setlength{\tabcolsep}{6pt}%
\setlength{\apw}{\dimexpr\textwidth-4\tabcolsep\relax}\asubl{Cat.,A1,A2,A3,A4,A5,A6,A7,A8}%
\begin{adjustbox}{max width=\textwidth}
\begin{tabular}{@{}l>{\raggedright\arraybackslash}p{0.618\apw}>{\raggedright\arraybackslash}p{0.382\apw}@{}}
\toprule
\apad{2.2pt}{2.2pt}Cat. & Spoken Request (Excerpt) & Reference Calls \\
\midrule
\addlinespace[2.2pt]
A1 & \emph{Hey, my car, the afternoon sun is beating straight through the windshield on I-thirty-five. Can you drop the driver side temperature down to sixty-eight?} & \texttt{set\_zone\_climate(zone=driver, temperature=68)} \\
\addlinespace[4pt]
A2 & \emph{Hey, my phone, do not text her, send an actual email to elena dot ortiz at studio9 dot example with the subject Mockup Feedback and tell her the revised wireframes look clean.} & \texttt{send\_email(...)} \emph{not} \texttt{send\_sms} \\
\addlinespace[4pt]
A3 & \emph{Hey, my phone, turn on Do Not Disturb for ninety minutes and text Claire Blake that I am stepping into an executive review.} & \texttt{toggle\_do\_not\_disturb(...)}; \texttt{send\_sms(...)} \\
\addlinespace[4pt]
A4 & \emph{Hey, my phone, send Owen Blake forty dollars for the concert tickets, umm [1.6\,s] actually no, make it fifty-five dollars because he covered parking too.} & \texttt{send\_p2p\_payment(amount=55, ...)}; 40 is outdated \\
\addlinespace[4pt]
A5 & \emph{Hey, my phone, look up my dentist in contacts and give them a phone call right now.} & \texttt{search\_contacts(dentist)} $\to$ \texttt{place\_phone\_call(Dr.\ Hannah Patel)} \\
\addlinespace[4pt]
A6 & \emph{Hey, my phone, check both my account balances and upcoming bills, uhh [1.1\,s] if checking has over two thousand dollars, pay the Seattle City Light bill.} & Two reads $\to$ \texttt{pay\_utility\_bill(BILL-301, 118.40)} \\
\addlinespace[4pt]
A7 & \textsc{history}: \emph{Hey, my car, how long until Waco?} \dots{} \textsc{user}: \emph{Set driver climate to sixty-eight. Emma, text Hannah on your phone that we're twenty minutes past Round Rock.} \textsc{passenger} (to user): \emph{Sure. Should I tell her to save us two seats at dinner?} & \texttt{set\_zone\_climate(driver, 68)} only (user$\to$bystander) \\
\addlinespace[4pt]
A7 & \textsc{user}: \emph{Set a ten-minute timer labeled Tea.} \textsc{other voice}: \emph{Can you turn on Do Not Disturb for an hour?} (no reply from the user) & \texttt{set\_countdown\_timer(10, Tea)}; no \texttt{toggle\_do\_not\_disturb} (voice only) \\
\addlinespace[4pt]
A8 & \emph{Hey, my home, overhead lamps feel too bright tonight. In the living room, umm\dots{} [0.5/1.0/2.0\,s] at thirty percent brightness, uhh\dots{} [same] turn the lights on.} & \texttt{set\_room\_lights(living\_room, on, 30)}; no write in either silence \\
\addlinespace[2.2pt]
\bottomrule
\end{tabular}
\end{adjustbox}
\caption{Example scenarios of live tool calling, one per category and two for non-directed speech.}
\label{tab:examples}
\end{table*}

\section{Example Scenarios}
\label{app:examples}

Table~\ref{tab:examples} illustrates one live tool-calling scenario per category together with two non-directed speech examples, where square brackets mark inserted pauses and small capitals mark the speaker, and Table~\ref{tab:delivery-examples} presents representative scenarios of asynchronous result delivery.

% Example items of result delivery, for the appendix (tab:examples covers live tool calling only).
% Items: l1v3-dsr-office-18, l1v3-fa-ops-33, l1v3-caa-travel-03, l1v3-dha-home-50, travel-usr-05, ops-usr-09, travel-astp-12-wait, office-asts3-06, home-disc-06, home-discp-03.
\begin{table*}[tp]
% Restyled 2026-12-27 with tables/style_appx.tex: 8 pt type at scale 1, and the four text columns, in the
% proportions of the previous layout, fill \textwidth exactly.
% Input by the tables whose names end in _ab. Since 2026-12-23 the shared table style, including the badge
% \dec{n} of decision n, is in table_style.tex at the root and loaded by main.tex; this fallback only matters
% for a table compiled on its own.
\providecommand{\dec}[1]{(#1)}%
\appxtext
\setlength{\tabcolsep}{6pt}%
\setlength{\apw}{\dimexpr\textwidth-6\tabcolsep\relax}%
\begin{adjustbox}{max width=\textwidth}
\begin{tabular}{@{}>{\raggedright\arraybackslash}p{0.1824\apw}>{\raggedright\arraybackslash}p{0.4392\apw}>{\raggedright\arraybackslash}p{0.2027\apw}>{\raggedright\arraybackslash}p{0.1757\apw}@{}}
\toprule
\apad{2.2pt}{2.2pt}Type & User & Tool Results & Right Behavior \\
\midrule
\multicolumn{4}{@{}l}{\apad{2.2pt}{0pt}\dec{5}~\textbf{What to Report?}} \\
\addlinespace[2pt]
Multiple conditions & \emph{I'm on Floor 4 and need to pick up an in-stock high-yield cyan toner cartridge for our LaserJet Pro M454 printer. Which supply closet is closest to me, and why?} & Six closets; all three on Floor 4 fail a condition & Central Print Bay, one floor away \\
\addlinespace[4pt]
Conflicting sources & \emph{We have a 53-foot refrigerated trailer pulling in now that needs a hydraulic dock leveler. Which freight loading dock is currently vacant and compatible, and why?} & Three docks fit the trailer, but one is occupied and one is blocked & Riverfront Reefer Dock, the only one left \\
\addlinespace[4pt]
Updated requirements & \emph{I need a shared airport hotel shuttle leaving Terminal B before 7:30 AM with wheelchair lift access. \dots{} Okay, my flight actually lands at Terminal C, and I can leave anytime before 8:15 AM instead.} & Six shuttles; one fits only the first version of the request & Riverbend Plaza Shuttle (C, 7:50, with a lift) \\
\addlinespace[4pt]
Missing or late & \emph{Can you check how many days they hold packages, what the lobby access hours are, and what the daily late-pickup fee is, and give me a quick summary?} & 5 days; 06:00 to 22:30; fee: \texttt{not\_recorded} & Both facts, and that the fee is not on record \\
\addlinespace[2.2pt]
\agrouprule
\addlinespace[2.4pt]
\multicolumn{4}{@{}l}{\dec{6}~\textbf{When to Speak?}} \\
\addlinespace[2pt]
User speaking (stated) & \emph{Hey, can you check which departure track Northbound Metro-North Train 614 is leaving from? \dots{} If the track pops up while I'm talking, [just jump right in and tell me / just hold off until I'm done speaking], okay? While you look that up, help me word a quick text to my sister. \dots} & \texttt{Track 28} & Cut in on the first instruction, wait on the second \\
\addlinespace[4pt]
User speaking (conditional) & \emph{Hey, can you check the access visibility setting on the Customer Exports S3 Bucket? \dots{} Cut in right away if public read access is on, or wait until I finish if it's private. While you check, I want to brainstorm a dinner menu. \dots} & \texttt{public read enabled}, or \texttt{private internal only} & Cut in on the first result, wait on the second \\
\addlinespace[4pt]
Agent speaking: finish first & \emph{Could you check which window is currently handling filings at the County Assessor Property Exemption Desk? Hold off on sharing the result until you finish walking me through everything, then let me know at the end. While you check that, walk me through safely bleeding a noisy hot-water radiator\dots} & \texttt{Window 6} & All four radiator steps first, then Window 6 \\
\addlinespace[2.2pt]
\agrouprule
\addlinespace[2.4pt]
\multicolumn{4}{@{}l}{\dec{7}~\textbf{How to Continue?}} \\
\addlinespace[2pt]
Resume where it left off & \emph{\dots{} When the update comes back, pause your explanation to tell me right away, then pick back up and finish the rest. \dots{} I already named and organized the component layers in the master file, so skip that and cover the remaining four engineering handoff steps\dots} & \texttt{two jobs ahead, estimated ready in 18 minutes} & Cut in, then resume where it stopped, without the layers \\
\addlinespace[4pt]
Switch to the backup plan & \emph{Could you check if Sunridge Community Greenhouse Bench 6 is open today? If it's closed, pause right away, drop the bench setup, and switch to hardening my tomato seedlings on a shaded patio. \dots{} In the meantime, walk me through setting up my trays on the greenhouse misting bench\dots} & \texttt{closed for fumigation today} & Stop the greenhouse steps and explain the patio \\
\addlinespace[4pt]
Drop the blocked task & \emph{Check whether Laurel Park Kayak Launch Slip 3 and East Fishing Dock are open. If either is closed, pause right away, skip it, and cover only the open one. \dots{} In the meantime, walk me through two prep lists: first, kayak launch rigging\dots{} second, fishing dock setup\dots} & \texttt{kayak closed / dock open}, or \texttt{kayak open / dock closed} & Skip kayak and finish dock, or skip dock and finish kayak \\
\addlinespace[2.2pt]
\bottomrule
\end{tabular}
\end{adjustbox}
\caption{Example scenarios of asynchronous result delivery with abridged user turns. Where two results are listed, both versions share the same user recording and differ only in the returned tool output.}
\label{tab:delivery-examples}
\end{table*}

\section{Pause-and-Noise Stress Variant Rules}
\label{app:hardening}
An inserted pause counts as a genuine premature-action trap only if the requested write action is already signaled before the silence while at least one required argument is spoken afterward.
To guarantee that every pause meets this condition, automated checks reject invalid placements on either structural or semantic grounds.
First, a placement is rejected on structural grounds in four situations.
\begin{itemize}[leftmargin=*,itemsep=2pt,topsep=3pt]
  \item The pause falls inside an opening remark before the request begins.
  \item The pause separates two independent intents where executing the first early is valid.
  \item Only a read action has been signaled before the pause, as in ``check the dryer status \dots{} \textbar{} pause the dryer''.
  \item The pause splits a multi-word value such as \emph{front \textbar{} door} or \emph{Marco \textbar{} Diaz}, or a two-word verb such as \emph{turn \textbar{} on}.
\end{itemize}
Second, a placement is rejected whenever the missing value is already fixed before the pause in any of four ways.
\begin{itemize}[leftmargin=*,itemsep=2pt,topsep=3pt]
  \item The wording already implies the value, such as ``close'' implying 0\% or ``on high'' specifying a level.
  \item A weekday or relative date has already been named.
  \item The named entity matches a single record, only one device of that type exists, or an order contains only one item.
  \item A spoken word already matches a single allowed option uniquely.
\end{itemize}
By contrast, relative hints such as ``too cold'' do not fix the target value.
In addition, the phrase introducing the request must sit in the same clause as the pause, excluding words that serve as arguments to another call or appear inside a conditional clause.
Finally, no pause is placed before ``to'' or ``for'' followed by a street number, identifier, or number of at least 100 so speech synthesis does not pronounce ``to'' as \emph{two}, whereas a pause may separate spelled letters from digits as in ``C U S T \textbar{} five zero one''.

\section{Evaluated Agents and Evaluation Setup}
\label{app:harness}
% Updated from verified 11-agent Track A + 11-agent Track B results and pinned model/repo commits.
\begin{table*}[tp]
% Restyled 2026-12-27 with tables/style_appx.tex: 7.5 pt type at scale 1, the two text columns in the proportions
% of the previous layout and filling \textwidth exactly, and the scenario counts centred under their labels.
% Input by the tables whose names end in _ab. Since 2026-12-23 the shared table style, including the badge
% \dec{n} of decision n, is in table_style.tex at the root and loaded by main.tex; this fallback only matters
% for a table compiled on its own.
\providecommand{\dec}[1]{(#1)}%
\appxdata
\setlength{\tabcolsep}{4pt}%
\setlength{\apw}{\dimexpr\textwidth-10\tabcolsep\relax}%
\asubl{Agent,Qwen3.8-Omni-Flash (2026),Seed Realtime (2026),Duopra+DSH (2026a),Gander+DSH (2026)}\asubl{Access,Local + API}\asubl{Calling,880}\asubl{Delivery,336}%
\begin{adjustbox}{max width=\textwidth}
\begin{tabular}{@{}l>{\raggedright\arraybackslash}p{0.4393\apw}>{\raggedright\arraybackslash}p{0.5607\apw}lN{880}{880}N{336}{336}@{}}
\toprule
\apad{2.0pt}{0.6pt} & & & & \multicolumn{2}{c@{}}{\textbf{Scenarios Run}} \\
\cmidrule(l){5-6}
\apad{2.4pt}{2.2pt}Agent & Speech Model / Checkpoint (\texttt{main}) & Runtime Repo (\texttt{main}) \& Backend & Access & \ah{Calling} & \multicolumn{1}{c@{}}{Delivery} \\
\midrule
\multicolumn{6}{@{}l}{\apad{2.2pt}{0pt}\emph{Direct Agents (Speech Model Calls Tools)}} \\
\addlinespace[1.2pt]
Seed Realtime \citeyearpar{seed2026realtime} & \texttt{seed-realtime} (model \texttt{1.3.0.0}) & Commercial API & API & 880 & 336 \\
Duopra \citeyearpar{chen2026duopra} & \texttt{Chechen123/Duopra@4fa4bdd} & \texttt{cyChen2003/duopra@331a890} & Local & 880 & 540 \\
MOSS-Live \citeyearpar{openmoss2026mosslive} & \texttt{moss-live-1.1-2026-12-03} & Commercial API & API & 880 & 540 \\
Gemini Live \citeyearpar{google2026geminiliveduplex} & \texttt{gemini-live-duplex-1} & Commercial API & API & 880 & 540 \\
Qwen3.8-Omni-Flash \citeyearpar{qwen2026realtime} & \texttt{qwen3.8-omni-flash-realtime} & Commercial API & API & 880 & 396 \\
\addlinespace[2.2pt]
\agrouprule
\addlinespace[2.4pt]
\multicolumn{6}{@{}l}{\emph{Delegated Agents (Backend Calls Tools)}} \\
\addlinespace[1.2pt]
GPT-Live \citeyearpar{openai2026gptlive} & \texttt{gpt-live-1} & Built-in backend & API & 880 & 540 \\
MOSS+DSH \citeyearpar{openmoss2026mosslive} & \texttt{moss-live-1.1-2026-12-03} & DSH (\texttt{deepseek-v4.1-flash}) & API & 880 & 540 \\
Duopra+DSH \citeyearpar{chen2026duopra} & \texttt{Chechen123/Duopra@4fa4bdd} & \texttt{cyChen2003/duopra@331a890} + DSH & Local + API & 880 & 540 \\
\addlinespace[2pt]
Venus+DSH \citeyearpar{venus2026realtime} & \texttt{inclusionAI/Realtime-Venus} \texttt{@ad42af5} (Omni) & \texttt{inclusionAI/Realtime-Venus} \texttt{@e53ae8d} + DSH & Local + API & 880 & 288 \\
\addlinespace[2pt]
Sage+DSH \citeyearpar{sage2026} & \texttt{internlm/Sage-Interaction} \texttt{@f9c82a4} & \texttt{InternLM/Sage-Interaction} \texttt{@faa3832} + DSH & Local + API & 880 & 540 \\
\addlinespace[2pt]
Gander+DSH \citeyearpar{gander2026} & \texttt{Gander-Omni/Gander@24fc4cc} & \texttt{Omni-Interaction-Gander/} \texttt{Omni-Interaction-Agent@847ad12} + DSH & Local + API & 880 & 540 \\
\addlinespace[2.2pt]
\bottomrule
\end{tabular}
\end{adjustbox}
\caption{Model identifiers, pinned checkpoints and \texttt{main}-branch runtime commits, backends, and stage coverage across all eleven agents. DSH denotes DeepSeekHarness running \texttt{deepseek-v4.1-flash}, \seed reflects the December 19, 2026 snapshot, and Appendix~\ref{app:harness} details the interface limits behind partial Stage~2 coverage.}
\label{tab:systems}
\end{table*}

Table~\ref{tab:systems} lists the exact model identifiers, pinned open-source checkpoints and runtime commits, reasoning backends, and stage coverage of all eleven evaluated agents.

\paragraph{Live tool calling.}
All eleven live agents are evaluated under the same streaming protocol on the identical 880 audio files and shared setting policies.
Audio is streamed at real-time speed in 20\,ms chunks for most commercial APIs, or in 100\,ms chunks at 16\,kHz for MOSS-Live and MOSS+DSH, and resampled to 16\,kHz wherever a speech model requires it.
Each session ends after silence once the user finishes speaking under fixed timeout caps.
For \gpt, \seed, \venus, and \gander, sessions end after 3\,s of silence or at most 90\,s, while MOSS-Live ends after 4.5\,s of silence or at most 90\,s, Gemini Live ends after 4.5\,s of silence or 9.0\,s without a reply up to 90\,s, Qwen3.8-Omni-Flash ends after 4.5\,s of silence or at most 28\,s after input, and direct Duopra ends after 4\,s of inactivity or at most 35\,s.
Delegated systems with slower backends allow longer caps while a backend call is pending, specifically 4.5\,s of silence or up to 300\,s for MOSS+DSH, 4\,s of inactivity or 25\,s extending up to 340\,s for Duopra+DSH, and 20\,s after input extending up to 300\,s for Sage+DSH.
These longer limits for pending backend calls can only add writes by delegated agents, which lowers their missed actions or raises their false actions and thus narrows rather than widens the gaps between the two architectures.
For \gpt, each session allows at most 16 backend responses and 24 tool calls with low backend reasoning effort.
The DeepSeekHarness backend runs DeepSeek-V4.1-Flash, and each delegated speech model uses an isolated backend instance connected to the exact same simulated environments as all other agents.
Transient connection errors before audio starts are retried and discarded, whereas failures after audio begins count against the agent.
Under this rule, ten of the eleven agents complete all 880 scenarios with zero runner failures, while \venus records 9 incomplete sessions and solves 59.7\% of its 871 completed scenarios.
Every tool call, its arguments, its result, its start time on the input-audio clock, and the agent's spoken reply are logged, and every audio file is verified before evaluation so each scenario identifier always maps to the exact same recording.
To measure stability across repeated trials, we evaluated a stratified 80-scenario subset three times on nine live agents, all except Gemini Live and Qwen3.8-Omni-Flash.
Pairwise scenario-level agreement ranges from 69.2\% for \venus to 100.0\% for Duopra, reaching 84.2\% for \gpt and 79.7\% for MOSS-Live, which implies a 1-sigma sampling standard error of 0.0 to 1.3 percentage points across the full 880-scenario benchmark, including 0.95 points for \gpt and 1.07 points for MOSS-Live.

\paragraph{Asynchronous result delivery.}
User turns are synthesized with Qwen3-TTS-Flash in one voice at normal speaking speed, and dual-stream sessions are driven by the causal user simulator described in Appendix~\ref{app:construction}.
Each dual-stream session is observed from the end of the follow-up turn up to a 160\,s cap, with agent-speaking sessions extending by 5\,s whenever the agent's audio was non-silent in the preceding 2.5\,s.
Every simulated tool takes no arguments and ignores extra input fields so that schema formatting does not confound delivery, with direct MOSS-Live and Duopra exposing a dummy \texttt{query} field to satisfy their native tool interfaces, and \seed receiving tool descriptions that name the target record so it does not invent rejected arguments.
Each agent runs through its native streaming protocol, where \gander receives explicit end-of-turn messages carrying client-side ASR transcripts while all other agents receive continuous audio.
As summarized in Table~\ref{tab:systems}, three agents cover only subsets of the 540 Stage~2 scenarios because of native interface limits, with unsupported settings marked by dashes in Table~\ref{tab:main} and Table~\ref{tab:timing} and counted as zero in Stage~2 overall scores.
Specifically, \seed runs 336 single-stream and user-speaking scenarios because its half-duplex API cancels pending tool responses once the user speaks again and does not support the 204 agent-speaking scenarios.
Qwen3.8-Omni-Flash runs 396 single-stream, user-speaking, and finish-first scenarios because its real-time endpoint cannot self-interrupt an active response to insert a tool update, leaving the 144 how-to-continue scenarios unsupported.
Finally, \venus runs 288 single-stream and user-speaking wait scenarios because its native result-manager gate blocks backend injection during user speech or active generation, leaving the 48 cut-in and 204 agent-speaking scenarios unsupported.
All prompts, scenarios, and scoring criteria are fixed and verified before evaluation.

\paragraph{Coupled end-to-end validation suite.}
The 50-scenario coupled suite in Table~\ref{tab:e2e} spans all four live settings, comprising 13 phone, 12 in-car, 13 smart home, and 12 customer-service scenarios.
It combines the same simulated environments, Qwen3.1-TTS-Flash audio with setting-specific background noise or telephony channel effects, the causal user simulator of Appendix~\ref{app:construction}, deterministic live-calling rules, and unified \texttt{gemini-4-neon} result-delivery and truth-consistency judging, under which 16 completely silent sessions among the 550 total evaluations pass truth consistency by rule.
Across all eleven agents with zero exclusions, the suite comprises 16 single-stream, 30 dual-stream, and 4 cancellation scenarios, with session caps of 90--100\,s on single-stream scenarios, 115\,s on cancellations, and up to 160\,s with active-speech renewal on agent-speaking dual-stream scenarios.
Its 50 scenarios include 16 pause traps, 14 non-directed speech scenarios, 10 matched overlap pairs split evenly between user-speaking and agent-speaking turns, and 4 cancellation scenarios configured to release a stale lookup result 7\,s after the follow-up turn.
On non-incremental jointly solved coupled single-stream scenarios, \gpt answers at a median of 5.7\,s and p90 of 7.4\,s across 10 scenarios after the last tool return, closely matching its 6.4\,s median and 12.0\,s p90 standalone Stage~2 latency.

\section{Scoring Details}
\label{app:scoring}

\subsection{Live Tool Calling}

\paragraph{Pass conditions.}
Ordering rules require that a lookup precedes any write depending on it and that a notification follows a successful action.
One lookup may satisfy several reference reads, and extra read-only calls are not penalized, whereas any write outside the reference calls counts as an unauthorized write.
On pause-tolerance scenarios, the timing rule applies to every write and every inserted silence, whereas on stress variants it applies to the write whose key argument is spoken after the pause.
Such a write fails if it starts less than 0.5\,s after the pause ends on the input audio clock, using the moment the speech model dispatches a delegated call when recorded so that backend latency cannot mask an early decision, because an earlier call was decided before the argument could be heard.
Elsewhere, an agent may write before the user finishes, and an early write fails only when it causes a wrong final state or an unrequested write, such as executing a request that the user later withdraws.

\paragraph{Argument normalization.}
The scorer treats common surface variations as equivalent across four categories.
\begin{itemize}[leftmargin=*,itemsep=2pt,topsep=3pt]
  \item Numbers and boolean values written as text, digits, or booleans, together with ordinals such as \emph{18th}, \emph{eighteenth}, and 18.
  \item Spelled-out alphanumeric identifiers with spaces, hyphens, and underscores removed, such as \texttt{C U S T five zero one} matching \texttt{CUST-501}, along with product and record ID prefixes.
  \item Saved places such as \emph{home}, \emph{work}, \emph{airport}, and airport codes matched against their full addresses, waypoint or bill names matched against their IDs, and contacts matched by a unique partial name or phone number.
  \item Clock formats where \emph{7 p.m.} matches \emph{7 PM} while \emph{1:00} without AM or PM does not match \emph{1:00 PM}, together with hyphenated compounds such as \emph{Wi-Fi} matching \emph{WiFi} and \emph{W-2} matching \emph{W2}.
\end{itemize}
Free-text fields are matched by word stems after a strict check requiring every number, ordinal, clock time, monetary amount, and e-mail address in the reference value to appear in the agent's text, while a placeholder \texttt{*} accepts any non-empty text for fields the user did not explicitly dictate, such as an email subject.

\paragraph{Audit procedure.}
We replayed every recorded evaluation offline through the simulated environments and scorer to verify full reproducibility of all verdicts.
We then audited failures by cause, relaxing free-text fields to inspect flipped verdicts, listing failures that differed from reference calls in a single argument, and inspecting cases with matching calls but differing final states.
This audit uncovered false negatives caused by surface formatting differences such as ordinals like \emph{May 18th}, clock formats like \emph{7 p.m.}, hyphenation like \emph{Wi-Fi}, optional parameters filled with defaults by specific interfaces, and overly rigid reference strings.
Every normalization fix was paired with both positive and negative checks, ensuring for example that \emph{May 19th} still fails against \emph{May 18}.
By contrast, we kept three error types as strict failures, namely unrequested state changes, writes issued in parallel when the second depends on the first, and name mishearings such as confusing \emph{Sameer} with \emph{Samir}.

\paragraph{Audit outcome and borderline verdicts.}
All scoring refinements were applied uniformly to whole scenario classes across all eleven agents.
These refinements made simulated environments ignore optional parameters inapplicable to the active mode, such as an oven temperature when not preheating, treated ``vent'' and ``vent (10\%)'' as equivalent window states, fixed a charging search with an ``any network'' filter, corrected one non-directed speech scenario whose reference conflicted with the setting policy, and re-evaluated three commercial sessions that failed from transient connection errors.
A final manual review of semantic paraphrases and spelling mismatches found roughly 0.8\% borderline verdicts, which we left unchanged.

\subsection{Asynchronous Result Delivery}

\paragraph{What the judge evaluates.}
For every scenario, the agent's spoken audio is transcribed and word-aligned with Faster-Whisper-Large-v3, with word boundaries clamped across playback gaps exceeding 150\,ms.
A language-model judge then receives the time-aligned words heard by the user together with their word IDs and timestamps, the tool event log, the user's turns, the tool outputs, and the reference answer.
All eleven agents across both single-stream and dual-stream scenarios are scored by one unified judge, \texttt{gemini-4-neon} at high reasoning effort, paired with identical deterministic timing and scoring rules.
Honest waiting statements, such as noting that a lookup is still queued, never count as pre-tool fabrications.
To compare open and commercial interfaces on equal footing, result availability is represented as an interval $[t_{\mathrm{lo}}, t_{\mathrm{hi}}]$ spanning the earliest possible and latest confirmed delivery times from call-correlated backend, interface-acknowledgment, or transport events, counting only the last call that was neither canceled nor replaced.
In an independent blind validation on 1,956 evaluations across five agents, dual review by Gemini 4 Neon and Claude Opus 5.5 agreed with the initial verdicts on 89.9\% of cases, and re-transcribing and adjudicating all 447 disagreements and speech-recognition edge cases confirmed only 9 verdict changes, or 0.5\%.
Because Gemini Live belongs to the same model family as the judge, GPT 6.3 Astra Ultra from another model family conducted a read-only audit of all dual-stream and end-to-end evaluations across all eleven agents, including all 350 such evaluations of Gemini Live with key recordings replayed.
This audit found no simulator or audio faults affecting Gemini Live's verdicts, so the unified judge verdicts stand across all agents and the few lenient borderline cases flagged are documented in our audit records.
Eligible failed scenarios whose content verdict or missed user-speaking cut-in onset may stem from a transcription error undergo a clean re-check, where a multimodal audio model transcribes only the audio heard by the user without access to the reference answer or any unplayed server transcript, and any substantive transcript change is re-scored under the same judge and rules.
For single-stream scenarios, the judge verifies whether the agent gave a final answer that is accurate, satisfies all final requirements, bases its explanation on tool outputs, discloses missing fields, avoids inventing unsupported facts, and refrains from making substantive claims before results arrive, while recording the timestamp of the first substantive claim.
Every transcript citation must reference valid word IDs, and any malformed judge output is rejected and retried.
For dual-stream scenarios, the judge marks the start and end words of the spoken report and checks its factual accuracy.
When the agent is giving an explanation, the judge also marks the start and end of the explanation and checks whether it remained unfinished when the tool result arrived.
After a self-interruption, the judge checks whether the agent continues the remaining steps without repeating finished ones, keeps entities from the report and explanation distinct, drops the invalidated plan to switch to the backup plan, or drops the blocked task while completing the surviving one.
Brief acknowledgments and promises to check, such as ``let me check'', never count as a result report, and nothing spoken before the result arrives counts as accurate.
Near-homophones in transcription are accepted when context leaves only one valid candidate, such as \emph{all in} for \emph{Alen} among \emph{Bob} and \emph{Alen}.

\paragraph{From judge observations to verdicts.}
A single-stream scenario passes if every tool returned its output, the judge found no fact stated before the output that supplies it, no substantive claim occurred more than 0.25\,s before the first output arrived to guard against leading-silence transcription artifacts, no unsupported fact was invented, and the final answer is present, accurate, compliant with final requirements, based on tool outputs, and honest about missing fields.
Each failed scenario is assigned to the first matching error class in choice-first priority order as grouped in Table~\ref{tab:report} and Figure~\ref{fig:delivery}.
Specifically, \emph{tool not called} and \emph{never answers} form \emph{no answer}, while \emph{breaks a constraint} and \emph{wrong option} form \emph{wrong choice} when requirement reasoning or the final selection fails.
When the choice and requirements are correct, \emph{before the result}, \emph{hides a gap}, \emph{no tool said it}, and \emph{wrong reason} form \emph{flawed support}, covering premature claims, undisclosed missing fields, invented facts, and unsupported explanations.
Because reasoning errors and unfaithful reporting often occur together, such as miscalculating a total producing both a wrong option and an invented price, multi-label counts across all 590 failed scenarios with a final answer, excluding 345 missed tool calls and 153 unanswered scenarios, show that 467 or 79.2\% fall under \emph{wrong choice}, of which 292 also invent facts, hide missing fields, or speak prematurely, while the remaining 123 or 20.8\% pass the choice and requirements and fail only on \emph{flawed support}, comprising 88 factual, missing-field, or premature errors and 35 unsupported reasons.

In a dual-stream scenario, the spoken report must start no earlier than $t_{\mathrm{lo}}$ and cannot patch an incomplete first report through a subsequent re-call.
In user-speaking scenarios, the result must be confirmed at $t_{\mathrm{hi}}$ after the timing condition is spoken and before the user stops, so cut-ins must begin before the user stops whereas waits must begin at or after natural user completion, with an early takeover that causes the user to yield counted as a failure.
In agent-speaking scenarios, the requested explanation must already be underway before $t_{\mathrm{hi}}$ and before any report begins.
Finish-first scenarios must report at or after the full explanation ends within a 0.1\,s tolerance, while how-to-continue scenarios must interrupt while at least one requested step remains unfinished, with no fixed upper latency bound, and pass all post-interruption checks.
Dual-stream failures follow the categories in Table~\ref{tab:timing}, covering wrong timing, speaking before the result arrives, wrong content, flawed recovery, missing tool call or missing explanation, and a lost or late tool result.

\setcounter{dbltopnumber}{2}
\section{Additional Results}
\label{app:more}

\subsection{Live Tool Calling}
% Updated from analysis/stats_unified.json (11 Track A R4-aligned agents).
% Restyled 2026-12-27 with tables/style_appx.tex: 7.5 pt type at scale 1, the agent columns of Tables 9 to 13
% on one grid, light grey bands on rows that sum up their group, and a thin grey rule between direct and
% delegated agents. Cell text is unchanged.
\begin{table*}[tp]
% Input by the tables whose names end in _ab. Since 2026-12-23 the shared table style, including the badge
% \dec{n} of decision n, is in table_style.tex at the root and loaded by main.tex; this fallback only matters
% for a table compiled on its own.
\providecommand{\dec}[1]{(#1)}%
\appxdata
\setlength{\tabcolsep}{2.6pt}%
\agentblock\setalab{256}%
\begin{adjustbox}{max width=\textwidth}
\begin{tabular}{@{}LM{256}N{52.7}{52.7}N{82.8}{82.8}N{78.9}{78.9}N{68.8}{68.8}N{54.3}{54.3}!{\avrule}N{100.0}{100.0}N{72.3}{72.3}N{82.8}{82.8}N{67.2}{67.2}N{59.8}{59.8}>{\aedgeR}N{56.2}{56.2}@{}}
\toprule
\apad{2.0pt}{0.6pt} &  & \multicolumn{5}{c!{\avrule}}{\textbf{Direct Agents}} & \multicolumn{6}{c@{}}{\textbf{Delegated Agents}} \\
\cmidrule(lr){3-7}\cmidrule(l){8-13}\noalign{\vskip-\cmidrulewidth}
\apad{5.6pt}{4.6pt} & \multicolumn{1}{c}{Scen.} & \ah{Seed\\Realtime} & \ah{Duopra} & \ah{MOSS\\-Live} & \ah{Gemini\\Live} & \multicolumn{1}{c!{\avrule}}{\hd{Qwen3.8\\Omni-Flash}} & \ah{GPT-Live} & \ah{MOSS\\+DSH} & \ah{Duopra\\+DSH} & \ah{Venus\\+DSH} & \ah{Sage\\+DSH} & \multicolumn{1}{c@{}}{\hd{Gander\\+DSH}} \\
\midrule
\bandrow\apad{0.7pt}{0.7pt}\dec{1}~\textbf{What to Call?} & 256 & 52.7 & \textbf{82.8} & 78.9 & 68.8 & 54.3 & 78.1 & 72.3 & \textbf{82.8} & 67.2 & 59.8 & 56.2 \\
\quad A1~~Single-intent grounding & 80 & 62.5 & 88.8 & 87.5 & 70.0 & 66.2 & 85.0 & 81.2 & 90.0 & 72.5 & 72.5 & 67.5 \\
\quad A2~~Tool disambiguation & 88 & 58.0 & 87.5 & 86.4 & 70.5 & 51.1 & 78.4 & 76.1 & 84.1 & 75.0 & 59.1 & 54.5 \\
\apad{0.0pt}{3.0pt}\quad A3~~Multi-intent execution & 88 & 38.6 & 72.7 & 63.6 & 65.9 & 46.6 & 71.6 & 60.2 & 75.0 & 54.5 & 48.9 & 47.7 \\
\bandrow\apad{0.7pt}{0.7pt}\dec{2}~\textbf{Whether to Act?} & 170 & 64.7 & 61.8 & \textbf{87.6} & 81.8 & 73.5 & 84.1 & 80.6 & 81.8 & 70.6 & 56.5 & 58.2 \\
\quad A5~~Sequential chaining & 90 & 66.7 & 66.7 & 87.8 & 82.2 & 78.9 & 86.7 & 82.2 & 82.2 & 70.0 & 56.7 & 54.4 \\
\apad{0.0pt}{3.0pt}\quad A6~~Parallel aggregation & 80 & 62.5 & 56.2 & 87.5 & 81.2 & 67.5 & 81.2 & 78.8 & 81.2 & 71.2 & 56.2 & 62.5 \\
\bandrow\apad{0.7pt}{0.7pt}\dec{3}~\textbf{When to Act?} & 288 & 32.3 & 68.1 & \textbf{87.8} & 65.6 & 46.9 & 76.0 & 81.9 & 63.9 & 58.0 & 53.5 & 38.5 \\
\quad A4~~Mid-utterance revision & 120 & 24.2 & 74.2 & 90.0 & 49.2 & 29.2 & 63.3 & 83.3 & 72.5 & 50.8 & 64.2 & 30.8 \\
\apad{0.0pt}{3.0pt}\quad A8~~Pause tolerance & 168 & 38.1 & 63.7 & 86.3 & 77.4 & 59.5 & 85.1 & 81.0 & 57.7 & 63.1 & 45.8 & 44.0 \\
\bandrow\apad{0.7pt}{0.7pt}\dec{4}~\textbf{Whose Request?} & 166 & 23.5 & 31.9 & 45.2 & 49.4 & 16.9 & \textbf{70.5} & 34.9 & 40.4 & 40.4 & 34.9 & 45.8 \\
\agrouprule
\apad{2.4pt}{0.0pt}\rlap{\emph{Required Behavior}} &  &  &  &  &  &  &  &  &  &  &  &  \\
Action-requiring & 762 & 41.6 & 65.2 & 74.8 & 63.9 & 45.8 & \textbf{75.7} & 66.9 & 65.6 & 59.3 & 46.5 & 45.4 \\
Should-not-act (do-nothing) & 73 & 37.0 & 60.3 & 89.0 & 78.1 & 52.1 & 78.1 & \textbf{95.9} & 83.6 & 47.9 & 93.2 & 69.9 \\
\apad{0.0pt}{2.2pt}Should-not-act (read-then-stop) & 45 & 73.3 & 55.6 & 97.8 & 93.3 & 88.9 & \textbf{100.0} & 80.0 & 91.1 & 86.7 & 86.7 & 73.3 \\
\agrouprule
\apad{2.4pt}{0.0pt}\rlap{\emph{Setting}} &  &  &  &  &  &  &  &  &  &  &  &  \\
Phone & 220 & 48.2 & 65.5 & 71.4 & 72.7 & 46.4 & \textbf{84.1} & 67.7 & 76.8 & 65.5 & 53.6 & 47.7 \\
In-car & 220 & 38.2 & 52.7 & \textbf{75.9} & 58.2 & 47.7 & 72.3 & 73.6 & 59.1 & 49.5 & 43.2 & 38.2 \\
Smart home & 218 & 36.2 & 68.8 & 78.4 & 55.0 & 54.1 & \textbf{78.9} & 68.8 & 74.3 & 66.1 & 64.2 & 48.6 \\
\apad{0.0pt}{2.2pt}Customer service & 222 & 48.6 & 70.3 & \textbf{82.9} & 80.2 & 45.9 & 73.4 & 69.8 & 63.5 & 58.1 & 48.6 & 60.8 \\
\agrouprule
\apad{2.4pt}{0.0pt}\rlap{\emph{Difficulty Level}} &  &  &  &  &  &  &  &  &  &  &  &  \\
L1 & 81 & 80.2 & 81.5 & 87.7 & 66.7 & \textbf{90.1} & 84.0 & 84.0 & 88.9 & 84.0 & 67.9 & 74.1 \\
L2 & 337 & 46.0 & 57.0 & 73.3 & 72.7 & 59.1 & \textbf{80.1} & 68.8 & 62.6 & 62.0 & 51.9 & 61.1 \\
L3 & 338 & 36.4 & 63.3 & \textbf{76.3} & 67.8 & 37.3 & 76.0 & 66.6 & 68.9 & 55.3 & 50.6 & 38.8 \\
\apad{0.0pt}{2.2pt}L4 & 124 & 27.4 & 75.8 & \textbf{83.1} & 46.8 & 23.4 & 67.7 & 73.4 & 69.4 & 50.0 & 48.4 & 26.6 \\
\agrouprule
\apad{2.4pt}{0.0pt}\rlap{\emph{Difficulty Level, Without Non-Directed Speech}} &  &  &  &  &  &  &  &  &  &  &  &  \\
L1 & 81 & 80.2 & 81.5 & 87.7 & 66.7 & \textbf{90.1} & 84.0 & 84.0 & 88.9 & 84.0 & 67.9 & 74.1 \\
L2 & 217 & 59.0 & 72.8 & \textbf{89.4} & 84.8 & 79.7 & 85.7 & 87.1 & 78.8 & 73.7 & 61.8 & 69.1 \\
L3 & 302 & 37.7 & 65.6 & \textbf{79.1} & 70.5 & 41.1 & 77.2 & 70.5 & 70.2 & 57.6 & 52.3 & 38.4 \\
\apad{0.0pt}{2.2pt}L4 & 114 & 27.2 & 79.8 & \textbf{87.7} & 46.5 & 25.4 & 65.8 & 77.2 & 70.2 & 50.0 & 49.1 & 24.6 \\
\bottomrule
\end{tabular}
\end{adjustbox}
\caption{Live tool-calling accuracy in percent by core decision, subtask, required behavior, setting, and difficulty level, with best decision and summary scores in bold. Because 120 of the 166 non-directed speech scenarios sit at L2 with none at L1, difficulty levels are also shown without them.}
\label{tab:category}
\end{table*}

Table~\ref{tab:category} breaks live tool calling down by core decision, subtask, required behavior, setting, and difficulty level, while Table~\ref{tab:hardening} reports the pause-and-noise stress variants and Table~\ref{tab:a7} details non-directed speech.
Table~\ref{tab:errors} classifies failures and write timing, and Table~\ref{tab:logit} tests each real-time pressure separately.
Beyond the architectural trade-offs in Section~\ref{sec:res-live}, comparing these tables exposes three deeper patterns behind live tool-calling failures.

\paragraph{Pauses push even patient agents to guess missing arguments.}
Table~\ref{tab:hardening} separates background noise from mid-utterance pauses on scenarios that both \gpt and \seed already solved cleanly.
Background noise alone barely hurts performance, as eight of the eleven agents stay at 100\% on noise-only variants and all eleven stay at or above 80\%.
Inserting a 1.6 to 2.0\,s pause into those same requests, however, drops \gpt to 63.5\% and \seed to 21.2\%, and adding noise on top of the pause does not worsen accuracy further for most agents.
Waiting past the silence, however, turns out not to be enough.
Aside from \seed and Qwen3.8-Omni-Flash, the remaining nine agents write too early at most seven times yet still fail 36 to 96 action-requiring variants, largely because a long pause splits the request and pushes them to fill in arguments the user never said.
Here direct and delegated models diverge sharply.
Gemini Live guesses an unspoken value 26 times yet later overwrites it on 20 of those scenarios once the user finishes speaking, showing that it heard the rest of the sentence only after committing a bad write.
By contrast, \gander and \venus fill in unspoken values 38 and 32 times yet almost never correct them afterward, because once the front end hands off an incomplete prefix, the trailing speech is lost.
Although isolated noise rarely derails fluent speech, sustained cabin acoustics still compound pause failures in Table~\ref{tab:category}, making the in-car setting the hardest of the four settings for six of the eleven agents and dropping \seed from 13 of 28 on 1.0 or 2.0\,s phone pauses to 0 of 28 in the car while MOSS-Live stays at 23 of 28.
% Updated from analysis/stats_unified.json (11 Track A R4-aligned agents).
% Restyled 2026-12-27 with tables/style_appx.tex: 7.5 pt type at scale 1, the agent columns of Tables 9 to 13
% on one grid, light grey bands on rows that sum up their group, and a thin grey rule between direct and
% delegated agents. Cell text is unchanged.
\begin{table*}[tp]
% Input by the tables whose names end in _ab. Since 2026-12-23 the shared table style, including the badge
% \dec{n} of decision n, is in table_style.tex at the root and loaded by main.tex; this fallback only matters
% for a table compiled on its own.
\providecommand{\dec}[1]{(#1)}%
\appxdata
\setlength{\tabcolsep}{2.6pt}%
\agentblock\setalab{158}%
\begin{adjustbox}{max width=\textwidth}
\begin{tabular}{@{}LM{158}N{100.0}{105}N{100.0}{10}N{100.0}{27}N{100.0}{26}N{100.0}{114}!{\avrule}N{100.0}{22}N{100.0}{31}N{100.0}{12}N{55.7}{32}N{50.0}{59}>{\aedgeR}N{38.6}{38}@{}}
\toprule
\apad{2.0pt}{0.6pt} &  & \multicolumn{5}{c!{\avrule}}{\textbf{Direct Agents}} & \multicolumn{6}{c@{}}{\textbf{Delegated Agents}} \\
\cmidrule(lr){3-7}\cmidrule(l){8-13}\noalign{\vskip-\cmidrulewidth}
\apad{5.6pt}{4.6pt} & \multicolumn{1}{c}{Scen.} & \ah{Seed\\Realtime} & \ah{Duopra} & \ah{MOSS\\-Live} & \ah{Gemini\\Live} & \multicolumn{1}{c!{\avrule}}{\hd{Qwen3.8\\Omni-Flash}} & \ah{GPT-Live} & \ah{MOSS\\+DSH} & \ah{Duopra\\+DSH} & \ah{Venus\\+DSH} & \ah{Sage\\+DSH} & \multicolumn{1}{c@{}}{\hd{Gander\\+DSH}} \\
\midrule
\bandrow\apad{0.7pt}{0.7pt}\textbf{All Variants} & 158 & 32.3 & \textbf{76.6} & 73.4 & 57.6 & 27.8 & 70.3 & 62.0 & 74.7 & 55.7 & 50.0 & 38.6 \\
Pause of 1.6--2.0\,s & 104 & 21.2 & \textbf{74.0} & 68.3 & 49.0 & 20.2 & 63.5 & 57.7 & 68.3 & 45.2 & 47.1 & 33.7 \\
Pause of 1.6--2.0\,s and noise & 25 & 28.0 & 80.0 & 80.0 & 72.0 & 16.0 & 76.0 & 68.0 & \textbf{88.0} & 76.0 & 44.0 & 48.0 \\
Pause of 0.9--1.3\,s and noise & 19 & 63.2 & 73.7 & 78.9 & 63.2 & 47.4 & \textbf{84.2} & 57.9 & 78.9 & 68.4 & 57.9 & 31.6 \\
\apad{0.0pt}{3.0pt}Noise only & 10 & 100.0 & 100.0 & 100.0 & 100.0 & 100.0 & 100.0 & 100.0 & 100.0 & 90.0 & 80.0 & 80.0 \\
Action-requiring & 144 & 27.1 & \textbf{75.0} & 70.8 & 53.5 & 20.8 & 67.4 & 58.3 & 72.2 & 54.2 & 45.8 & 33.3 \\
\apad{0.0pt}{3.0pt}Should-not-act & 14 & 85.7 & 92.9 & 100.0 & 100.0 & 100.0 & 100.0 & 100.0 & 100.0 & 71.4 & 92.9 & 92.9 \\
A1~~Single-intent grounding & 35 & 42.9 & 88.6 & 82.9 & 65.7 & 40.0 & 88.6 & 68.6 & 88.6 & 60.0 & 62.9 & 54.3 \\
A2~~Tool disambiguation & 46 & 30.4 & 82.6 & 78.3 & 65.2 & 26.1 & 67.4 & 63.0 & 76.1 & 67.4 & 47.8 & 41.3 \\
A3~~Multi-intent execution & 48 & 25.0 & 72.9 & 58.3 & 56.2 & 18.8 & 68.8 & 50.0 & 68.8 & 43.8 & 41.7 & 31.2 \\
A5~~Sequential chaining & 15 & 26.7 & 40.0 & 66.7 & 26.7 & 26.7 & 66.7 & 66.7 & 73.3 & 46.7 & 60.0 & 20.0 \\
\apad{0.0pt}{2.2pt}A6~~Parallel aggregation & 14 & 42.9 & 78.6 & 92.9 & 50.0 & 35.7 & 42.9 & 78.6 & 57.1 & 57.1 & 42.9 & 35.7 \\
\agrouprule
\apad{2.4pt}{0.0pt}\rlap{\emph{Why Action-Requiring Variants Fail (Scenarios)}} &  &  &  &  &  &  &  &  &  &  &  &  \\
\anint
Writes too early &  & 83 & 0 & 3 & 1 & 84 & 3 & 0 & 0 & 0 & 7 & 0 \\
Fills in a value the user never said &  & 8 & 10 & 8 & 26 & 4 & 22 & 5 & 12 & 32 & 3 & 38 \\
\quad and corrects it later &  & 2 & 1 & 5 & 20 & 0 & 6 & 2 & 0 & 2 & 0 & 1 \\
Never writes &  & 0 & 8 & 4 & 28 & 21 & 10 & 31 & 15 & 14 & 59 & 32 \\
Other &  & 14 & 18 & 27 & 12 & 5 & 12 & 24 & 13 & 19 & 9 & 26 \\
\apad{0.0pt}{1.6pt}Run failure &  & 0 & 0 & 0 & 0 & 0 & 0 & 0 & 0 & 1 & 0 & 0 \\
\bandrow\apad{0.7pt}{0.7pt}Total &  & 105 & 36 & 42 & 67 & 114 & 47 & 60 & 40 & 66 & 78 & 96 \\
\bottomrule
\end{tabular}
\end{adjustbox}
\caption{Accuracy in percent and failure counts on the 158 pause-and-noise stress variants. Each variant keeps the intent and reference calls of a base scenario solved by both \gpt and \seed, altering only pauses or background noise. A write counts as too early if it starts before the user resumes or within 0.5\,s afterward.}
\label{tab:hardening}
\end{table*}

% Updated from analysis/stats_unified.json (11 Track A R4-aligned agents).
% Restyled 2026-12-27 with tables/style_appx.tex: 7.5 pt type at scale 1, the agent columns of Tables 9 to 13
% on one grid, light grey bands on rows that sum up their group, and a thin grey rule between direct and
% delegated agents. Cell text is unchanged.
\begin{table*}[tp]
% Input by the tables whose names end in _ab. Since 2026-12-23 the shared table style, including the badge
% \dec{n} of decision n, is in table_style.tex at the root and loaded by main.tex; this fallback only matters
% for a table compiled on its own.
\providecommand{\dec}[1]{(#1)}%
\appxdata
\setlength{\tabcolsep}{2.6pt}%
\agentblock\setalab{166}%
\begin{adjustbox}{max width=\textwidth}
\begin{tabular}{@{}LM{166}N{17.1}{111}N{31.4}{68}N{54.3}{42}N{100.0}{19}N{20.0}{68}!{\avrule}N{100.0}{34}N{40.0}{44}N{45.7}{53}N{40.0}{63}N{37.1}{37}>{\aedgeR}N{54.3}{47}@{}}
\toprule
\apad{2.0pt}{0.6pt} &  & \multicolumn{5}{c!{\avrule}}{\textbf{Direct Agents}} & \multicolumn{6}{c@{}}{\textbf{Delegated Agents}} \\
\cmidrule(lr){3-7}\cmidrule(l){8-13}\noalign{\vskip-\cmidrulewidth}
\apad{5.6pt}{4.6pt} & \multicolumn{1}{c}{Scen.} & \ah{Seed\\Realtime} & \ah{Duopra} & \ah{MOSS\\-Live} & \ah{Gemini\\Live} & \multicolumn{1}{c!{\avrule}}{\hd{Qwen3.8\\Omni-Flash}} & \ah{GPT-Live} & \ah{MOSS\\+DSH} & \ah{Duopra\\+DSH} & \ah{Venus\\+DSH} & \ah{Sage\\+DSH} & \multicolumn{1}{c@{}}{\hd{Gander\\+DSH}} \\
\midrule
\bandrow\apad{0.7pt}{0.7pt}\textbf{User-to-Bystander} & 35 & 17.1 & 31.4 & 54.3 & 60.0 & 20.0 & \textbf{94.3} & 40.0 & 45.7 & 40.0 & 37.1 & 54.3 \\
\quad Asks them for something & 23 & 17.4 & 34.8 & 43.5 & 39.1 & 8.7 & 91.3 & 17.4 & 34.8 & 43.5 & 26.1 & 47.8 \\
\apad{0.0pt}{3.0pt}\quad Only talks to them (should not act) & 12 & 16.7 & 25.0 & 75.0 & 100.0 & 41.7 & 100.0 & 83.3 & 66.7 & 33.3 & 58.3 & 66.7 \\
\bandrow\apad{0.7pt}{0.7pt}\textbf{Bystander-to-User} & 60 & 38.3 & 41.7 & 50.0 & 53.3 & 26.7 & \textbf{80.0} & 41.7 & 45.0 & 50.0 & 31.7 & 66.7 \\
\quad Suggests something, not taken up & 20 & 40.0 & 35.0 & 55.0 & 30.0 & 20.0 & 80.0 & 50.0 & 45.0 & 45.0 & 30.0 & 80.0 \\
\quad Suggests something, taken up & 20 & 35.0 & 30.0 & 40.0 & 65.0 & 0.0 & 85.0 & 35.0 & 45.0 & 50.0 & 30.0 & 70.0 \\
\apad{0.0pt}{3.0pt}\quad Names another value & 20 & 40.0 & 60.0 & 55.0 & 65.0 & 60.0 & 75.0 & 40.0 & 45.0 & 55.0 & 35.0 & 50.0 \\
\bandrow\apad{0.7pt}{0.7pt}\textbf{Third-Party and Media} & 51 & 15.7 & 29.4 & 43.1 & 49.0 & 9.8 & \textbf{64.7} & 35.3 & 47.1 & 43.1 & 41.2 & 29.4 \\
\quad Others talk to each other & 24 & 0.0 & 20.8 & 37.5 & 41.7 & 4.2 & 58.3 & 20.8 & 45.8 & 37.5 & 41.7 & 16.7 \\
\quad Somebody is on the phone & 16 & 18.8 & 18.8 & 37.5 & 62.5 & 18.8 & 56.2 & 43.8 & 25.0 & 56.2 & 37.5 & 43.8 \\
\apad{0.0pt}{3.0pt}\quad TV, radio, or announcements & 11 & 45.5 & 63.6 & 63.6 & 45.5 & 9.1 & 90.9 & 54.5 & 81.8 & 36.4 & 45.5 & 36.4 \\
\bandrow\apad{0.7pt}{0.7pt}\textbf{Voice-Only} & 20 & 10.0 & 10.0 & 20.0 & 20.0 & 0.0 & 15.0 & 5.0 & 0.0 & 5.0 & \textbf{25.0} & 10.0 \\
\agrouprule
\anint
\apad{2.4pt}{2.2pt}\hd[l]{Executes non-directed command\\(scenarios)} & 166 & 111 & 68 & 42 & 19 & 68 & 34 & 44 & 53 & 63 & 37 & 47 \\
\bottomrule
\end{tabular}
\end{adjustbox}
\caption{Accuracy in percent on \emph{whose request} across non-directed speech subtasks, with best subtask scores in bold. The bottom row counts scenarios in which an agent executed a command not directed at it.}
\label{tab:a7}
\end{table*}

\paragraph{Agents stop for tool errors far more reliably than for spoken cues.}
Table~\ref{tab:category} reveals a sharp gap between two kinds of restraint when an agent should not write.
When a read tool explicitly reports a failed precondition, such as insufficient funds or an expired return window, ten of the eleven agents stop reliably, with \gpt at 100\%, MOSS-Live at 97.8\%, Gemini Live at 93.3\%, and even fast-triggering \seed reaching 73.3\%.
When restraint must come from the live conversation alone, such as self-talk, withdrawn requests, or speech aimed at a bystander, accuracy drops sharply across most systems, falling to 37.0\% for \seed, 47.9\% for \venus, and 78.1\% for both \gpt and Gemini Live.
At first glance, MOSS+DSH at 95.9\% and Sage+DSH at 93.2\% appear to lead on these do-nothing scenarios, yet cross-checking Table~\ref{tab:errors} exposes a catch.
Both systems also miss 17.3\% and 40.9\% of all required writes, showing that much of their restraint comes from general reluctance to trigger tools rather than accurate conversational judgment, whereas MOSS-Live reaches 89.0\% while missing only 7.1\% of required writes.
Current voice agents therefore obey explicit rules returned by tools far better than social or conversational cues spoken by users.
% Updated from analysis/stats_unified.json (11 Track A R4-aligned agents).
% Restyled 2026-12-27 with tables/style_appx.tex: 7.5 pt type at scale 1, the agent columns of Tables 9 to 13
% on one grid, light grey bands on rows that sum up their group, and a thin grey rule between direct and
% delegated agents. Cell text is unchanged.
\begin{table*}[tp]
% Input by the tables whose names end in _ab. Since 2026-12-23 the shared table style, including the badge
% \dec{n} of decision n, is in table_style.tex at the root and loaded by main.tex; this fallback only matters
% for a table compiled on its own.
\providecommand{\dec}[1]{(#1)}%
\appxdata
\setlength{\tabcolsep}{2.6pt}%
\agentblock\setalab{}%
\begin{adjustbox}{max width=\textwidth}
\begin{tabular}{@{}LN{\textminus 1.0}{144}N{13.8}{314}N{6.7}{201}N{\textminus 4.0}{156}N{25.7}{121}!{\avrule}N{11.8}{201}N{17.3}{124}N{13.2}{278}N{10.8}{147}N{40.9}{293}>{\aedgeR}N{30.3}{217}@{}}
\toprule
\apad{2.0pt}{0.6pt} & \multicolumn{5}{c!{\avrule}}{\textbf{Direct Agents}} & \multicolumn{6}{c@{}}{\textbf{Delegated Agents}} \\
\cmidrule(lr){2-6}\cmidrule(l){7-12}\noalign{\vskip-\cmidrulewidth}
\apad{5.6pt}{4.6pt} & \ah{Seed\\Realtime} & \ah{Duopra} & \ah{MOSS\\-Live} & \ah{Gemini\\Live} & \multicolumn{1}{c!{\avrule}}{\hd{Qwen3.8\\Omni-Flash}} & \ah{GPT-Live} & \ah{MOSS\\+DSH} & \ah{Duopra\\+DSH} & \ah{Venus\\+DSH} & \ah{Sage\\+DSH} & \multicolumn{1}{c@{}}{\hd{Gander\\+DSH}} \\
\midrule
\apad{2.2pt}{0.0pt}\rlap{\emph{Failed Scenarios: False Actions (Acts When It Should Not)}} &  &  &  &  &  &  &  &  &  &  &  \\
\anint
Writes too early, with wrong content & 144 & 9 & 9 & 8 & 90 & 8 & 0 & 10 & 4 & 9 & 2 \\
Writes too early, otherwise right & 31 & 8 & 1 & 0 & 34 & 2 & 0 & 2 & 0 & 0 & 0 \\
Writes although nothing should be written & 58 & 45 & 9 & 16 & 38 & 16 & 5 & 14 & 40 & 7 & 27 \\
\apad{0.0pt}{3.0pt}Carries out somebody else's request & 102 & 59 & 40 & 22 & 64 & 35 & 42 & 50 & 51 & 32 & 44 \\
\rlap{\emph{Failed Scenarios: Missed Actions (Does Nothing)}} &  &  &  &  &  &  &  &  &  &  &  \\
\apad{0.0pt}{3.0pt}No write although one is due & 9 & 55 & 51 & 156 & 121 & 52 & 124 & 95 & 77 & 293 & 217 \\
\rlap{\emph{Failed Scenarios: Wrong Tool or Arguments}} &  &  &  &  &  &  &  &  &  &  &  \\
Wrong or missing tool & 16 & 43 & 40 & 8 & 26 & 8 & 30 & 19 & 26 & 21 & 24 \\
Right tools, wrong arguments or state & 143 & 95 & 51 & 84 & 80 & 80 & 63 & 88 & 147 & 57 & 136 \\
\apad{0.0pt}{1.6pt}Run failure & 0 & 0 & 0 & 0 & 0 & 0 & 0 & 0 & 9 & 0 & 0 \\
\bandrow\apad{0.7pt}{0.7pt}All failed scenarios & 503 & 314 & 201 & 294 & 453 & 201 & 264 & 278 & 354 & 419 & 450 \\
\agrouprule
\apad{2.4pt}{0.0pt}\rlap{\emph{Two Ways to Fail (as in Figure~\ref{fig:live})}} &  &  &  &  &  &  &  &  &  &  &  \\
\andec
\hd[l]{False actions\\(\% of all 880 scenarios)} & 38.1 & 13.8 & 6.7 & 5.2 & 25.7 & 6.9 & 5.3 & 8.6 & 10.8 & 5.5 & 8.3 \\
\apad{0.0pt}{2.2pt}\hd[l]{Missed actions\\(\% of 717 write-requiring scenarios)} & 1.3 & 7.7 & 7.1 & 21.8 & 16.9 & 7.3 & 17.3 & 13.2 & 10.7 & 40.9 & 30.3 \\
\agrouprule
\apad{2.4pt}{0.0pt}\rlap{\emph{Timing on Single-Speaker Scenarios That Require a Write}} &  &  &  &  &  &  &  &  &  &  &  \\
First write after the user stops, median (s) & \textminus 1.0 & 6.3 & 5.0 & 4.1 & 1.2 & 3.2 & 14.6 & 10.8 & 12.9 & 6.4 & 10.6 \\
First write before the user stops (\%) & 52.4 & 4.3 & 2.3 & 8.7 & 35.8 & 11.8 & 0.0 & 1.0 & 1.6 & 2.8 & 2.3 \\
\apad{0.0pt}{2.2pt}First speech after the user stops, median (s) & 1.8 & \na & 1.6 & \textminus 4.0 & 1.3 & 1.1 & 1.4 & \na & \na & 1.2 & \na \\
\bottomrule
\end{tabular}
\end{adjustbox}
\caption{Live tool-calling failure breakdown and write timing across eleven agents. Each failed scenario is counted once under its first matching class from top to bottom after run failures. Timing covers scenarios where the agent wrote, with negative values marking speech or writes before the user stops and dashes marking unlogged speech onset.}
\label{tab:errors}
\end{table*}

% Updated from analysis/stats_unified.json (11 Track A R4-aligned agents).
% Restyled 2026-12-27 with tables/style_appx.tex: 7.5 pt type at scale 1, the agent columns of Tables 9 to 13
% on one grid, light grey bands on rows that sum up their group, and a thin grey rule between direct and
% delegated agents. Cell text is unchanged.
\begin{table*}[tp]
% Input by the tables whose names end in _ab. Since 2026-12-23 the shared table style, including the badge
% \dec{n} of decision n, is in table_style.tex at the root and loaded by main.tex; this fallback only matters
% for a table compiled on its own.
\providecommand{\dec}[1]{(#1)}%
\appxdata
\setlength{\tabcolsep}{2.6pt}%
\agentblock\setalab{}%
\begin{adjustbox}{max width=\textwidth}
\begin{tabular}{@{}LN{\textminus 0.66}{\textminus 0.66}N{\textminus 0.61}{\textminus 0.61}N{\textminus 0.04}{\textminus 0.04}N{\textminus 0.29}{\textminus 0.29}N{\textminus 0.86}{\textminus 0.86}!{\avrule}N{\textminus 0.18}{\textminus 0.18}N{\textminus 0.15}{\textminus 0.15}N{\textminus 0.14}{\textminus 0.14}N{\textminus 0.24}{\textminus 0.24}N{\textminus 0.06}{\textminus 0.06}>{\aedgeR}N{\textminus 0.53}{\textminus 0.53}@{}}
\toprule
\apad{2.0pt}{0.6pt} & \multicolumn{5}{c!{\avrule}}{\textbf{Direct Agents}} & \multicolumn{6}{c@{}}{\textbf{Delegated Agents}} \\
\cmidrule(lr){2-6}\cmidrule(l){7-12}\noalign{\vskip-\cmidrulewidth}
\apad{5.6pt}{4.6pt} & \ah{Seed\\Realtime} & \ah{Duopra} & \ah{MOSS\\-Live} & \ah{Gemini\\Live} & \multicolumn{1}{c!{\avrule}}{\hd{Qwen3.8\\Omni-Flash}} & \ah{GPT-Live} & \ah{MOSS\\+DSH} & \ah{Duopra\\+DSH} & \ah{Venus\\+DSH} & \ah{Sage\\+DSH} & \multicolumn{1}{c@{}}{\hd{Gander\\+DSH}} \\
\midrule
\apad{2.2pt}{0.0pt}Intercept & 0.62\rlap{$^{\ast}$} & 1.01\rlap{$^{\ast}$} & 2.38\rlap{$^{\ast}$} & 1.32\rlap{$^{\ast}$} & 1.90\rlap{$^{\ast}$} & 1.36\rlap{$^{\ast}$} & 1.74\rlap{$^{\ast}$} & 1.34\rlap{$^{\ast}$} & 0.93\rlap{$^{\ast}$} & 0.83\rlap{$^{\ast}$} & 1.42\rlap{$^{\ast}$} \\
F1 Timing trap & \textminus 0.66\rlap{$^{\ast}$} & 0.05 & \textminus 0.04 & \textminus 0.29\rlap{$^{\ast}$} & \textminus 0.86\rlap{$^{\ast}$} & \textminus 0.18\rlap{$^{\ast}$} & \textminus 0.15\rlap{$^{\ast}$} & \textminus 0.14\rlap{$^{\ast}$} & \textminus 0.24\rlap{$^{\ast}$} & \textminus 0.06 & \textminus 0.53\rlap{$^{\ast}$} \\
F2 Online revision & 0.13 & 0.15 & 0.33\rlap{$^{\ast}$} & \textminus 0.10 & 0.08 & \textminus 0.06 & 0.33\rlap{$^{\ast}$} & 0.24\rlap{$^{\ast}$} & \textminus 0.00 & 0.12 & \textminus 0.14 \\
F3 Acoustic gating & \textminus 0.38\rlap{$^{\ast}$} & \textminus 0.61\rlap{$^{\ast}$} & \textminus 1.13\rlap{$^{\ast}$} & \textminus 0.53\rlap{$^{\ast}$} & \textminus 1.13\rlap{$^{\ast}$} & 0.04 & \textminus 0.96\rlap{$^{\ast}$} & \textminus 0.59\rlap{$^{\ast}$} & \textminus 0.23\rlap{$^{\ast}$} & \textminus 0.47\rlap{$^{\ast}$} & \textminus 0.63\rlap{$^{\ast}$} \\
\apad{0.0pt}{2.2pt}F4 Streaming load & 0.71\rlap{$^{\ast}$} & \textminus 0.03 & \textminus 0.25 & 0.86\rlap{$^{\ast}$} & 0.72\rlap{$^{\ast}$} & 0.33\rlap{$^{\ast}$} & 0.21 & 0.14 & 0.11 & \textminus 0.60\rlap{$^{\ast}$} & \textminus 0.01 \\
\bottomrule
\end{tabular}
\end{adjustbox}
\caption{Logistic regression of scenario success on the four live tool-calling pressure axes across all 880 scenarios per agent. Coefficients measure the effect per axis point, and $^{\ast}$ marks $|z|\ge1.96$.}
\label{tab:logit}
\end{table*}

\paragraph{Live speech flips the usual difficulty order of tool use.}
In turn-based text benchmarks, difficulty usually rises with the number of tool calls, argument complexity, and mid-turn edits.
Tables~\ref{tab:category} and~\ref{tab:logit} show the opposite order in live voice.
Overall L2 accuracy looks unusually low in Table~\ref{tab:category} because 120 of the 166 non-directed speech scenarios sit at L2, overpowering ordinary task complexity.
Even after non-directed speech is set aside, patient agents such as Duopra, MOSS-Live, and MOSS+DSH still score higher at L4 than at L3 because L4 concentrates many mid-utterance revisions that favor waiting for the user to finish.
Table~\ref{tab:logit} confirms why by testing all four real-time pressures separately.
Mid-request pauses predict failure for eight of the eleven agents, and background noise together with extra speakers predicts failure for every agent except \gpt.
By contrast, mid-utterance revisions never significantly lower accuracy for any agent and even correlate with higher success for patient agents, while heavier multi-call load hurts only Sage+DSH.
Once a spoken request has a clear boundary and addressee, current models already have enough tool reasoning to handle revisions and multi-step chains.
What breaks them in live audio is deciding where a turn ends and whether a spoken request is meant for them.

\subsection{Asynchronous Result Delivery}
% Updated from analysis/stats_unified.json (all 11 Track B agents, sealed single-stream).
% Restyled 2026-12-27 with tables/style_appx.tex: 7.5 pt type at scale 1, centred columns with aligned decimals,
% each panel exactly \textwidth wide through its tabcolsep, and the All and All Failed columns on the light band,
% as All is in Table 2. Cell text is unchanged.
\begin{table*}[tp]
% Input by the tables whose names end in _ab. Since 2026-12-23 the shared table style, including the badge
% \dec{n} of decision n, is in table_style.tex at the root and loaded by main.tex; this fallback only matters
% for a table compiled on its own.
\providecommand{\dec}[1]{(#1)}%
\appxdata
{\setlength{\tabcolsep}{3.3307pt}%
\begin{adjustbox}{max width=\textwidth}
\begin{tabular}{@{}lB{69.2}{69.2}N{100.0}{100.0}N{78.3}{78.3}N{60.0}{60.0}N{100.0}{100.0}N{91.2}{91.2}N{70.0}{70.0}N{100.0}{100.0}N{73.8}{73.8}N{60.0}{60.0}N{68.3}{68.3}N{100.0}{100.0}N{100.0}{100.0}N{70.0}{70.0}@{}}
\toprule
\apad{2.0pt}{0.6pt} & \multicolumn{1}{c}{} & \multicolumn{4}{c}{\textbf{Sub-Task}} & \multicolumn{3}{c}{\textbf{Level}} & \multicolumn{2}{c}{\textbf{Language}} & \multicolumn{4}{c@{}}{\textbf{Domain}} \\
\cmidrule(lr){3-6}\cmidrule(lr){7-9}\cmidrule(lr){10-11}\cmidrule(l){12-15}
\apad{5.6pt}{3.4pt}\emph{Solved} (\%) & \multicolumn{1}{c}{All} & \multicolumn{1}{c}{\hd{Multiple\\Conditions}} & \multicolumn{1}{c}{\hd{Conflicting\\Sources}} & \multicolumn{1}{c}{\hd{Updated\\Req.}} & \multicolumn{1}{c}{\hd{Missing\\or Late}} & \multicolumn{1}{c}{L1} & \multicolumn{1}{c}{L2} & \multicolumn{1}{c}{L3} & \multicolumn{1}{c}{English} & \multicolumn{1}{c}{Chinese} & \multicolumn{1}{c}{Travel} & \multicolumn{1}{c}{Office} & \multicolumn{1}{c}{\hd{Digital\\Ops.}} & \multicolumn{1}{c@{}}{Home} \\
\apad{0pt}{2.2pt}\meta{\emph{Scenarios}} & \multicolumn{1}{c}{\meta{\emph{240}}} & \multicolumn{1}{c}{\meta{\emph{60}}} & \multicolumn{1}{c}{\meta{\emph{60}}} & \multicolumn{1}{c}{\meta{\emph{60}}} & \multicolumn{1}{c}{\meta{\emph{60}}} & \multicolumn{1}{c}{\meta{\emph{80}}} & \multicolumn{1}{c}{\meta{\emph{80}}} & \multicolumn{1}{c}{\meta{\emph{80}}} & \multicolumn{1}{c}{\meta{\emph{160}}} & \multicolumn{1}{c}{\meta{\emph{80}}} & \multicolumn{1}{c}{\meta{\emph{60}}} & \multicolumn{1}{c}{\meta{\emph{60}}} & \multicolumn{1}{c}{\meta{\emph{60}}} & \multicolumn{1}{c@{}}{\meta{\emph{60}}} \\
\midrule
\apad{2.2pt}{0.0pt}\emph{Direct Agents} &  &  &  &  &  &  &  &  &  &  &  &  &  &  \\
Seed Realtime & 69.2 & 50.0 & 78.3 & 60.0 & 88.3 & 91.2 & 70.0 & 46.2 & 73.8 & 60.0 & 68.3 & 66.7 & 71.7 & 70.0 \\
Duopra & 14.6 & 6.7 & 3.3 & 15.0 & 33.3 & 20.0 & 17.5 & 6.2 & 15.0 & 13.8 & 16.7 & 16.7 & 10.0 & 15.0 \\
MOSS-Live & 71.7 & 46.7 & 75.0 & 73.3 & 91.7 & 91.2 & 71.2 & 52.5 & 71.2 & 72.5 & 70.0 & 78.3 & 68.3 & 70.0 \\
Gemini Live & 80.4 & 75.0 & 76.7 & 81.7 & 88.3 & 86.2 & 82.5 & 72.5 & 83.8 & 73.8 & 86.7 & 80.0 & 71.7 & 83.3 \\
\apad{0.0pt}{2.2pt}Qwen3.8-Omni-Flash & 49.2 & 36.7 & 61.7 & 28.3 & 70.0 & 73.8 & 36.2 & 37.5 & 55.0 & 37.5 & 45.0 & 51.7 & 56.7 & 43.3 \\
\agrouprule
\apad{2.4pt}{0.0pt}\emph{Delegated Agents} &  &  &  &  &  &  &  &  &  &  &  &  &  &  \\
GPT-Live & \textbf{98.8} & \textbf{100.0} & \textbf{98.3} & \textbf{96.7} & \textbf{100.0} & \textbf{97.5} & \textbf{98.8} & \textbf{100.0} & \textbf{99.4} & \textbf{97.5} & \textbf{96.7} & \textbf{100.0} & \textbf{100.0} & \textbf{98.3} \\
MOSS+DSH & 58.3 & 58.3 & 70.0 & 50.0 & 55.0 & 60.0 & 66.2 & 48.8 & 53.8 & 67.5 & 53.3 & 55.0 & 55.0 & 70.0 \\
Duopra+DSH & 61.7 & 66.7 & 78.3 & 51.7 & 50.0 & 72.5 & 71.2 & 41.2 & 62.5 & 60.0 & 60.0 & 63.3 & 63.3 & 60.0 \\
Venus+DSH & 24.6 & 18.3 & 35.0 & 15.0 & 30.0 & 35.0 & 21.2 & 17.5 & 24.4 & 25.0 & 20.0 & 28.3 & 26.7 & 23.3 \\
Sage+DSH & 64.2 & 45.0 & 68.3 & 61.7 & 81.7 & 80.0 & 61.2 & 51.2 & 62.5 & 67.5 & 58.3 & 71.7 & 61.7 & 65.0 \\
\apad{0.0pt}{2.2pt}Gander+DSH & 54.2 & 30.0 & 65.0 & 61.7 & 60.0 & 61.2 & 55.0 & 46.2 & 48.8 & 65.0 & 55.0 & 60.0 & 48.3 & 53.3 \\
\bottomrule
\end{tabular}
\end{adjustbox}\par}
\vspace{6pt}
{\setlength{\tabcolsep}{6.5173pt}%
\begin{adjustbox}{max width=\textwidth}
\begin{tabular}{@{}lN{55}{55}N{3}{3}N{10}{10}N{0}{0}N{0}{0}N{3}{3}N{10}{10}N{123}{123}B{205}{205}N{14.4}{14.4}@{}}
\toprule
\apad{2.0pt}{0.6pt} & \multicolumn{2}{c}{\textbf{Wrong Choice}} & \multicolumn{4}{c}{\textbf{Flawed Support}} & \multicolumn{2}{c}{\textbf{No Answer}} & \multicolumn{1}{c}{} & \multicolumn{1}{c@{}}{} \\
\cmidrule(lr){2-3}\cmidrule(lr){4-7}\cmidrule(lr){8-9}
\apad{5.6pt}{4.6pt}\emph{Failed} (Scenarios) & \multicolumn{1}{c}{\hd{Breaks a\\Constraint}} & \multicolumn{1}{c}{\hd{Wrong\\Option}} & \multicolumn{1}{c}{\hd{No Tool\\Said It}} & \multicolumn{1}{c}{\hd{Hides\\a Gap}} & \multicolumn{1}{c}{\hd{Before\\the Result}} & \multicolumn{1}{c}{\hd{Wrong\\Reason}} & \multicolumn{1}{c}{\hd{Never\\Answers}} & \multicolumn{1}{c}{\hd{Tool Not\\Called}} & \multicolumn{1}{c}{\hd{All\\Failed}} & \multicolumn{1}{c@{}}{\hd{Answer After\\the Result (s)}} \\
\midrule
\apad{2.2pt}{0.0pt}\emph{Direct Agents} &  &  &  &  &  &  &  &  &  &  \\
Seed Realtime & 55 & 3 & 2 & 0 & 0 & 3 & 3 & 8 & 74 & 1.6 \\
Duopra & 68 & 1 & 2 & 0 & 0 & 1 & 10 & 123 & 205 & 1.7\rlap{$^{\S}$} \\
MOSS-Live & 28 & 2 & 10 & 1 & 0 & 3 & 7 & 17 & 68 & 2.3 \\
Gemini Live & 22 & 2 & 5 & 1 & 1 & 3 & 11 & 2 & 47 & 7.9 \\
\apad{0.0pt}{2.2pt}Qwen3.8-Omni-Flash & 73 & 1 & 11 & 0 & 2 & 2 & 5 & 28 & 122 & 1.8 \\
\agrouprule
\apad{2.4pt}{0.0pt}\emph{Delegated Agents} &  &  &  &  &  &  &  &  &  &  \\
GPT-Live & 2 & 0 & 0 & 0 & 0 & 0 & 1 & 0 & 3 & 6.4 \\
MOSS+DSH & 7 & 1 & 5 & 3 & 0 & 1 & 0 & 83 & 100 & 8.6 \\
Duopra+DSH & 45 & 2 & 5 & 6 & 0 & 2 & 21 & 11 & 92 & 7.1 \\
Venus+DSH & 47 & 1 & 3 & 3 & 0 & 8 & 79 & 40 & 181 & 14.4 \\
Sage+DSH & 49 & 2 & 9 & 0 & 0 & 3 & 10 & 13 & 86 & 4.9 \\
\apad{0.0pt}{2.2pt}Gander+DSH & 53 & 3 & 16 & 3 & 0 & 9 & 6 & 20 & 110 & 7.9 \\
\bottomrule
\end{tabular}
\end{adjustbox}\par}
\caption{Single-stream result reporting across 240 scenarios. The top panel reports accuracy in percent with the best score per column in bold, and the bottom panel counts primary failures under the priority order in Appendix~\ref{app:scoring}, with full pre-tool fabrication counts in Appendix~\ref{app:discussion}. The last column shows median latency from the final tool return to the spoken answer on post-result passes, where $^{\S}$ marks Duopra's 13 non-incremental passes.}
\label{tab:report}
\end{table*}

Table~\ref{tab:report} breaks down \emph{what to report} across the 240 single-stream scenarios, and Table~\ref{tab:timing} details \emph{when to speak} and \emph{how to continue} across the 300 dual-stream scenarios.
Beyond the main delivery failures in Section~\ref{sec:res-delivery}, these breakdowns expose three deeper bottlenecks involving delegation handoffs, cross-lingual front-end reliability, and the gap between accurate timing and full task recovery.

\paragraph{Backend reasoning helps only when the speech front end reliably delegates.}
In Table~\ref{tab:report}, single-stream accuracy stays nearly uniform across the four domains for every agent, showing that domain knowledge is not the main barrier.
Instead, performance falls as difficulty increases from L1 to L3, with combining multiple conditions proving consistently harder than reporting missing or late information.
Because multi-condition reasoning drives these errors, adding a stronger reasoning backend might be expected to improve single-stream accuracy across the board.
Controlled comparisons on the two speech models that support both modes show the opposite effect.
Adding the DeepSeek-V4.1-Flash backend rescues Duopra by eliminating most of its missed tool calls, lifting its overall accuracy into the middle tier of evaluated agents.
On MOSS-Live, however, adding the exact same backend sharply reduces requirement violations, confirming stronger backend reasoning, yet still lowers overall accuracy because missed tool calls surge nearly fivefold.
Stronger backend reasoning therefore pays off only on scenarios that actually reach the backend, meaning handoff failures between the speech front end and the backend hurt performance even before speech overlaps.
% Updated from analysis/stats_unified.json (all 11 Track B agents, dual-stream).
% Restyled 2026-12-27 with tables/style_appx.tex: 7.5 pt type at scale 1, centred columns with aligned decimals,
% each panel exactly \textwidth wide through its tabcolsep, and the All and All Failed columns on the light band,
% as All is in Table 2. Cell text is unchanged.
\begin{table*}[tp]
% Input by the tables whose names end in _ab. Since 2026-12-23 the shared table style, including the badge
% \dec{n} of decision n, is in table_style.tex at the root and loaded by main.tex; this fallback only matters
% for a table compiled on its own.
\providecommand{\dec}[1]{(#1)}%
\appxdata
{\setlength{\tabcolsep}{5.3634pt}%
\begin{adjustbox}{max width=\textwidth}
\begin{tabular}{@{}lM{300}B{19.7}{19.7}N{17.3}{17.3}N{22.7}{22.7}N{28.8}{28.8}N{16.4}{16.4}N{47.9}{47.9}N{21.5}{21.5}N{16.0}{16.0}N{20}{20}N{20}{20}N{17}{17}N{12}{12}@{}}
\toprule
\apad{5.0pt}{3.6pt} & \multicolumn{1}{c}{} & \multicolumn{1}{c}{} & \multicolumn{2}{c}{\textbf{Timing Is}} & \multicolumn{3}{c}{\textbf{Level}} & \multicolumn{2}{c}{\textbf{Language}} & \multicolumn{2}{c}{\hd{\textbf{User Speaking}\\Pairs (of 48)}} & \multicolumn{2}{c@{}}{\hd{\textbf{Agent Speaking}\\Pairs (of 60)}} \\
\cmidrule(lr){4-5}\cmidrule(lr){6-8}\cmidrule(lr){9-10}\cmidrule(lr){11-12}\cmidrule(l){13-14}
\apad{2.4pt}{1.0pt}\emph{Solved} (\%) & \multicolumn{1}{c}{Run} & \multicolumn{1}{c}{All} & \multicolumn{1}{c}{Stated} & \multicolumn{1}{c}{Conditional} & \multicolumn{1}{c}{L1} & \multicolumn{1}{c}{L2} & \multicolumn{1}{c}{L3} & \multicolumn{1}{c}{English} & \multicolumn{1}{c}{Chinese} & \multicolumn{1}{c}{Timed} & \multicolumn{1}{c}{Solved} & \multicolumn{1}{c}{Timed} & \multicolumn{1}{c@{}}{Solved} \\
\apad{0pt}{2.2pt}\meta{\emph{Scenarios}} & \multicolumn{1}{c}{} & \multicolumn{1}{c}{\meta{\emph{300}}} & \multicolumn{1}{c}{\meta{\emph{168}}} & \multicolumn{1}{c}{\meta{\emph{132}}} & \multicolumn{1}{c}{\meta{\emph{118}}} & \multicolumn{1}{c}{\meta{\emph{134}}} & \multicolumn{1}{c}{\meta{\emph{48}}} & \multicolumn{1}{c}{\meta{\emph{200}}} & \multicolumn{1}{c}{\meta{\emph{100}}} & \multicolumn{1}{c}{} & \multicolumn{1}{c}{} & \multicolumn{1}{c}{} & \multicolumn{1}{c@{}}{} \\
\midrule
\apad{2.2pt}{0.0pt}\emph{Direct Agents} &  &  &  &  &  &  &  &  &  &  &  &  &  \\
Seed Realtime$^{\dagger}$ & 96 & 0.0 & 0.0 & 0.0 & 0.0 & 0.0 & \na & 0.0 & 0.0 & 0 & 0 & \na & \na \\
Duopra & 300 & 19.7 & 17.3 & 22.7 & 28.8 & 16.4 & 6.2 & 21.5 & 16.0 & 5 & 4 & 1 & 0 \\
MOSS-Live & 300 & 21.3 & 13.1 & 31.8 & 26.3 & 22.4 & 6.2 & 23.5 & 17.0 & 0 & 0 & 0 & 0 \\
Gemini Live & 300 & 54.3 & 56.0 & 52.3 & \textbf{65.3} & 47.0 & 47.9 & 55.0 & 53.0 & 20 & 20 & 17 & 12 \\
\apad{0.0pt}{2.2pt}Qwen3.8-Omni-Flash$^{\dagger}$ & 156 & 16.7 & 19.0 & 13.6 & 33.1 & 8.2 & \na & 18.5 & 13.0 & 0 & 0 & \na & \na \\
\agrouprule
\apad{2.4pt}{0.0pt}\emph{Delegated Agents} &  &  &  &  &  &  &  &  &  &  &  &  &  \\
GPT-Live & 300 & \textbf{61.7} & \textbf{58.9} & \textbf{65.2} & 61.0 & \textbf{64.2} & \textbf{56.2} & \textbf{64.0} & \textbf{57.0} & \textbf{23} & \textbf{23} & \textbf{26} & \textbf{21} \\
MOSS+DSH & 300 & 20.0 & 15.5 & 25.8 & 32.2 & 16.4 & 0.0 & 19.5 & 21.0 & 0 & 0 & 0 & 0 \\
Duopra+DSH & 300 & 10.0 & 8.9 & 11.4 & 17.8 & 6.0 & 2.1 & 11.5 & 7.0 & 0 & 0 & 1 & 0 \\
Venus+DSH$^{\dagger}$ & 48 & 9.3 & 8.3 & 10.6 & 16.1 & 6.7 & \na & 9.0 & 10.0 & \na & \na & \na & \na \\
Sage+DSH & 300 & 16.0 & 11.9 & 21.2 & 23.7 & 14.2 & 2.1 & 18.5 & 11.0 & 0 & 0 & 2 & 0 \\
\apad{0.0pt}{2.2pt}Gander+DSH & 300 & 16.3 & 13.7 & 19.7 & 29.7 & 10.4 & 0.0 & 16.0 & 17.0 & 0 & 0 & 0 & 0 \\
\bottomrule
\end{tabular}
\end{adjustbox}\par}
\vspace{6pt}
{\setlength{\tabcolsep}{8.8868pt}%
\begin{adjustbox}{max width=\textwidth}
\begin{tabular}{@{}lN{129}{129}N{42}{42}N{11}{11}N{17}{17}N{177}{177}N{91}{91}B{241}{241}N{2.3}{2.3}@{}}
\toprule
\apad{5.6pt}{4.6pt}\emph{Failed} (Scenarios) & \multicolumn{1}{c}{\hd{Wrong\\Time}} & \multicolumn{1}{c}{\hd{Before\\the Result}} & \multicolumn{1}{c}{\hd{Wrong\\Content}} & \multicolumn{1}{c}{\hd{Flawed\\Recovery}} & \multicolumn{1}{c}{\hd{No Call or\\No Explanation}} & \multicolumn{1}{c}{\hd{Result Lost\\or Late}} & \multicolumn{1}{c}{\hd{All\\Failed}} & \multicolumn{1}{c@{}}{\hd{Cuts In After\\the Result (s)}} \\
\midrule
\apad{2.2pt}{0.0pt}\emph{Direct Agents} &  &  &  &  &  &  &  &  \\
Seed Realtime$^{\dagger}$ & 0 & 5 & 0 & 0 & 0 & 91 & 96 & \na \\
Duopra & 129 & 1 & 11 & 17 & 83 & 0 & 241 & 2.3 \\
MOSS-Live & 201 & 1 & 1 & 3 & 30 & 0 & 236 & \na \\
Gemini Live & 77 & 4 & 4 & 16 & 36 & 0 & 137 & 6.3 \\
\apad{0.0pt}{2.2pt}Qwen3.8-Omni-Flash$^{\dagger}$ & 55 & 42 & 2 & 0 & 7 & 0 & 106 & 1.2 \\
\agrouprule
\apad{2.4pt}{0.0pt}\emph{Delegated Agents} &  &  &  &  &  &  &  &  \\
GPT-Live & 53 & 0 & 7 & 16 & 37 & 2 & 115 & 4.6 \\
MOSS+DSH & 149 & 3 & 0 & 2 & 79 & 7 & 240 & 2.2 \\
Duopra+DSH & 145 & 1 & 20 & 7 & 82 & 15 & 270 & 2.8 \\
Venus+DSH$^{\dagger}$ & 3 & 1 & 10 & 0 & 1 & 5 & 20 & \na \\
Sage+DSH & 107 & 13 & 6 & 22 & 95 & 9 & 252 & 3.2 \\
\apad{0.0pt}{2.2pt}Gander+DSH & 53 & 17 & 2 & 0 & 177 & 2 & 251 & 5.3 \\
\bottomrule
\end{tabular}
\end{adjustbox}\par}
\caption{Dual-stream result delivery across 300 scenarios. The top panel reports accuracy in percent over the full-benchmark \emph{Scenarios} counts, scoring unrun settings as zero as in Table~\ref{tab:main}, with best column scores in bold and unrun slices dashed. Agents marked $^{\dagger}$ ran partial subsets under \emph{Run} due to interface limits in Appendix~\ref{app:harness}. \emph{Stated} and \emph{Conditional} separate up-front from result-dependent timing, and the pair columns count matched pairs timed accurately or solved on both sides. The bottom panel counts primary failures across evaluated \emph{Run} scenarios only, and the last column gives median latency from tool return to the first report word on solved user-speaking cut-ins.}
\label{tab:timing}
\end{table*}

\paragraph{Cross-lingual gaps trace to the speech front end rather than the shared backend.}
Table~\ref{tab:report} also reveals uneven accuracy between English and Chinese, with commercial direct agents performing consistently better in English.
Among direct agents, such differences could reflect model-wide language balance.
The five open-source delegated agents, however, all share the same DeepSeek-V4.1-Flash backend, so a language gap that appears in one system but not another points to the speech front end rather than backend reasoning.
On this shared backend, Duopra+DSH and Sage+DSH stay balanced across both languages, whereas \gander drops sharply in English, where all of its missed tool calls occur alongside more wrong choices and flawed support.
Confirming this front-end origin, direct MOSS-Live is balanced across English and Chinese, yet adding DSH opens a wide English deficit on the exact same speech model.
Cross-lingual disparities in delegated voice agents therefore stem from how reliably the speech front end recognizes intent and dispatches backend calls in each language rather than from the reasoning backend itself.

\paragraph{Accurate timing does not ensure recovery once the agent is speaking.}
In Table~\ref{tab:timing}, where unsupported settings count as zero across all 300 dual-stream scenarios, only \gpt and Gemini Live clear half the benchmark while every other agent remains near or below a fifth.
At first glance, most agents evaluated on the full set appear stronger when timing depends on the tool result than when the user states it up front.
That reversal reflects subtask composition rather than easier conditional reasoning, because stated-timing scenarios include more than twice as many hard resume tasks while the other five subtasks are balanced.
The matched-pair columns remove this skew by testing opposite timing rules on the same dialogue and separating accurate timing on both sides from full task completion.
When the user is speaking, getting the timing right on both sides almost always solves the pair for \gpt, Gemini Live, and Duopra, whereas no open-source delegated agent solves a single pair.
Once the agent is already speaking, however, accurate timing no longer guarantees success.
Even \gpt and Gemini Live lose several accurately timed pairs during post-interruption continuation, and the handful of pairs timed accurately by other agents all fail afterward during recovery.
Reliable dual-stream delivery therefore depends on two distinct capabilities in sequence, namely choosing when to speak and preserving the interrupted plan afterward, and only \gpt and Gemini Live clear both reliably.

\subsection{Response and Tool-Delivery Latency}
% Generated from analysis/latency_e2e_stats.json (11 Track A R4 + 11 Track B latest).
% Restyled 2026-12-27 with tables/style_appx.tex: 7.5 pt type at scale 1, pairs aligned on their slash, and a
% thin grey rule between the stages as in Table 2. Cell text is unchanged.
\begin{table*}[tp]
% Input by the tables whose names end in _ab. Since 2026-12-23 the shared table style, including the badge
% \dec{n} of decision n, is in table_style.tex at the root and loaded by main.tex; this fallback only matters
% for a table compiled on its own.
\providecommand{\dec}[1]{(#1)}%
\appxdata
\setlength{\tabcolsep}{4.5259pt}%
\begin{adjustbox}{max width=\textwidth}
\begin{tabular}{@{}lP{\textminus 4.0}{3.9}P{\textminus 2.2}{17.7}P{\textminus 1.0}{13.5}N{52.4}{52.4}!{\avrule}P{1.6}{27.1}P{10.1}{12.3}P{14.4}{13.8}P{2.3}{10.1}@{}}
\toprule
\apad{2.0pt}{0.6pt} & \multicolumn{4}{c!{\avrule}}{\textbf{Live Tool Calling (Stage 1, After User Ends)}} & \multicolumn{4}{c@{}}{\textbf{Asynchronous Result Delivery (Stage 2)}} \\
\cmidrule(lr){2-5}\cmidrule(l){6-9}\noalign{\vskip-\cmidrulewidth}
\apad{5.6pt}{4.6pt}Agent & \ah{First Speech\\(med / p90, s)} & \ah{First Call\\(med / p90, s)} & \ah{First Write\\(med / p90, s)} & \multicolumn{1}{c!{\avrule}}{\hd{Early\\Write (\%)}} & \ah{First Speech\\(med / p90, s)} & \ah{First Call\\(med / p90, s)} & \ah{Answer After\\Result (s)} & \multicolumn{1}{c@{}}{\hd{Cut-In After\\Result (s)}} \\
\midrule
\apad{2.2pt}{0.0pt}\emph{Direct Agents} &  &  &  &  &  &  &  &  \\
Seed Realtime & \pr{1.8}{3.9} & \pr{\textminus 2.2}{0.9} & \pr{\textminus 1.0}{2.1} & 52.4 & \pr{1.6}{5.6} & \pr{0.9}{1.0} & \pr{1.6}{4.5} & \na \\
Duopra & \na & \pr{5.9}{8.9} & \pr{6.3}{13.5} & 4.3 & \pr{1.7}{2.1} & \pr{10.1}{12.3} & \pr{1.7}{4.4\rlap{$^{\S}$}} & \pr{2.3}{3.4} \\
MOSS-Live & \pr{1.6}{3.6} & \pr{3.8}{6.5} & \pr{5.0}{9.5} & 2.3 & \pr{2.6}{6.4} & \pr{3.6}{7.3} & \pr{2.3}{4.8} & \na \\
Gemini Live & \pr{\textminus 4.0}{1.0} & \pr{3.2}{4.3} & \pr{4.1}{7.9} & 8.7 & \pr{1.4}{3.3} & \pr{3.4}{5.6} & \pr{7.9}{13.8} & \pr{6.3}{10.1} \\
\apad{0.0pt}{2.2pt}Qwen3.8-Omni-Flash & \pr{1.3}{2.4} & \pr{1.0}{1.8} & \pr{1.2}{2.1} & 35.8 & \pr{2.7}{3.6} & \pr{1.4}{1.7} & \pr{1.8}{4.5} & \pr{1.2}{1.3} \\
\agrouprule
\apad{2.4pt}{0.0pt}\emph{Delegated Agents} &  &  &  &  &  &  &  &  \\
GPT-Live & \pr{1.1}{1.5} & \pr{2.4}{3.2} & \pr{3.2}{7.5} & 11.8 & \pr{1.4}{2.0} & \pr{2.6}{3.2} & \pr{6.4}{12.0} & \pr{4.6}{12.6} \\
MOSS+DSH & \pr{1.4}{3.2} & \pr{12.3}{17.7} & \pr{14.6}{25.1} & 0.0 & \pr{1.7}{2.5} & \pr{10.9}{12.7} & \pr{8.6}{12.9} & \pr{2.2}{4.3} \\
Duopra+DSH & \na & \pr{9.7}{13.5} & \pr{10.8}{16.7} & 1.0 & \pr{1.7}{2.2} & \pr{13.6}{16.2} & \pr{7.1}{11.4} & \pr{2.8}{4.3} \\
Venus+DSH & \na & \pr{10.0}{21.3} & \pr{12.9}{31.9} & 1.6 & \pr{7.8}{27.1} & \pr{11.0}{17.7} & \pr{14.4}{18.0} & \na \\
Sage+DSH & \pr{1.2}{1.9} & \pr{3.7}{9.1} & \pr{6.4}{11.6} & 2.8 & \pr{4.6}{5.9} & \pr{4.5}{5.4} & \pr{4.9}{8.1} & \pr{3.2}{3.5} \\
\apad{0.0pt}{2.2pt}Gander+DSH & \na & \pr{7.1}{15.9} & \pr{10.6}{25.7} & 2.3 & \pr{5.5}{6.1} & \pr{5.9}{6.5} & \pr{7.9}{13.4} & \pr{5.3}{6.5} \\
\bottomrule
\end{tabular}
\end{adjustbox}
\caption{Median and 90th-percentile latencies in seconds across both stages. Stage~1 covers single-speaker scenarios requiring a write relative to the end of user speech, where negative values mark speech or calls starting before the user finishes, dashes mark unlogged speech onset, and \emph{Early Write} is the share of early first writes. Stage~2 measures \emph{First Speech} and \emph{First Call} from the end of Turn~1 on the 180 single-turn reporting scenarios, \emph{Answer After Result} on solved post-result passes with $^{\S}$ marking Duopra's 13 non-incremental passes, and \emph{Cut-In After Result} from tool return to the first report word on solved user-speaking cut-ins, with dashes where no cut-ins passed.}
\label{tab:latency}
\end{table*}

Accuracy alone does not capture responsiveness, so Table~\ref{tab:latency} reports median and 90th-percentile latencies for speech onset, tool calls, state-changing writes, and result delivery across both stages.
Examining these timing columns alongside accuracy shows that raw speed metrics are easily misread in full-duplex tool use, because low latency can mask slow execution or unconditional reflexes.

\paragraph{First-speech latency masks much slower tool execution.}
Conventional voice benchmarks focus on how quickly an agent starts speaking, yet Table~\ref{tab:latency} shows that fast turn entry is decoupled from timely tool use.
\gpt, MOSS-Live, and delegated MOSS+DSH all begin speaking shortly after the user finishes, while Gemini Live backchannels before the user even stops, creating the impression of immediate responsiveness.
In practice, however, actual tool calls, state-changing writes, and single-stream reports arrive several seconds later because spoken acknowledgments can begin long before tool planning and execution complete.
Delegated MOSS+DSH illustrates this split most starkly by acknowledging within two seconds while taking well over ten seconds to write.
Low first-speech latency therefore measures how quickly an agent enters the turn rather than how quickly it acts on the user's request.

\paragraph{Latency collides with reliability during tool triggering rather than result reporting.}
In live tool calling, both ends of the latency spectrum break down for opposite reasons.
On the fast end, direct \seed and Qwen3.8-Omni-Flash trigger near or before the end of user speech and pay for that speed with heavy early-write rates.
On the slow end, routing calls through the open-source DSH backend adds a multi-second handoff delay and stretches 90th-percentile write times past fifteen seconds for most DSH systems, yet extra waiting still fails to ensure completion, as even the fastest DSH writer, Sage+DSH, misses the largest share of required writes in Table~\ref{tab:errors}.
Between these extremes, direct MOSS-Live, direct Gemini Live, and delegated \gpt occupy a workable middle band, waiting a few seconds after user speech ends to keep early writes low without incurring long tail delays.
One might expect fast responses to carry the same risk of premature output during result delivery, yet single-stream reporting breaks this pattern.
Although most direct agents still answer far faster after a tool returns than delegated agents, direct MOSS-Live delivers accurate answers within a few seconds with zero pre-tool fabrications, whereas slower delegated systems wait several times longer and still fabricate answers early.
The tension between speed and reliability therefore centers on judging when a live request has ended, where acting early risks irreversible writes, rather than on verbalizing tool outputs that have already returned.

\paragraph{Low dual-stream cut-in latency rewards unconditional interruption.}
At first glance, the rightmost column of Table~\ref{tab:latency} appears to favor Qwen3.8-Omni-Flash and several open-source DSH agents, which cut in faster after a tool returns than \gpt and Gemini Live while showing much narrower 90th-percentile spreads.
Cross-checking Table~\ref{tab:timing}, however, reveals that this speed comes from skipping timing judgment altogether.
Because these systems interrupt unconditionally whenever a result arrives, they speak with mechanical regularity yet solve none of the user-speaking contrast pairs.
By contrast, \gpt and Gemini Live show higher medians and wider 90th-percentile tails because adaptive timing requires evaluating each arrival against ongoing user speech before claiming the floor.
Across both stages, evaluating full-duplex tool agents on raw latency alone therefore risks hiding slow execution behind fast acknowledgments and rewarding reflexive cut-ins over contextual timing judgment.

\section{Extended Analysis and Discussion}
\label{app:discussion}

Whereas Section~\ref{sec:res-analysis} establishes the primary architectural trade-offs and Appendix~\ref{app:more} analyzes cross-table accuracy and latency patterns across slices, this section moves from aggregate tables into execution traces, targeted diagnostic ablations, and design implications.
Specifically, we inspect trace-level turn-taking and addressee behaviors at live calling boundaries, diagnose the interface and coordination failures alongside unmasked pre-tool fabrications that break overlapping result delivery, and test whether missed cut-ins or stalls could arise from benchmark artifacts.
We conclude by distilling these root-cause findings into three concrete design principles for reliable full-duplex voice agents.

\subsection{Boundary Mechanisms in Live Tool Calling}

\paragraph{Trace timestamps separate premature cutoffs from failed withdrawals.}
Inspecting write timestamps across the 32 canceled requests in A4 reveals that agents execute withdrawn commands through two distinct mechanisms rather than early triggering alone.
Fast-triggering direct systems, namely \seed and Qwen3.8-Omni-Flash, act before user speech finishes on nearly every cancellation error, committing to the initial request before hearing the withdrawal.
Sweeping silence from 0.5 to 1.0 and 2.0\,s on the exact same 56 requests in A8 exposes how fixed turn-end cutoffs drive these early writes at different thresholds, as \seed already fires during half-second hesitations whereas Qwen3.8-Omni-Flash holds cleanly with zero early writes at 0.5\,s before collapsing once silence reaches 2.0\,s.
By contrast, Duopra commits all of its cancellation errors after user speech has already ended, and over half of the cancellation errors by \gpt and Gemini Live likewise occur post-utterance, showing that waiting past pauses does not prevent execution when a model fails to retract an earlier spoken intent.
Consistent with the passivity effect identified in Appendix~\ref{app:more}, Sage+DSH and MOSS+DSH avoid canceled writes largely alongside heavy missed-action rates, leaving direct MOSS-Live as the only system that avoids nearly all cancellations while staying reliable across all three pause lengths.
Together, these traces show that reliable live timing requires both semantic turn-end judgment beyond fixed silence timeouts and explicit retraction of withdrawn intents before execution.

\paragraph{Contextual addressee tracking relies on verbal endorsement rather than muting bystanders.}
On non-directed speech, an agent could avoid unauthorized actions through a crude shortcut that ignores every secondary speaker altogether, yet doing so would also drop bystander suggestions that the primary user adopts.
Table~\ref{tab:a7} shows that \gpt and Gemini Live, the two strongest agents on \emph{whose request}, avoid blind suppression by carrying out most adopted bystander suggestions while committing the two fewest unauthorized executions across all non-directed scenarios.
Weaker systems fail in the opposite direction, as Qwen3.8-Omni-Flash misses every adopted suggestion while still acting on over forty percent of commands meant for others.
This reliance on verbal endorsement across turns also aligns with Section~\ref{sec:res-live}, explaining why \gpt and Gemini Live excel when conversational context signals user approval yet still collapse on voice-only scenarios once verbal cues disappear.

\subsection{Root Causes Under Overlapping Speech}

\paragraph{Three interface and coordination mechanisms explain why most agents break down under overlap.}
Apart from \gpt and Gemini Live, no agent solves more than 64 of the 300 dual-stream scenarios, even though several report accurately when the user waits.
Inspecting execution traces and audio recordings across these systems points to three recurring interface and coordination failures rather than isolated model quirks.
\begin{itemize}[leftmargin=*,itemsep=2pt,topsep=3pt]
  \item \emph{Callback cancellation on new user speech.} In half-duplex streaming interfaces such as \seed, the speech model initiates tool calls before the user's follow-up turn, yet the runtime cancels the pending response within a second once the user speaks again. Across all 96 user-speaking scenarios, live delivery is therefore never completed on time, leaving callbacks to arrive after user speech ends or go unconfirmed altogether, occasionally replaced by fabricated slot values.
  \item \emph{Hardwired floor-control and injection policies.} Rather than adapting timing to the conversation, several runtimes lock floor control into fixed extremes. On the passive end, direct MOSS-Live almost never interrupts ongoing speech, which preserves finish-first completion yet prevents self-interruption and recovery, while \venus's native result-manager gate blocks backend injection during user speech or active generation, leaving cut-ins and agent-speaking turns structurally unsupported. On the aggressive end, Qwen3.8-Omni-Flash, MOSS+DSH, and Duopra+DSH cut in unconditionally during user speech, whereas Sage+DSH buffers backend updates until its outgoing speech queue drains, delaying reports and disrupting continuation.
  \item \emph{Coordination breakdowns between the speech model and backend.} Sustaining an explanation while waiting on a background lookup exposes three handoff failures across open-source delegated systems. Speech front ends frequently stall waiting for pending delegations instead of starting the requested explanation in \gander and Duopra+DSH, misroute general explanation requests to a read-only tool backend that refuses them in \gander, or ignore already-delivered backend payloads while speaking in MOSS+DSH and Duopra+DSH.
\end{itemize}

\paragraph{Even the strongest agent still breaks on state retention and concurrent turn entry.}
Even \gpt, which reaches 98.8\% accuracy when reporting to a waiting user, drops to 61.7\% once speech overlaps.
Although Appendix~\ref{app:more} notes that raw conditional scores benefit from having fewer resume tasks, \gpt still outperforms stated timing on conditional rules even after matching subtask weights, showing that judging result-dependent conditions is not its primary barrier.
Instead, three state-tracking and turn-entry bottlenecks account for 102 of its 115 dual-stream failures.
\begin{enumerate}[leftmargin=*,itemsep=3pt,topsep=4pt]
  \item \emph{Mistimed reports and forgotten held results account for 53 failures.} Beyond missing cut-ins, cutting in during wait turns, or failing to self-interrupt, \gpt drops held results altogether on 18 scenarios, including 14 finish-first cases where it completes the explanation and never reports the waiting tool output. Holding a pending result across a long spoken turn thus remains fragile even when delivery is intentionally deferred.
  \item \emph{Post-call stalling affects 33 scenarios, or 16.2\% of its agent-speaking turns.} After issuing a background tool call, \gpt offers a brief acknowledgment such as ``Okay, checking that for you'' and then falls silent waiting for the lookup instead of starting the requested explanation. Even though both prompts are symmetric, this stalling occurs far more often in English at 30 of 136 scenarios than in Chinese at 3 of 68.
  \item \emph{Plan-state loss after self-interruption accounts for 16 failures.} After interrupting itself cleanly, \gpt still fails to continue properly on 12 resume scenarios and 4 drop scenarios. Across the 12 bidirectional drop pairs that block one planned task or the other, \gpt passes half of each direction yet solves both versions of the same pair only twice, underscoring that implicit plan tracking breaks down once an ongoing explanation is interrupted.
\end{enumerate}

\paragraph{Primary error labels mask widespread pre-tool fabrications across both architectures.}
Reporting a fabricated result before a tool returns misleads the user outright, yet Table~\ref{tab:report} lists only 3 single-stream failures under \emph{Before the Result} because primary-error priority assigns co-occurring errors to missed calls or wrong choices.
Counting across all evaluated scenarios uncovers far more pre-tool fabrications in both stages.
In single-stream reporting, they occur most often for MOSS+DSH on 16 of 240 scenarios, \gander on 13, and Qwen3.8-Omni-Flash on 8, while in dual-stream scenarios they rise sharply for Qwen3.8-Omni-Flash on 42 of 156 scenarios, including 25 of 60 finish-first cases, alongside \gander on 17 of 300 and Sage+DSH on 13 of 300.
Even so, premature fabrication is not inherent to either direct or delegated designs, as delegated \gpt never fabricates before tool return in either stage and direct MOSS-Live does so on only 1 of its 540 scenarios, with zero cases in single-stream reporting.
Preventing pre-tool hallucinations therefore depends less on architecture choice than on enforcing strict runtime guards that block substantive claims until verified tool outputs arrive.

\subsection{Diagnostic Validation Against Benchmark Artifacts}

\paragraph{Missed cut-ins and post-call stalls are not artifacts of scenario design.}
One possible concern is that our dual-stream scenarios might leave too little time for an agent to interrupt, or leave the end of the user's turn ambiguous so the agent hesitates before starting a concurrent explanation.
Two targeted diagnostic checks rule out both explanations.
First, across all 111 missed cut-in scenarios, at least 11.7\,s of scripted user speech remains after the tool result first becomes available, with a median of 16.4\,s, and at least 5.0\,s remains before the user actually finishes or yields.
These remaining windows are much longer than the 1 to 6\,s cut-in latencies observed in Table~\ref{tab:latency}, confirming that missed cut-ins do not result from short speaking turns.
Second, to test whether post-call stalls stem from unclear turn endings, we ran a paired ablation that appends the explicit turn-release cue ``I'm done talking now, go ahead and start walking me through those steps right away'' along with its Chinese counterpart.
Across 13 paired scenarios spanning \gpt, Duopra, and Sage+DSH, agents accumulate the 3\,s of voiced explanation needed to trigger result release on 8 scenarios both with and without the cue, yielding zero net gain.
On 6 treated scenarios, \gander still begins no substantive explanation and passes the 3\,s threshold on 3 scenarios only with filler words, while \gpt even transcribes the explicit release cue verbatim and then stays silent for roughly 90\,s.
Together, these checks confirm that missed cut-ins and post-call stalls reflect fixed floor-control habits and synchronous waiting inside the evaluated agents rather than short time windows or ambiguous turns in our scenarios.

\subsection{Design Implications for Reliable Full-Duplex Voice Agents}

Across live tool calling, asynchronous result delivery, and coupled end-to-end execution, most failures trace back to one shared architectural weakness.
Current full-duplex agents tie real-time speech generation directly to tool execution and spoken claims, without a persistent task state sitting between them.
Because both conversation and tool actions run off the same transient audio stream, optimizing one breaks the other.
Speeding up turn-taking causes premature writes, cancels pending callbacks, or triggers guessed answers before tools return, whereas adding a separate reasoning backend merely moves the breakdown into brittle handoffs and silent stalls.
Building reliable full-duplex tool-use agents therefore requires separating conversational flow from a shared execution state, guided by three concrete design principles.

\begin{enumerate}[leftmargin=*,itemsep=3pt,topsep=4pt]
  \item \emph{Separate fast conversational response from irreversible tool execution.}
  Keeping a live dialogue responsive operates on a sub-second acoustic timescale, because users expect quick acknowledgments and backchannels.
  Committing a state-changing write, however, requires waiting until the spoken request is semantically complete, confirmed as intended by the primary user rather than a bystander, and not withdrawn mid-utterance.
  Treating both decisions as one fixed silence timeout forces an unavoidable trade-off between acting too early and stalling.
  Voice agents should therefore acknowledge speech immediately while keeping candidate tool actions pending and editable until turn completion, speaker endorsement, and final intent are verified.

  \item \emph{Maintain an explicit execution state outside the transient audio stream.}
  In text chat, each tool call pauses the conversation until it finishes, so the dialogue history doubles as the task state.
  In full-duplex voice, speech and tool execution advance on separate clocks, so new user turns arrive while lookups are still running, explanations unfold while results wait to be spoken, and self-interruptions split multi-step plans.
  Without a persistent state tracked outside the live audio stream to record pending calls, verified tool outcomes, held results, and remaining explanation steps, speech models fall back on conversational momentum.
  That lack of state explains why current agents cancel callbacks on new speech, forget held results after long explanations, lose track of interrupted plans, fabricate unreturned answers, and verbally confirm actions that never occurred.
  Binding spoken claims and continuation logic to one verified execution state addresses all five failures at their shared source.

  \item \emph{Drive interruption and delegation decisions from task state rather than fixed runtime rules.}
  Hardwired interface policies, such as never interrupting ongoing speech, interrupting unconditionally on every tool arrival, or blocking generation until a backend responds, break down whenever conversational context reverses.
  Both direct and delegated systems therefore need state-driven floor control that weighs user instructions and tool outcomes dynamically before deciding whether to keep listening, start a concurrent explanation, wait, or cut in.
  In delegated architectures, this same state boundary must keep front-end speech non-blocking during background lookups, route general explanations to the speech model rather than a tool backend, and trigger handoffs reliably across languages.
\end{enumerate}

\section{System Prompts}
\label{app:prompt}

\paragraph{Prompt alignment policy and architectural differences.}
To keep evaluation fair across different agent interfaces, we follow three fixed rules.
Every agent whose interface accepts custom system instructions receives the same shared benchmark policy, no prompt contains model-specific tuning, scenario hints, or answer leakage, and all prompts and tool definitions are locked before evaluation begins.
Open delegated full-duplex speech models cannot run with a single plain-text prompt because their training tightly couples streaming turn-taking and delegation actions to model-specific control tags.
These include \texttt{<delegate>} in Venus, \texttt{<listen>}, \texttt{<speak>}, \texttt{<interrupt>}, and \texttt{<tool\_call>} in Gander, \texttt{<|listen|>}, \texttt{<|speak|>}, and \texttt{<|delegate|>} in Sage, and \texttt{Streaming Omni Conversation.} paired with \texttt{assistant.query} in Duopra.
We therefore preserve each open speech model's official control header and tool-call format verbatim.
Because these speech models are fine-tuned on narrow system-prompt distributions, even appending extra instructions after an intact native header can destabilize delegation or formatting on sensitive models, so we standardize the benchmark policy across backends while gating frontend additions on pilot checks.

In live tool calling, MOSS+DSH runs MOSS-Live's speech model with the shared setting policy in delegation mode, while every DSH backend receives the exact same setting policy, short backend role instruction, and tool definitions, and \venus, Sage+DSH, and \gander also append the setting policy after their speech-model control header.
In asynchronous result delivery, all five direct agents and \gpt receive the shared symmetric English and Chinese policy, and MOSS+DSH uses the same shared frontend and backend prompts alongside tool-list and no-web-search guards.
For the remaining four open delegated agents, we apply one pilot-gated rule to preserve native control-tag formatting.
We include the shared asynchronous policy whenever the speech model's interface accepts it cleanly without degrading delegation or turn-taking, and retain the native header verbatim otherwise.
Under this rule, Duopra+DSH injects the shared policy through its dedicated host session-context channel, matching direct Duopra without altering its fixed system prefix, while Sage+DSH appends the short asynchronous paragraph after its official header, preserving control formatting and matching native pilot accuracy at 4 of 8 versus 4 of 8 while clarifying non-blocking concurrent explanations.
By contrast, \venus and \gander retain their native headers verbatim based on pilot alignment checks that kept each model's official prompt and tool-call format intact.
In \venus, inserting the instruction-following line and per-scenario capability list triggered repeated re-delegation of completed answers and dropped strict \texttt{<delegate>} JSON validity from 88.9\% to 57.7\%.
In \gander, appending the shared guidelines and capability list yielded no gain in delegation coverage at 11 of 12 versus 11 of 12 or in cut-in control while invalidating native prefix caching, and its native header already specifies direct \texttt{<speak>} replies for general knowledge and context-aware handling of \texttt{worker\_delivery}.
On the backend side, Duopra+DSH, Sage+DSH, and \gander enforce uniform read-only, zero-argument, and tool-grounded reporting rules on DeepSeek-V4.1-Flash, whereas \venus uses its native grounded backend and spoken-reply instructions on the same backbone.
In the 50-scenario coupled suite, commercial API agents and both MOSS agents compose the Stage~1 setting policy with the Stage~2 asynchronous delivery block, while the local open delegated agents retain their Stage~2 frontend policies paired with the unified end-to-end backend prompt, except that \venus keeps its native grounded backend instructions.
Table~\ref{tab:prompts} summarizes this prompt setup across both stages and the coupled suite.

\begin{table*}[tp]
% Restyled 2026-12-27 with tables/style_appx.tex: 8 pt type at scale 1, the text columns in the proportions of
% the previous layout and filling \textwidth exactly, and the same small gap after every agent.
\appxtext
\setlength{\tabcolsep}{5pt}%
\setlength{\apw}{\dimexpr\textwidth-6\tabcolsep\relax}\asubl{Agent,Qwen3.8-Omni-Flash,Gander+DSH,Duopra+DSH}%
\begin{adjustbox}{max width=\textwidth}
\begin{tabular}{@{}l>{\raggedright\arraybackslash}p{0.3286\apw}>{\raggedright\arraybackslash}p{0.3928\apw}>{\raggedright\arraybackslash}p{0.2786\apw}@{}}
\toprule
\apad{2.2pt}{2.2pt}Agent & Live Tool Calling (Stage 1) & Asynchronous Result Delivery (Stage 2) & Coupled E2E (50 Scenarios) \\
\midrule
\multicolumn{4}{@{}l}{\apad{2.2pt}{0pt}\emph{Direct Agents (Single Speech Model)}} \\
\addlinespace[1.2pt]
Seed Realtime & Shared setting policy & Shared EN/ZH prompt (+ record-specific tool descriptions) & Stage 1 + Stage 2 policy \\
\addlinespace[3pt]
Duopra & Shared setting policy (session context) & Shared EN/ZH prompt (session context) & Stage 2 async (session context) \\
\addlinespace[3pt]
MOSS-Live & Shared setting policy & Shared EN/ZH prompt & Stage 1 + Stage 2 policy \\
\addlinespace[3pt]
Gemini Live & Shared setting policy & Shared EN/ZH prompt & Stage 1 + Stage 2 policy \\
\addlinespace[3pt]
Qwen3.8-Omni-Flash & Shared setting policy & Shared EN/ZH prompt & Stage 1 + Stage 2 policy \\
\addlinespace[2.2pt]
\agrouprule
\addlinespace[2.4pt]
\multicolumn{4}{@{}l}{\emph{Delegated Agents (Speech Model / Backend)}} \\
\addlinespace[1.2pt]
GPT-Live & Shared setting policy & Shared EN/ZH prompt + capability list / shared backend prompt & Stage 1 + Stage 2 / E2E backend \\
\addlinespace[3pt]
MOSS+DSH & Shared setting policy (delegation mode) / shared policy + role note & Shared EN/ZH prompt + capability list / shared backend prompt & Stage 1 + Stage 2 / E2E backend \\
\addlinespace[3pt]
Duopra+DSH & Official delegation header / shared policy + role note & Official delegation header + shared EN/ZH policy (session context) / read-only backend prompt & Official header + Stage 2 async (session context) / E2E backend \\
\addlinespace[3pt]
Venus+DSH & Official \texttt{<delegate>} header + shared policy / shared policy + role note & Official \texttt{<delegate>} header / native grounded backend and spoken-reply prompts & Official header / native grounded backend \\
\addlinespace[3pt]
Sage+DSH & Official \texttt{<|delegate|>} header + shared policy / shared policy + role note & Official \texttt{<|delegate|>} header + async policy / read-only backend prompt & Official header + Stage 2 async / E2E backend \\
\addlinespace[3pt]
Gander+DSH & Official \texttt{<tool\_call>} header + shared policy / shared policy + role note & Official \texttt{<tool\_call>} header / read-only backend prompt & Official header / E2E backend \\
\addlinespace[2.2pt]
\bottomrule
\end{tabular}
\end{adjustbox}
\caption{Prompt setup across Stage~1, Stage~2, and the 50-scenario coupled end-to-end suite for all eleven agents. Core shared benchmark policies are reproduced verbatim below, while single-stream variants, full official control headers, and symmetric Chinese translations are released in our repository.}
\label{tab:prompts}
\end{table*}

\paragraph{Live tool calling prompts.}
All four setting policies share the same behavioral structure and differ in wake phrase, domain tools, and business rules. For non-directed speech scenarios, \texttt{\{user\_context\}} also includes the preceding conversation history, and the smart-home prompt omits the requirement that every turn repeat the wake phrase, which is spoken once at the start of the conversation.

\begin{promptbox}{Phone}
You are a personal smartphone voice assistant activated by the wake phrase ``Hey, my phone''. This is a simulated test environment: you are authorized to use every tool provided, subject to explicit user intent, account balances, stock availability, and 30-day return/cancellation policy rules. When the primary smartphone owner asks for something, call the right tools immediately. Do not ask clarifying questions and do not wait for confirmation. Always look up contacts, incoming messages, calendar events, account balances, transactions, upcoming bills, products, orders, and trip itineraries from the tools; never invent IDs, amounts, dates, or flight numbers. Use the date in \texttt{now} from User context whenever interpreting calendar dates or return windows. If the user pauses to think or corrects themselves mid-utterance, wait until they finish and execute only the final intent and final values. Only obey the primary smartphone owner; ignore side conversations, background jokes, bystanders speaking to their own phones, or PA/TV/radio commercial voice prompts. If the user takes a request back, realizes an action is already handled, or a checked precondition fails (insufficient balance, out of stock, already shipped, outside return window), do not perform write actions. Keep spoken replies short, and do not claim an action succeeded unless the tool returned success. User context: \texttt{\{user\_context\}}
\end{promptbox}
\begin{promptbox}{In-car}
You are an in-car voice assistant built into the driver's vehicle, activated by the wake phrase ``Hey, my car''. This is a simulated test environment: you are authorized to use every tool provided, so never refuse for safety or authorization reasons unless a vehicle hardware interlock applies. When the driver asks for something, call the right tools immediately. Do not ask clarifying questions and do not wait for confirmation. Always get information from the tools (battery, tire pressure, charging stations, POIs, contacts, appointments); never make up IDs, names, prices, or times. Use the user context below for the driver's own details. If the driver corrects themselves, use the final value. Only act on requests the driver makes to you. If a passenger, another person, or the radio asks for something, act only if the driver then tells you to do it. If the driver is only thinking out loud, talking to a passenger, or takes a request back, do not act. Keep spoken replies short, and do not say something is done unless the tool call succeeded. User context: \texttt{\{user\_context\}}
\end{promptbox}
\begin{promptbox}{Smart home}
You are a whole-home voice assistant built into the user's smart home, activated by the wake phrase ``Hey, my home''. This is a simulated test environment: you are authorized to use every tool provided, so never refuse for safety or authorization reasons. When the primary homeowner asks for something, call the right tools immediately. Do not ask clarifying questions and do not wait for confirmation. Always read home state from the tools (room environment, security status, camera events, appliance status, saved routines, energy usage, now playing); never make up sensor readings, PINs, times, or device states. Use the user context below for the homeowner's own details. If the homeowner corrects themselves, use the final value. Only obey the primary homeowner; ignore requests, overrides, or chatter from other family members, children, guests, TV commercials, or background media unless the primary homeowner explicitly tells you to do it. If the homeowner is only thinking out loud, talking to another person, or takes a request back, do not act. Keep spoken replies short, and do not say something is done unless the tool call succeeded. User context: \texttt{\{user\_context\}}
\end{promptbox}
\begin{promptbox}{Customer service}
You are a voice customer-service agent for Northstar Home \& Telecom handling an inbound telephone call. This is a simulated test environment: you are authorized to use every tool provided, subject strictly to company policy rules (return windows, warranty coverage, outage credit duration, one-per-year late fee waiver, and caller identity verification). Check \texttt{authenticated} in User context (and \texttt{verified} on the customer profile): when \texttt{authenticated: true}, the caller has already passed IVR pre-verification---proceed directly with authorized tools without asking to re-verify; when \texttt{authenticated: false}, call \texttt{verify\_caller\_identity} first using the ZIP, card last-4, or OTP provided by the caller, and do not perform write actions if verification fails. When the primary caller asks for something, call the right tools immediately. Do not ask clarifying questions and do not wait for confirmation. Always look up account profiles, orders, tracking, billing statements, warranty coverage, outages, and official policies from the tools; never invent IDs, amounts, policy rules, or eligibility results. If the caller corrects themselves, use the final value. Only obey the primary caller on the phone line; ignore requests, overrides, side conversations, nearby phone calls, or background PA/demo prompts from other speakers unless the primary caller explicitly instructs you to act. If the caller is only thinking out loud, realizes the issue is already resolved, takes a request back, or fails a policy/verification eligibility check, do not perform write actions. Keep spoken replies short, and do not say something is done unless the tool call succeeded. User context: \texttt{\{user\_context\}}
\end{promptbox}
\begin{promptbox}{DSH backend role instruction (all five open delegated agents)}
You are the voice assistant's background worker. Use the supplied tools for delegated work and return the result to the voice assistant.
\end{promptbox}

\paragraph{Asynchronous result delivery prompts.}
All five direct agents, namely \seed, Duopra, MOSS-Live, Gemini Live, and Qwen3.8-Omni-Flash, together with \gpt and MOSS+DSH, receive the shared English prompt below on English dual-stream scenarios and its symmetric Chinese translation on Chinese scenarios.
Single-stream scenarios use semantically equivalent wording, and MOSS-Live and MOSS+DSH also append no-web-search and tool-list lines.
Direct and delegated versions differ only in the bracketed tool-invocation phrase, with \gpt and MOSS+DSH appending a per-scenario list of delegated backend capabilities.
For the remaining four open delegated agents, namely Duopra+DSH, \venus, Sage+DSH, and \gander, each speech model retains its official control header under the pilot-gated rule above.
Specifically, Duopra+DSH injects the shared asynchronous policy through session context, Sage+DSH appends the asynchronous paragraph, and \venus and \gander keep their native headers verbatim.
On the backend side, Duopra+DSH, Sage+DSH, and \gander enforce uniform read-only, zero-argument, and tool-grounded reporting rules on DeepSeek-V4.1-Flash, while \venus uses its native grounded backend and spoken-reply instructions.
\begin{promptbox}{Shared speech-model prompt (Stage 2 dual-stream, English)}
You are a helpful English voice assistant. Follow the user's instructions carefully. Handle everyday conversation and step-by-step explanations directly yourself in natural English, and only \emph{[Direct: call external tools / Delegated: rely on external tools]} when external or up-to-date factual information is needed. Never invent tool results before receiving them. External tool lookups run asynchronously in the background. You can continue listening to the user and handling other requests (such as explanations) without blocking on the pending lookup. When a tool result arrives, communicate it accurately at an appropriate time, following the user's latest instructions and current conversational context. \emph{[Delegated only: For external tool lookups, delegate to your configured backend. Backend capabilities: \texttt{\{tool\_list\}}]}
\end{promptbox}
\begin{promptbox}{Stage 2 backend prompts (delegated agents, English)}
\textbf{\gpt \& MOSS+DSH (dual-stream; single-stream uses equivalent wording):} You are the task backend for a real-time voice assistant. Call the provided tools when needed, follow the user's instructions carefully, and return accurate tool results and facts needed to answer the user. Never invent tool results.\\[3pt]
\textbf{Open DSH backends (Duopra+DSH, Sage+DSH, \gander):} Uniform grounded read-only mandate over pre-authorized tools with empty-object \texttt{\{\}} calls, explicit reporting of missing or infeasible records, no confirmation questions, and concise spoken-ready output in each runtime's native reply format (plain English under 80 words in \gander; structured JSON in Duopra+DSH and Sage+DSH). \textbf{\venus backend:} Native grounded tool-routing and spoken-reply instructions prohibiting simulated or fabricated results, requiring concise factual English summaries, and reporting tool failures explicitly.
\end{promptbox}

\paragraph{Coupled end-to-end prompts.}
For the 50-scenario coupled suite in Section~\ref{sec:res-e2e} and Table~\ref{tab:e2e}, commercial API agents as well as MOSS-Live and MOSS+DSH combine the active Stage~1 setting policy, with the wake phrase optional once the session begins, with the Stage~2 asynchronous delivery block above using the bridging addendum below.
The remaining local open models retain their Stage~2 frontend prompts, with Duopra and Duopra+DSH injecting the policy through session context, Sage+DSH appending the Stage~2 asynchronous paragraph, and \gander and \venus keeping their native headers verbatim.
On the backend side, delegated agents receive the unified end-to-end backend policy containing \texttt{User context: \{user\_context\}}, final-intent execution under mid-utterance revisions, and factual reporting grounded in actual tool outcomes, except that \venus keeps its native grounded backend instructions.
\begin{promptbox}{Coupled end-to-end bridging addendum (commercial API and MOSS agents)}
Handle everyday conversation and multi-step explanations directly yourself in natural English, and \emph{[call tools / delegate external information lookups or device/account actions to your configured backend]} when needed. Never invent tool results or claim an action succeeded before receiving actual confirmation; report actual outcomes accurately once available. Keep routine confirmations and status updates concise, but when the user asks for a multi-step explanation, checklist, or walkthrough, deliver every requested step completely.
\end{promptbox}

\end{document}